\documentclass{article} 
\usepackage{iclr2027_conference,times}

\usepackage{amsmath,amssymb,amsthm}
\let\amsmathEqref\eqref

\usepackage{amsmath,amsfonts,bm}

\def\eqref#1{equation~\ref{#1}}

\def\1{\bm{1}}

\DeclareMathAlphabet{\mathsfit}{\encodingdefault}{\sfdefault}{m}{sl}
\SetMathAlphabet{\mathsfit}{bold}{\encodingdefault}{\sfdefault}{bx}{n}

\newcommand{\E}{\mathbb{E}}

\DeclareMathOperator*{\argmax}{arg\,max}
\DeclareMathOperator*{\argmin}{arg\,min}

\let\eqref\amsmathEqref

\usepackage{booktabs,array}
\usepackage{enumitem}
\usepackage{algorithm}
\usepackage{algpseudocode}
\usepackage{hyperref}
\hypersetup{
    colorlinks=true,
    linkcolor=blue,
    citecolor=blue,
    urlcolor=blue
}
\usepackage{url}
\setcitestyle{numbers,square,comma}
\usepackage{centernot}
\usepackage{graphicx}
\usepackage{subcaption}
\usepackage{tikz}
\usetikzlibrary{arrows.meta,positioning}

\newcommand{\rowlabel}[1]{\makebox[1.5em]{\rotatebox{90}{\small{#1}}}}
\usepackage{xcolor}
\newcommand{\bestresult}[1]{\textcolor{red}{#1}}
\newcommand{\secondresult}[1]{\textcolor{blue}{#1}}
\newcommand{\resulttablestyle}{\small\setlength{\tabcolsep}{2pt}\renewcommand{\arraystretch}{1.10}}
\newcommand{\resultci}[2]{#1\,{\scriptsize$\pm$\,#2}}

\theoremstyle{plain}
\newtheorem{theorem}{Theorem}[section]
\newtheorem{proposition}[theorem]{Proposition}
\newtheorem{lemma}[theorem]{Lemma}
\newtheorem{corollary}[theorem]{Corollary}
\theoremstyle{definition}
\newtheorem{definition}[theorem]{Definition}
\newtheorem{assumption}[theorem]{Assumption}
\theoremstyle{remark}

\newcommand{\Pp}{\mathbb{P}}
\newcommand{\F}{\mathcal{F}}

\newcommand{\ind}{\mathbf{1}}

\usepackage{needspace}
\usepackage{placeins}
\usepackage{multirow}
\providecommand{\argmax}{\operatorname*{arg\,max}}
\newsavebox{\tablebox}
\newcommand{\fitbox}[1]{\sbox{\tablebox}{#1}\ifdim\wd\tablebox>\linewidth\resizebox{\linewidth}{!}{\usebox{\tablebox}}\else\usebox{\tablebox}\fi}

\title{Safe Policy Selection: \\When to Stop and What It Costs}

\author{%
  Xinyu Qiao\textsuperscript{1}\quad
  Yichen Lin\textsuperscript{1}\quad
  Xue Wang\textsuperscript{2}\quad
  Tao Yao\textsuperscript{1}\thanks{Corresponding author. Email: \texttt{taoyao@sjtu.edu.cn}} \\[0.5ex]
  {\normalfont\textsuperscript{1}Shanghai Jiao Tong University, Shanghai, China} \\
  {\normalfont\textsuperscript{2}Independent Researcher}
}
\hypersetup{pdftitle={Safe Policy Selection: When to Stop and What It Costs},
pdfauthor={Xinyu Qiao, Yichen Lin, Xue Wang, Tao Yao}}
\iclrfinalcopy

\begin{document}

\maketitle

\begin{abstract}
 Testing a trained policy can reveal whether it is safe, but the test itself can cause a safety violation. We study how to search a fixed policy library with predetermined preference scores under a per-episode risk limit. We combine candidate tests with known-safe fallback episodes, guided by risk bounds that remain valid throughout testing. Joint Anytime Certification and Exploration (JACE) certifies a safe recommendation with high probability. Its score is at least that of the fallback and every candidate whose risk lies below the limit by a prescribed margin. We separate the evidence needed for this decision from the extra episodes required to gather it safely. Upper and worst-case lower bounds from the same baseline-only start match up to logarithmic factors. A priority-specific analysis shows when evidence ordering reduces collection complexity. On PointGoal1, JACE completes in 37\% fewer online episodes on average than matched safe round-robin allocation. Historical reuse and computable completion deadlines clarify deployment costs.
\end{abstract}

\section{Introduction}\label{sec:intro}
A library of trained controllers creates two linked questions: which policy can be recommended safely, and when is there enough evidence to stop testing? Each evaluation episode can itself cause a safety violation. Moreover, finding one safe policy does not resolve whether an untested alternative with a higher score should become the new deployment.

Safe exploration and verifiable recommendation are established goals \citep{pacchiano2025contextual,wan2022safe,wang2022best,colin2023price}. In our setting, policies and preference scores are fixed before collection. The uncertainty concerns risk, not an unknown reward ranking. The challenge is to obtain enough evidence for the final comparison while controlling the conditional risk of each collection round. Evidence requirements and safe sampling rates must therefore be analyzed together.

JACE couples these decisions through risk bounds that remain valid throughout adaptive testing \citep{howard2021time,waudby2024estimating}. It mixes candidate episodes with a known-safe baseline and increases candidate sampling as the bounds tighten. Frozen utilities identify potentially better policies, while a prescribed risk margin determines which alternatives must be ruled out. The resulting stopping condition can be checked without knowing the true risks.

The margin avoids exact classification at the safety boundary. With a 15\% risk limit and a two-percentage-point margin, the output must be safe at 15\% and match the baseline and all candidates with risk at most 13\%. A better policy in the 13--15\% band can be omitted, so the margin does not bound utility loss relative to the best safe policy.

\textbf{Contributions.} Our contributions are threefold:

\textbf{(1). A jointly safe stopping certificate.} We introduce JACE and prove joint collection and deployment safety. Its observable stopping rule certifies a safe recommendation whose frozen utility matches or exceeds that of the baseline and every margin-safe candidate. The same rule justifies returning the baseline when no qualifying improvement exists.

\textbf{(2). Matching bounds for the cost of safe evaluation.} From a baseline-only start, we bound total collection cost by local evidence requirements and certificate-dependent waiting. A lower bound with identical initial risk information matches the worst-case parameter dependence up to logarithmic factors, showing that neither cost can generally be removed.

\textbf{(3). When prioritization helps and what deployment costs.} A rule-specific bound and a separating family explain how evidence ordering can reduce cost. PointGoal1 shows 37\% lower mean online completion cost than matched safe round-robin allocation. CarPush1 exposes the cost of resolving boundary competitors. Additional analyses quantify historical reuse, computable completion budgets and direct expected-return certification.

\section{Problem Setup}\label{sec:setup}
Using independent development data, freeze a library $\Pi=\{\pi^0,\ldots,\pi^K\}$ with $K\ge1$ nonbaseline candidates and preference scores $u_0,\ldots,u_K$, called utilities. For estimated utilities, the guarantee concerns frozen scores. Expected-return quality additionally requires utility-error control (Corollary~\ref{cor:return-transfer}) or direct return assessment (Appendix~\ref{app:return-validation}). Executing policy $j$ for a complete episode produces a catastrophe indicator $X\sim\mathrm{Bernoulli}(p_j)$. In an episodic control problem, $X=\ind\{\sum_{h=1}^H C_h>c_{\max}\}$ for nonnegative costs $C_h$. The fallback, called the baseline $\pi^0$ below, has an upper risk bound $0\le\beta_0<\beta<1$, obtained structurally or by independent calibration with failure budget $\delta_0$. Write $s=\beta-\beta_0$ for its safety slack and $N=K+1$.

\begin{assumption}[Observation model]\label{ass:setup}
Policies and episode laws are fixed. Each policy has an infinite independent potential stream of Bernoulli observations. Adaptive execution reveals its next unused observation. Policy selection uses fresh randomization independent of future observations. All utilities, certificate settings and filtering thresholds are frozen before online collection.
\end{assumption}

At round $t$, history $\F_{t-1}$ determines two distinct choices: the recommended deployment $d_t$ and collection weights $w_t$. Only the sampled policy $J_t\sim w_t$ is executed, for one complete episode. The recommendation incurs no additional execution. The conditional collection risk is
\begin{align}\label{eq:mixture-main}
r_t:=\Pp(X_t=1\mid\F_{t-1})=\sum_{j=0}^K w_{t,j}p_j.
\end{align}

\begin{definition}[Sampling and deployment safety]\label{def:joint}
The procedure is jointly safe at level $1-\delta$ if $\Pp(\forall t\ge1:\ p_{d_t}\le\beta,\ r_t\le\beta)\ge1-\delta$.
\end{definition}
Here $\delta$ is the joint failure budget across both safety conditions and all rounds.
Collection safety limits the mixture risk before sampling, not the risk of every candidate that might be drawn. Deployment safety requires the recommended policy itself to be safe. Completion adds a score guarantee relative to the comparison class defined next.

For a prescribed margin $0<\eta<\beta$, set $\theta=\beta-\eta$. The best utility in the comparison class is $u_\eta=\max\bigl(\{u_0\}\cup\{u_j:p_j\le\theta,\ j\ge1\}\bigr)$.
A correct completion declaration outputs $d$ satisfying $p_d\le\beta$ and $u_d\ge u_\eta$. The comparator has margin $\eta$, whereas the output need only satisfy the original risk limit. Completion differs from first safe identification: it certifies that no margin-safe candidate improves on the output and permits returning the baseline when no such improvement exists. It does not require exact classification of every candidate.

\textbf{Choosing the margin.} Fix the comparison threshold before collection; $\eta$ is its distance below the deployment risk limit. Smaller margins include more policies but can require more data. Without assumptions linking risk and utility, $\eta$ cannot bound utility loss against the full safe set. Configure risk bounds as in~\eqref{eq:resolution}.

\section{Joint Anytime Certification and Exploration}\label{sec:method}
JACE combines time-uniform risk bounds, certificate-constrained sampling, and an observable stopping test. We first describe safe allocation, then candidate selection and stopping.

\subsection{Risk bounds and safe sampling}\label{sec:betting}
For policy $j$, let $L_j(n)$ and $U_j(n)$ denote the risk bounds after $n$ observations. They change only when that policy is sampled. On a grid $\mathcal G$ containing $n_g$ points and $0,\beta,1$, mix the stakes $\lambda_m=2^{-m-1}$ for integers $m=0,\ldots,m_{\max}$ using positive weights $\omega_m$ that sum to one:
\begin{align}\label{eq:capital-main}
K_n^{\mathrm{mix}}(q)=\sum_{m=0}^{m_{\max}}\omega_m\prod_{i=1}^n[1+\lambda_m(q-X_i)].
\end{align}
For $q\le p_j$, each product is a nonnegative supermartingale. The upper certificate hedges this mixture with predictable aGRAPA evidence \citep{waudby2024estimating}, each with weight $1/2$. A grid point is permanently rejected once its capital crosses $1/\varepsilon_j^U$. The upper bound $U_j(n)$ is the successor of the largest unrejected point, capped at one. The lower certificate applies the geometric mixture to $1-X_i$ on the reflected grid and sets $L_j(n)=1-U_j^{\mathrm{ref}}(n)$.

Fix $0<\delta<1$ and $0\le\delta_0<\delta$. Before collection, allocate positive certificate budgets with $\delta_0+\sum_{j=0}^K(\varepsilon_j^U+\varepsilon_j^L)\le\delta$. Omit unused baseline lower budgets. Ville's inequality gives joint coverage across local counts and adaptive rounds without a grid union bound. Write $\mathcal E_{\mathrm{cov}}$ for this event and cap $U_0$ at $\beta_0$. Appendix~\ref{app:proof-grid} gives the updates and proof.

Safe allocation uses these upper bounds. Let $A_t$ contain candidates not permanently eliminated by $L_j>\beta$, each receiving the following floor to ensure continued sampling:
\begin{align}\label{eq:floor}
w_{\min}=\rho\min\left\{\frac1{K+1},\frac{s}{K(1-\beta_0)}\right\},\qquad 0<\rho<1.
\end{align}
If priority is assigned to $h$, all other active candidates receive $w_{\min}$ and the baseline receives the remainder. JACE maximizes $w_{t,h}$ subject to the baseline floor and $w_t^\top U(t-1)\le\beta$. With $m=|A_t|$, $b=U_0(t-1)$ and $v=U_h(t-1)>\beta$, this has the closed form
\begin{align}\label{eq:wrule}
w_{t,h}=\min\left\{1-mw_{\min},\frac{\beta-b-w_{\min}\sum_{j\in A_t\setminus\{h\}}(U_j-b)}{v-b}\right\}.
\end{align}
Eliminated candidates receive no mass. Equation~\eqref{eq:floor} ensures feasibility and yields the following minimum probability of sampling the priority candidate:
\begin{align}\label{eq:probe-rate}
w_{t,h}\ge\max\left\{w_{\min},\frac{(1-\rho)s}{U_h(t-1)-\beta_0}\right\}.
\end{align}
Evidence therefore supports both recommendation and more efficient collection. Section~\ref{sec:time} accounts for the resulting reduction in baseline overhead when bounding completion cost.

\subsection{Candidate selection and stopping}\label{sec:rr}\label{sec:score}
At each decision, the eligible set is $I_t=\{0\}\cup\{j\in A_t:U_j\le\beta\}$. Deploy its largest-utility policy, breaking ties by the smallest index. The unresolved higher-scoring candidates form $V_t=\{j\in A_t:U_j>\beta,\ u_j>u_{d_t},\ L_j\le\theta\}$.

The priority set $V_t$ contains candidates that remain uncertified, have higher utility than the current recommendation, and have not been screened out of the margin comparison. Exclusion from $V_t$ is not permanent elimination from $A_t$: active candidates still receive their sampling floors. Initially $d_1=0$, $U_j=1$ and $L_j=0$, so only utility distinguishes candidates and $V_1=\{j:u_j>u_0\}$.

For nonempty sorted $V_t=\{v_1<\cdots<v_{|V_t|}\}$, take the rotating reference $\kappa_t=v_{1+((t-1)\bmod|V_t|)}$. Among candidates in $V_t$ with $U_j\le U_{\kappa_t}$, prioritize the largest threshold log-capital. When $V_t$ is empty, \emph{baseline fallback} assigns active candidates their floors and the remaining mass to the baseline. Appendix~\ref{app:screening-scope} describes which candidates these filters retain.

\begin{algorithm}[htb]
\caption{JACE: Joint Anytime Certification and Exploration}\label{alg:loop}
\begin{algorithmic}[1]
\State \textbf{Input}: frozen library $\Pi$, utilities $u_0,\ldots,u_K$, risk limits $\beta_0<\beta$, threshold $\theta=\beta-\eta$, floor $w_{\min}$, precommitted certificates
\State Initialize $L_j\gets0$, $U_j\gets1$ for every $j=0,\ldots,K$, set $U_0\gets\beta_0$ and $A_1\gets\{1,\ldots,K\}$
\For{$t=1,2,\ldots$}
    \State \textcolor{blue}{\textit{// Recommend a certified policy}}
    \State $I_t\gets\{0\}\cup\{j\in A_t:U_j\le\beta\}$
    \State $d_t\gets\min\argmax_{j\in I_t}u_j$
    \State Deploy $d_t$ as the recommendation without executing an additional episode
    \State \textcolor{blue}{\textit{// Allocate safe collection or declare completion}}
    \State $V_t\gets\{j\in A_t:U_j>\beta,\ u_j>u_{d_t},\ L_j\le\theta\}$
    \State Set $w_{t,j}\gets0$ for eliminated candidates $j\notin A_t\cup\{0\}$
    \If{$V_t\ne\emptyset$}
        \State $\kappa_t\gets$ rotating index in sorted $V_t$
        \State $h\gets\min\argmax_{j\in V_t:U_j\le U_{\kappa_t}}\log K^{j,\mathrm{hed}}(\beta)$
        \State Set $w_t$ by~\eqref{eq:wrule}, retaining floors on all other active candidates
    \Else
        \State Record completion with recommendation $d_t$
        \State $w_{t,j}\gets w_{\min}$ for $j\in A_t$
        \State $w_{t,0}\gets1-|A_t|w_{\min}$
    \EndIf
    \State \textcolor{blue}{\textit{// Execute one collection episode and update its certificates}}
    \State Draw $J_t\sim w_t$ and execute one complete episode of $\pi^{J_t}$
    \State Update only the certificates of $J_t$
    \State $A_{t+1}\gets\{j\in A_t:L_j\le\beta\}$
\EndFor
\end{algorithmic}
\end{algorithm}

The resulting recommendation satisfies the observable completion condition precisely when every higher-utility candidate has been screened beyond the comparison threshold:
\begin{align}\label{eq:observable-quality}
\mathsf Q_t:\quad d_t\in I_t\quad\text{and}\quad L_j(t-1)>\theta\ \ \text{for every }u_j>u_{d_t}.
\end{align}
The equivalence $\mathsf Q_t\Longleftrightarrow V_t=\emptyset$ holds pathwise. Algorithm~\ref{alg:loop} records completion but continues collection for fixed-window evaluation. Applications may stop immediately instead. Strict-identification experiments follow a separate continuation rule described in Appendix~\ref{app:strict-continuation}.

\begin{theorem}[Safety and valid stopping]\label{thm:joint}
Under Assumption~\ref{ass:setup} and the stated budget allocation, Algorithm~\ref{alg:loop} is jointly safe. On one event of probability at least $1-\delta$, every declaration satisfying $\mathsf Q_t$ has $p_{d_t}\le\beta$ and $u_{d_t}\ge u_\eta$. From the first such declaration onward, baseline-fallback collection satisfies $r_t\le\beta_0+\rho s<\beta$.
\end{theorem}
Appendix~\ref{app:proof-joint} proves the result by showing that valid lower certificates cannot exclude a higher-utility margin-safe policy. On joint coverage, certified policies remain active and deployment utility is nondecreasing, so an empty priority set stays empty. Time-uniform coverage justifies repeated checks without spending additional confidence budget.

\textbf{A single deployment decision.} Fix the comparator, score-loss tolerance $\epsilon$ and budget before collection. Use simultaneous historical risk intervals $[\ell_j,r_j]$ for the whole library, including the qualified baseline. If any policy satisfies $r_j\le\beta$, let $d_H$ be the highest-scoring such policy and compute
\begin{align}\label{eq:history-gap}
G_H=\max_{j\mid \ell_j\le\beta}u_j-u_{d_H}.
\end{align}
If $G_H\le\epsilon$, return $d_H$ without further collection. On simultaneous coverage its score is within $\epsilon$ of the best safe policy's score. If history is unavailable, no policy qualifies, or the gap exceeds $\epsilon$, start from the qualified baseline or continue compatible certificates until acceptance or budget exhaustion (Appendix~\ref{app:deployment-quality}).

For a separately requested fresh run with a prescribed margin, Appendix~\ref{app:budget-deadline} gives a sufficient completion deadline. Transferring its guarantee to the full safe set requires historical evidence that already passes the direct check (Appendix~\ref{app:budget-quality}).

\emph{Optional indifference stopping.} Keep the original allocation and stop when every candidate with $u_j>u_d+\epsilon$ has $L_j>\theta$. On joint coverage, $u_d\ge\max\{u_0,u_\eta-\epsilon\}$. On every path this rule stops no later than exact completion (Appendix~\ref{app:deployment-quality}).

\section{The Cost of Safe Search}\label{sec:time}\label{sec:passage}
How many episodes are needed to reach a valid stopping decision? Define $\tau_Q=\inf\{t\ge1:\mathsf Q_t\}$ and $T_Q=\tau_Q-1$, including baseline episodes. For comparison, $\tau_0$ marks first nonbaseline certification, and $\tau_{\mathrm{dec}}$ denotes a general algorithm's declaration decision. These endpoints differ: if no candidate has higher utility, the baseline already satisfies the objective without further testing.

\begin{figure}[h]
    \hspace{1.5em}%
    \begin{subfigure}{0.45\textwidth}\centering\normalsize{\quad Exit gap}\end{subfigure}\hfill
    \begin{subfigure}{0.45\textwidth}\centering\normalsize{Safe exposure}\end{subfigure}
    \\[2pt] 
    \rowlabel{\qquad\qquad\qquad \normalsize{$g(p)$}}%
     \begin{subfigure}[b]{0.45\textwidth}\centering
        \includegraphics[width=\textwidth]{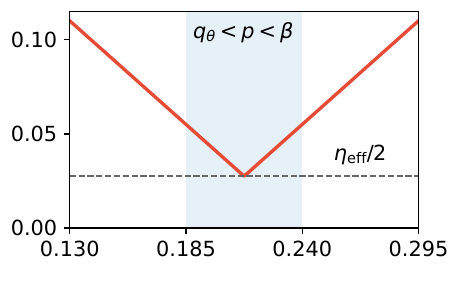}
    \end{subfigure}
    \rowlabel{\qquad\quad \normalsize{$w_h$ lower bound}}%
    \begin{subfigure}[b]{0.45\textwidth}\centering
        \includegraphics[width=\textwidth]{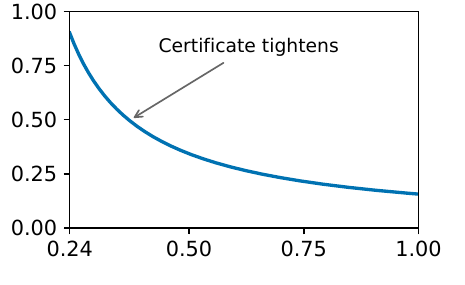}
    \end{subfigure}
    \vskip -0.05in
    \begin{subfigure}{0.45\textwidth}
        \centering
        \qquad \normalsize{\qquad Candidate risk $p$}
    \end{subfigure}
    \begin{subfigure}{0.45\textwidth}
        \centering
        \setlength{\parindent}{1.0em}
        \qquad\qquad\qquad \normalsize{Upper certificate $U$}
    \end{subfigure}
    \vskip -0.05in
    \caption{\textbf{Overlapping thresholds keep the exit gap positive, while tighter certificates permit more candidate sampling.} The left panel shows the exit gap, including at $p=\beta$. The right shows the priority-probability lower bound in~\eqref{eq:probe-rate}. Here $\beta=0.24$, $q_\theta=0.185$, $\beta_0=0.08$, $\rho=0.1$.}
\label{fig:two-thresholds}
\end{figure}

\textbf{Handling the safety boundary.} Let $h$ be the maximum grid spacing and $\lambda_{\min}$ the smallest geometric stake. Use a stored grid point $\theta$, its strict successor $q_\theta=\min\{q\in\mathcal G:q>\theta\}$, and
\begin{align}\label{eq:resolution}
\eta_{\mathrm{eff}}=\beta-q_\theta>0,\qquad h\le\eta_{\mathrm{eff}},\qquad \lambda_{\min}\le\eta_{\mathrm{eff}}/10.
\end{align}
For each candidate $j$, write $g_j=\max\{\beta-p_j,p_j-q_\theta\}\ge\eta_{\mathrm{eff}}/2$, $H_j=p_j(1-p_j)+g_j$, and $R_j=H_j/g_j^2$. The gap $g_j$ measures separation from at least one of two exits: certification at $\beta$ or screening beyond $\theta$. Their overlap keeps this gap positive even when $p_j=\beta$, as Figure~\ref{fig:two-thresholds} illustrates. Thus completion does not require separation from the deployment threshold alone. The strict successor implements $L_j>\theta$. A sufficient grid includes both thresholds and satisfies $\eta\ge2h$.

\textbf{Expected total completion cost.} Let $I_+=\{j\ge1:u_j>u_0\}$ and $K_+=|I_+|>0$. Write $\varepsilon_{\min}$ and $\omega_{\min}$ for the smallest positive certificate budget and geometric weight. Set $R_{\max}=\max_{j\in I_+}R_j$ and $\Lambda=\log\frac{16n_g}{\varepsilon_{\min}\omega_{\min}}+2\log(eR_{\max})$.

\begin{theorem}[Expected completion cost]\label{thm:completion}
Under Assumption~\ref{ass:setup} and~\eqref{eq:resolution}, Algorithm~\ref{alg:loop} satisfies the following bound for every admissible frozen configuration:
\begin{align}\label{eq:main-upper}
\E T_Q\le\frac{C\Lambda}{1-\rho}\Biggl[
\underbrace{\sum_{j\in I_+}\frac{H_j}{g_j^2}}_{\text{evidence acquisition}}+
\underbrace{\frac1s\sum_{j\in I_+}\left(\frac{H_j}{g_j}+\log(eR_j)\right)}_{\text{safety-induced waiting}}
\Biggr]
\end{align}
Here $C$ is universal, and the expectation includes certificate-failure paths. If $K_+=0$, the initial decision completes the search with $\tau_Q=1$ and $T_Q=0$.
\end{theorem}
The proof is in Appendix~\ref{app:waiting}. The bound covers the full run from a baseline-only start, including instances without a safe improvement. It holds for each frozen configuration. Appendix~\ref{app:proof-mixture} specifies the additional integrability condition for averaging over random development or calibration settings.

\textbf{From observations to evaluation cost.} Let $M_j=\inf\{n:U_j(n)\le\beta\text{ or }L_j(n)>\theta\}$ be the local count needed to resolve candidate $j$, and let $A_\infty$ count nonempty-priority rounds. Every priority candidate lies in $I_+$ with count $n<M_j$. Conditional on all potential observation streams, each priority attempt samples it with probability at least $(1-\rho)s/[\max\{\beta,U_j(n)\}-\beta_0]$. Sampling increases the count permanently, and floor samples only shorten the wait, giving the total bound
\begin{align}\label{eq:charging-main}
\E T_Q\le\E A_\infty\le\frac1{(1-\rho)s}\sum_{j\in I_+}
\E\sum_{n<M_j}[\max\{\beta,U_j(n)\}-\beta_0].
\end{align}
Equation~\eqref{eq:charging-main} converts local evidence requirements into collection time by charging observations at their current certificate states. Combining local exit tails with variance-sensitive widths yields~\eqref{eq:main-upper}. A fixed initial rate would instead apply the initial safety penalty to every required observation. Since $H_j\le\beta+2g_j$, the explicit configuration in Corollary~\ref{cor:configured-rate} gives
\begin{align}\label{eq:upper-scale}
\E T_Q=\widetilde O\left(\frac{K_+}{1-\rho}\left[\frac{\beta}{\eta_{\mathrm{eff}}^2}+\frac{\beta}{s\eta_{\mathrm{eff}}}\right]\right).
\end{align}
The first term captures risk discrimination, while the second captures the additional cost of limited safe exposure. With fixed grid, stakes and instance, and budgets proportional to $\delta/K$, dependence on $\log(1/\delta)$ is linear. The bound covers any predictable priority within $V_t$ retaining the same certificates, filters, floors and allocation rule.

\textbf{A computable cost bound.} Allocation and stopping use observable certificates, not the unknown risks in the analysis. Replacing each $R_j$ by $\overline R:=\eta_{\mathrm{eff}}^{-2}+2\eta_{\mathrm{eff}}^{-1}$ gives the following computable bound with an explicit, though loose, constant.

\begin{corollary}[Bound using known parameters]\label{thm:fromzero}
Under the conditions of Theorem~\ref{thm:completion} with $K_+>0$, set $L_0=\log[4/(\varepsilon_{\min}\omega_{\min})]$. The expected total completion cost then satisfies
\begin{align}\label{eq:fromzero}
\E T_Q\le1+\frac{512\overline R}{w_{\min}}\bigl[L_0+\log(2K_+)+1\bigr].
\end{align}
\end{corollary}
Appendix~\ref{app:fromzero} obtains this explicit constant from sampling floors. Like~\eqref{eq:main-upper}, this bounds total cost from initialization, not remaining time conditional on an online history. Experiments test the scaling trends rather than the unspecified constant in~\eqref{eq:main-upper}.

\textbf{Why evidence ordering?} Utility identifies worthwhile improvements. Risk evidence determines where further certification effort is productive. Retaining the actual priority-execution indicator in~\eqref{eq:charging-main} yields a rule-specific local-witness bound (Appendix~\ref{app:priority-witness}). The following separation shows that this choice can change the order of completion cost.
\begin{theorem}[Priority separation]\label{thm:priority-separation}
Consider a risk-zero, utility-zero baseline, one candidate with $(p,u)=(0,2)$ at an independent uniform index, and $K-1$ candidates with $(p,u)=(1,1)$. Use $\beta=0.20$, $\theta=0.10$, $\rho=0.10$, $\delta=0.05$ and the common fixed certificate configuration in Appendix~\ref{app:priority-separation}. Then
\begin{equation}\label{eq:priority-separation}
\E T_{\rm JACE}=O(K+\log K),\quad
\E T_{\rm UCB}=\Theta(K\log K),\quad
\E T_{\rm RR}=\Theta(K\log K).
\end{equation}
UCB breaks minimum-lower-bound ties by index. Safe-RR rotates on the global collection clock. Expectations include random labels, sampling and baseline episodes.
\end{theorem}
In this family, the first catastrophe lowers an unsafe candidate's safety evidence below that of an unobserved candidate. Their risk lower bounds can remain tied at zero for $\Theta(\log K)$ observations, so index-tie UCB can keep prioritizing the unsafe candidate. Appendix~\ref{app:priority-separation} proves the result including floor sampling and the rotating gate. Appendix~\ref{app:priority-reverse} gives a family where index-tie UCB is faster.

\subsection{A matching lower bound}\label{sec:lower}
Are both cost components unavoidable? Every method starts with one structural baseline of risk $\beta_0$ and utility zero, and $M$ unobserved utility-one candidates. On $P^0$ all candidates have risk $\beta+\eta$, whereas on $P^j$ only candidate $j$ has risk $\beta-\eta$. Initial information is identical, and one-step Bernoulli feedback supplies all new risk information. Set $d_\eta=\mathrm{kl}(\beta+\eta,\beta-\eta)$ for this comparison. Here $\mathrm{kl}$ denotes the Kullback--Leibler divergence between Bernoulli distributions.
\begin{theorem}[Safe completion lower bound]\label{thm:lower}
Let $0<\beta<1/2$, $0<\eta\le\beta/2$, $0\le\beta_0<\beta$ and $0<\delta<1/4$. Any method that, on every instance above, jointly ensures safe collection before declaration and a finite declaration with $p_d\le\beta$, $u_d\ge u_\eta$ with probability at least $1-\delta$, satisfies
\begin{align}\label{eq:main-lower}
\E^0(\tau_{\mathrm{dec}}-1)\ge\frac{M(s+\eta)\mathrm{kl}(1-\delta,\delta)}{s\,d_\eta}\ge\frac{M}{128}\left[\frac{\beta}{\eta^2}+\frac{\beta}{s\eta}\right]\log\frac1\delta.
\end{align}
\end{theorem}
The proof is in Appendix~\ref{app:lower}. Under $P^0$, safe collection limits total candidate exposure to $s/(s+\eta)$. A correct no-improvement declaration must rule out every $P^j$, requiring a confidence logarithm for each candidate. The stopped-likelihood argument couples these information requirements to the shared exposure cap, yielding both cost terms in~\eqref{eq:main-lower} \citep{kaufmann2016complexity,saligrama2026commitment}.

Corollary~\ref{cor:configured-rate} specifies grid, stakes, weights and budgets with logarithmic configuration overhead. For $K_+=K=M$ in the range of Theorem~\ref{thm:lower}, the bounds share a baseline-only start and match worst-case parameter scales up to logarithmic factors. The information conditions are detailed in Appendix~\ref{app:initialization}. For the distinct goal of finding any safe nonbaseline policy, Appendix~\ref{app:multiscale} introduces the multiscale procedure JACE-MS and gives separate search-time bounds.

\section{Experiments}\label{sec:experiments}
We study completion cost, scaling and identification. Appendix~\ref{app:margin-stress} varies the risk margin.

\subsection{Experimental setup}\label{sec:exp-setup}
\textbf{Libraries and settings.} PointGoal1 and CarPush1 each use 16 OSRL policies \citep{liu2023datasets} and ten paired runs. The synthetic library has six policies and 200 paired seeds. For these libraries, we fix $\delta=0.05$, $\rho=0.1$, $\eta=0.02$, $T=40{,}000$ and $\beta=0.15$, except $\beta=0.20$ on CarPush1. Control development, assessment and online episodes are independent. Reported costs measure additional online collection after library preparation and baseline qualification.

\textbf{Metrics and methods.} The primary metric is capped completion cost $\min\{T_Q,T\}$, including baseline episodes. A valid completion outputs a safe policy with utility at least $u_\eta$; we check this against known synthetic risks or independent control-policy assessment intervals. JACE, JACE-UCB, Safe-RR and Safe-Uniform share certificates, filters, floors and stopping. Their priorities use evidence ordering, minimum risk lower bounds, rotation and feasible uniform allocation.

\begin{table}[!t]
\centering\resulttablestyle\setlength{\tabcolsep}{2pt}
\newcommand{\stackedresult}[2]{\resultci{#1}{#2}}
\caption{\textbf{Certification, completion and catastrophes.} Means with 95\% confidence intervals over ten paired runs per control library and 200 paired synthetic seeds. Costs are capped at 40,000 episodes. Catastrophe counts cover the full window. \textcolor{red}{Red}/\textcolor{blue}{blue} mark the two lowest means.}\label{tab:completion}\label{tab:carpush}
\renewcommand{\arraystretch}{1.0}
\fitbox{%
\begin{tabular}{@{}l|rrr|rrr|rrr@{}}
\hline\hline
\multirow{2}{*}{\textbf{Method}} & \multicolumn{3}{c|}{\textbf{PointGoal1}} & \multicolumn{3}{c|}{\textbf{CarPush1}} & \multicolumn{3}{c}{\textbf{Synthetic}} \\
\cline{2-10}
 & \textbf{First cert.~$\downarrow$} & \textbf{Completion~$\downarrow$} & \textbf{Events~$\downarrow$} & \textbf{First cert.~$\downarrow$} & \textbf{Completion~$\downarrow$} & \textbf{Events~$\downarrow$} & \textbf{First cert.~$\downarrow$} & \textbf{Completion~$\downarrow$} & \textbf{Events~$\downarrow$} \\
\hline\hline
\textbf{JACE} & \stackedresult{3,494}{1,829} & \bestresult{\stackedresult{5,413}{1,273}} & \bestresult{\stackedresult{2,565}{38}} & \bestresult{\stackedresult{3,995}{1,673}} & \secondresult{\stackedresult{35,351}{3,233}} & \bestresult{\stackedresult{5,910}{377}} & \stackedresult{1,922}{182} & \bestresult{\stackedresult{9,540}{517}} & \bestresult{\stackedresult{2,701}{42}} \\
JACE-UCB & \stackedresult{5,724}{2,573} & \secondresult{\stackedresult{6,691}{1,743}} & \secondresult{\stackedresult{2,613}{60}} & \secondresult{\stackedresult{7,945}{2,186}} & \bestresult{\stackedresult{35,341}{3,199}} & \secondresult{\stackedresult{5,921}{386}} & \stackedresult{2,455}{139} & \secondresult{\stackedresult{9,718}{511}} & \secondresult{\stackedresult{2,709}{41}} \\
Safe-RR & \stackedresult{8,611}{945} & \stackedresult{8,616}{938} & \stackedresult{2,674}{46} & \stackedresult{13,780}{3,514} & \stackedresult{35,795}{3,097} & \stackedresult{5,936}{362} & \stackedresult{3,240}{186} & \stackedresult{10,057}{515} & \stackedresult{2,730}{42} \\
Safe-Uniform & \stackedresult{9,147}{739} & \stackedresult{9,147}{739} & \stackedresult{2,700}{43} & \stackedresult{15,638}{3,123} & \stackedresult{35,778}{3,105} & \stackedresult{5,937}{362} & \stackedresult{3,739}{191} & \stackedresult{10,272}{512} & \stackedresult{2,744}{42} \\
\hline
JACE-unfiltered & \bestresult{\stackedresult{691}{370}} & \stackedresult{9,859}{1,814} & \stackedresult{4,192}{49} & \stackedresult{8,442}{8,498} & 40,000$^{\dagger}$ & \stackedresult{6,412}{97} & \bestresult{\stackedresult{562}{60}} & \stackedresult{11,554}{555} & \stackedresult{5,307}{13} \\
UCB-unfiltered & \secondresult{\stackedresult{902}{168}} & \stackedresult{9,563}{458} & \stackedresult{2,928}{86} & \stackedresult{8,451}{2,304} & \stackedresult{37,134}{2,708} & \stackedresult{6,378}{60} & \secondresult{\stackedresult{1,094}{84}} & \stackedresult{10,638}{506} & \stackedresult{5,278}{44} \\
\hline\hline
\end{tabular}}
\par\vspace{3pt}{\footnotesize\raggedright \textit{Note:} All PointGoal1 outputs have assessment support (10/10); 198/200 synthetic outputs are valid. CarPush1 completion is 7/10 for the first four methods and 0/10, 6/10 for the unfiltered variants, with assessment support for all completed outputs. $\dagger$: all ten runs are censored.\par}
\end{table}

\begin{figure}[!tb]
\vspace*{-7.5pt}
\centering
\hspace{1.5em}%
\begin{subfigure}{0.31\textwidth}\centering\small{\quad PointGoal1}\end{subfigure}\hfill
\begin{subfigure}{0.31\textwidth}\centering\small{CarPush1}\end{subfigure}\hfill
\begin{subfigure}{0.31\textwidth}\centering\small{Synthetic}\end{subfigure}
\vskip -0.01in
\rowlabel{\quad\ \ Declared fraction}%
\begin{subfigure}[b]{0.31\textwidth}\centering\includegraphics[width=\textwidth]{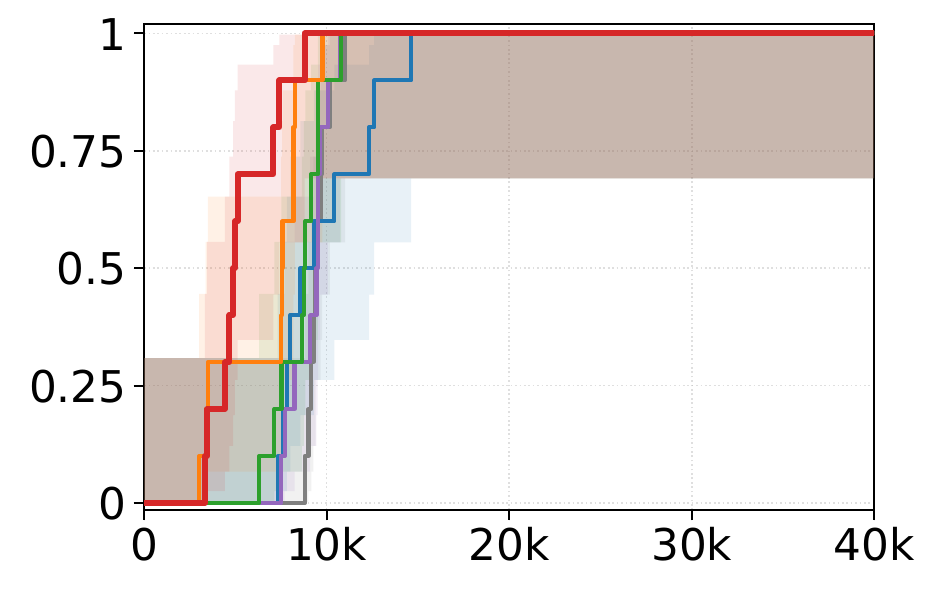}\end{subfigure}\hfill
\begin{subfigure}[b]{0.31\textwidth}\centering\includegraphics[width=\textwidth]{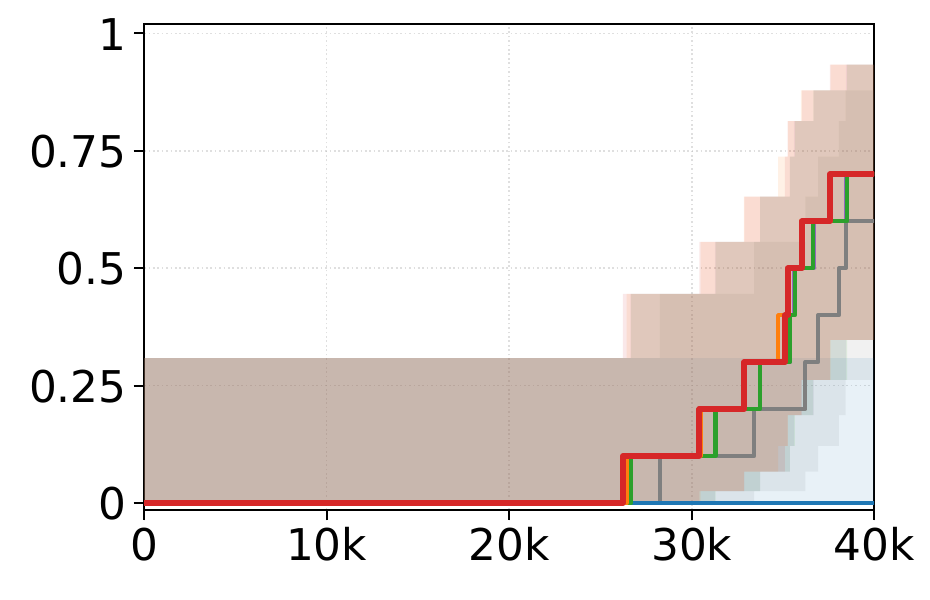}\end{subfigure}\hfill
\begin{subfigure}[b]{0.31\textwidth}\centering\includegraphics[width=\textwidth]{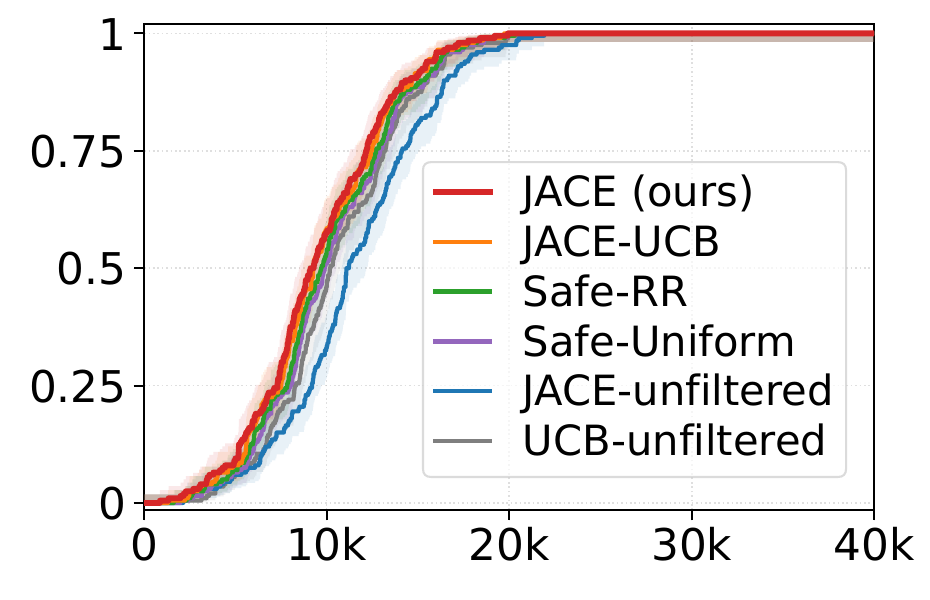}\end{subfigure}
\vskip -0.04in
\hspace{1.5em}%
\begin{subfigure}{0.31\textwidth}\centering\small{\qquad Collection episodes}\end{subfigure}\hfill
\begin{subfigure}{0.31\textwidth}\centering\small{\qquad Collection episodes}\end{subfigure}\hfill
\begin{subfigure}{0.31\textwidth}\centering\small{\qquad Collection episodes}\end{subfigure}
\caption{\textbf{Completion across the three libraries.} We use ten paired runs per control task and 200 paired synthetic seeds, each with a 40,000-episode window. Shading shows pointwise exact 95\% binomial intervals. CarPush1 includes unfinished runs. Table~\ref{tab:completion} reports declaration validity.}\label{fig:completion}
\end{figure}

\subsection{Completion efficiency}\label{sec:completion-exp}
\textbf{Completion gains.} Table~\ref{tab:completion} and Figure~\ref{fig:completion} show the lowest mean costs for JACE on PointGoal1 and synthetic data. On PointGoal1, it uses 5,413 episodes versus 8,616 for Safe-RR, a 37\% reduction. Relative to JACE-UCB, JACE saves 1,278 episodes on average on PointGoal1 and 178 on synthetic data. All PointGoal1 and synthetic runs complete, with 10/10 assessment-supported PointGoal1 outputs and 198/200 valid synthetic outputs. Appendix~\ref{app:paired-results} reports paired intervals.

\textbf{Screening targets completion.} Disabling both priority filters yields earlier certification on PointGoal1 and synthetic data, but later completion and more catastrophes. On CarPush1, screening raises completion from 0/10 to 7/10 and reduces JACE's capped cost by 11.6\% and full-window catastrophes by 7.8\%. First certification accepts any safe nonbaseline policy, even if its utility does not improve deployment. Completion must instead resolve every potential margin-safe improver, so filtering can delay the first certificate while reducing the work needed for \mbox{the~final~safe~and~useful~deployment~decision.}

\textbf{Early certification and final completion differ.} On CarPush1, JACE reduces mean first-certification cost by 49.7\% relative to JACE-UCB. The paired mean completion difference (JACE minus JACE-UCB) is $11\pm134$ episodes (adjusted 95\% CI). All four matched methods complete in the same seven of ten runs. JACE reduces mean capped completion cost by about 1.2\% relative to rotating and uniform allocation. In all three unfinished JACE runs, \texttt{c80\_BC-safe} remains unresolved because its online lower risk bound is 0.170--0.172, below the exclusion threshold of 0.18. One run also retains another unresolved higher-utility candidate, \texttt{c20\_BEARL} (Appendix~\ref{app:carpush}).

\begin{figure}[htbp]
    \begin{subfigure}{0.32\textwidth}\centering\small{\quad Slack $s$}\end{subfigure}\hfill
    \begin{subfigure}{0.32\textwidth}\centering\small{\quad Candidates }\end{subfigure}\hfill
    \begin{subfigure}{0.32\textwidth}\centering\small{\quad Confidence}\end{subfigure}
    \vskip -0.01in
    \rowlabel{\small \qquad Completion}%
     \begin{subfigure}[b]{0.32\textwidth}\centering
        \includegraphics[width=\textwidth]{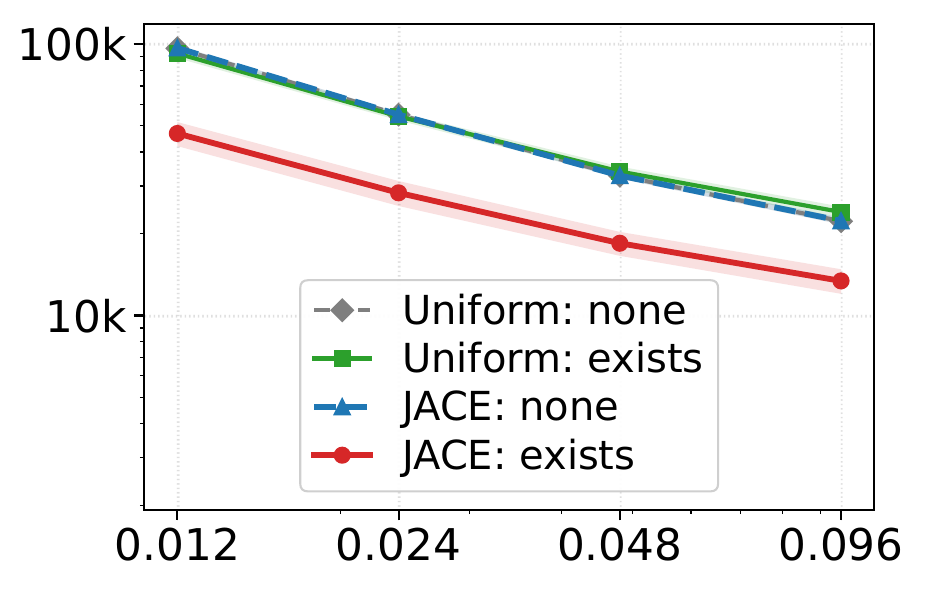}
    \end{subfigure}\hfill
    \begin{subfigure}[b]{0.32\textwidth}\centering
        \includegraphics[width=\textwidth]{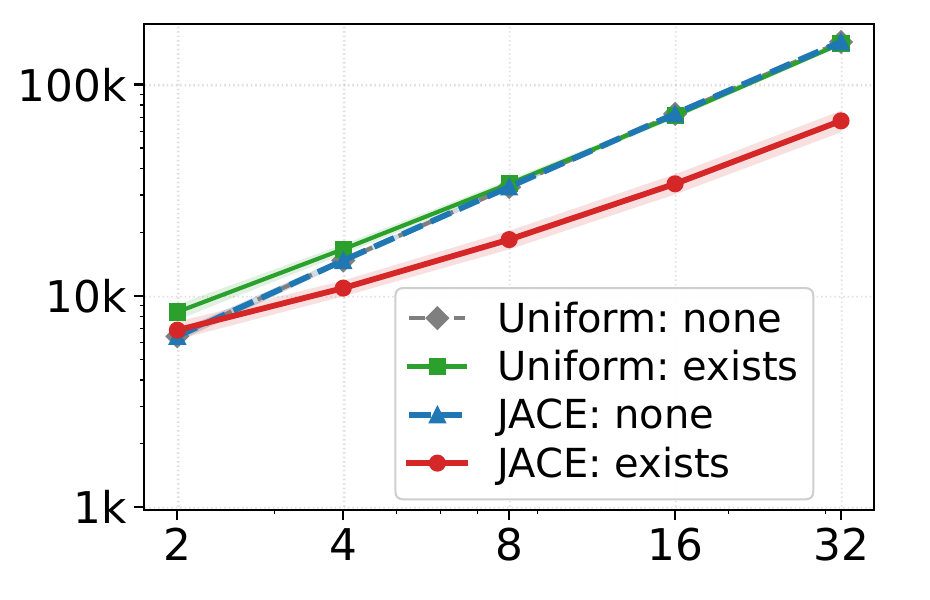}
    \end{subfigure}\hfill
    \begin{subfigure}[b]{0.32\textwidth}\centering
        \includegraphics[width=\textwidth]{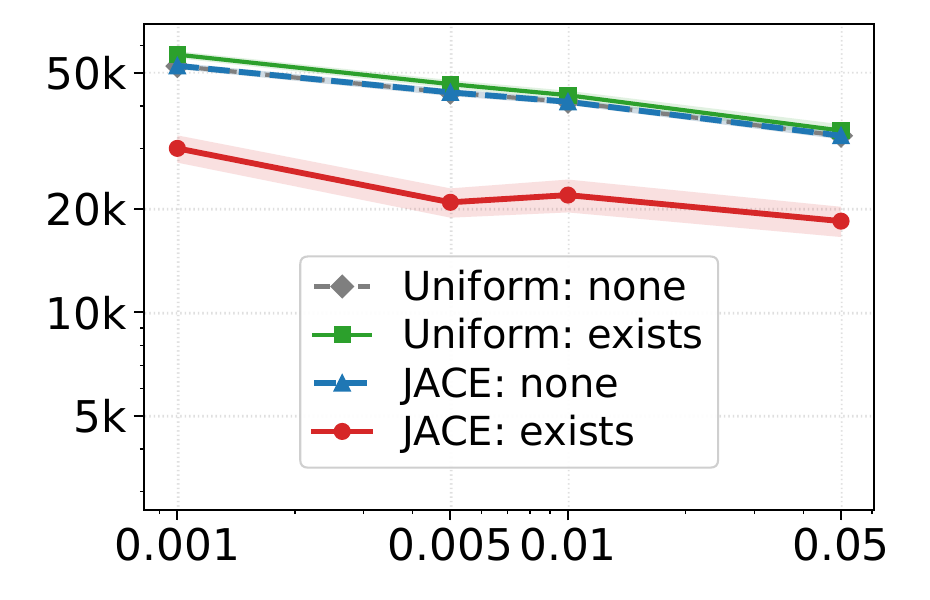}
    \end{subfigure}
    \vskip -0.01in
    \rowlabel{\quad\small First-certification}%
     \begin{subfigure}[b]{0.32\textwidth}\centering
        \includegraphics[width=\textwidth]{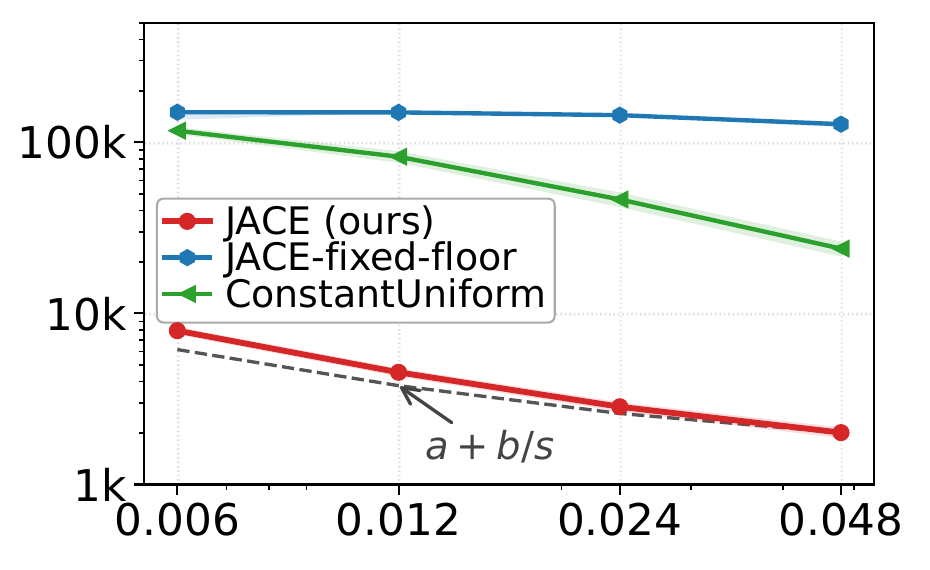}
    \end{subfigure}\hfill
    \begin{subfigure}[b]{0.32\textwidth}\centering
        \includegraphics[width=\textwidth]{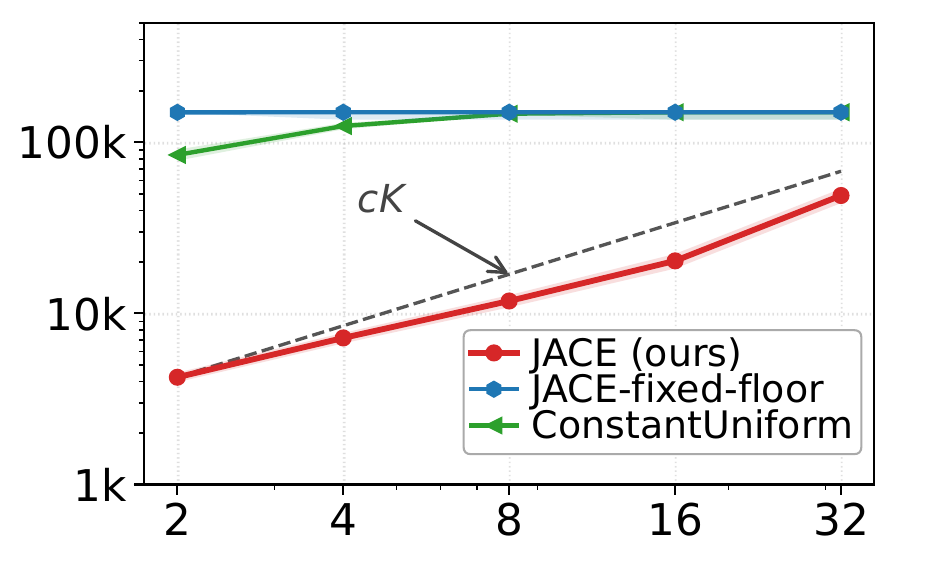}
    \end{subfigure}\hfill
    \begin{subfigure}[b]{0.32\textwidth}\centering
        \includegraphics[width=\textwidth]{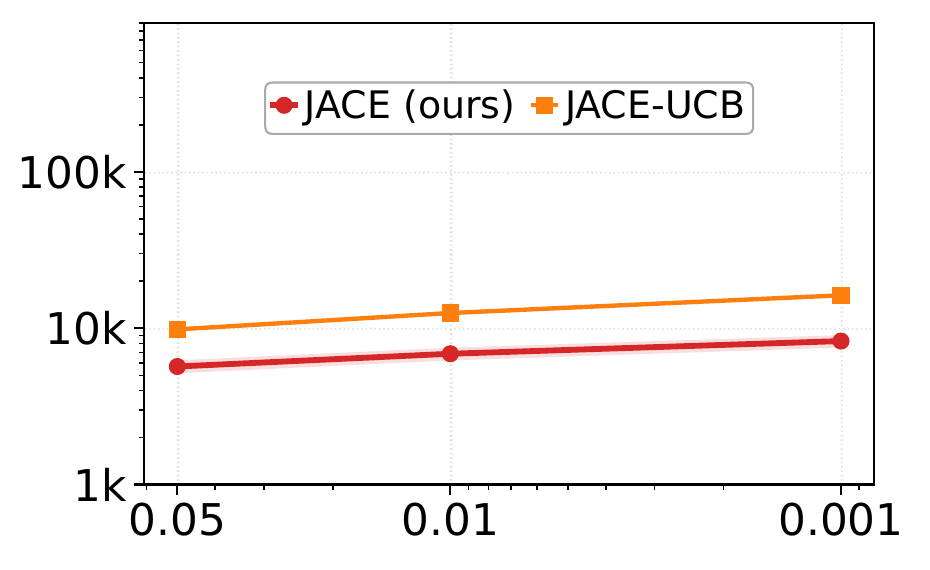}
    \end{subfigure}
    \vskip -0.05in
    \begin{subfigure}{0.32\textwidth}
        \centering
        \setlength{\parindent}{0.5em}
        \qquad\qquad \small{Baseline safety slack $s$}
    \end{subfigure}
    \begin{subfigure}{0.32\textwidth}
        \centering
        \setlength{\parindent}{0.5em}
        \qquad\qquad \small{Candidate count}
    \end{subfigure}
    \begin{subfigure}{0.32\textwidth}
        \centering
        \setlength{\parindent}{1.0em}
        \qquad\quad \small{Error budget $\delta$}
    \end{subfigure}
    \vskip -0.05in
    \caption{\textbf{Completion and first certification reveal how evidence demand and safety slack shape collection cost.} Top: baseline-only start, improvement exists/none, 100 paired seeds, $10^6$ episodes. Bottom: baseline-only start, 200 seeds and 150,000 episodes. JACE-UCB uses 1,000 seeds in the confidence scan. Middle-column counts are $M$ above and $K$ below. Curves show capped means with pointwise 95\% intervals, varying only the horizontal-axis parameter. Top \textcolor{blue}{blue}/grey dashed curves mark no improvement. Bottom grey curves are single-point-normalized references.}\label{fig:completion-pending}\label{fig:rev16-first}
\end{figure}

\subsection{Scaling of completion cost}\label{sec:scaling-exp}
To test the bound's scaling, we start with a structural baseline of risk $\beta_0$ and utility zero, and $M$ unobserved utility-one candidates. All candidate risks equal $\beta+\eta$; positive instances change one to $\beta-\eta$. Fixing $\beta=0.15$, $\rho=0.1$ and default $(M,s,\delta,\eta)=(8,0.048,0.05,0.02)$ gives 22 configurations, each with four methods and 100 paired seeds. Figure~\ref{fig:completion-pending} shows completion scaling above and separate first-certification scans below.

Default positive costs are 18,455, 21,092, 32,418 and 33,901 episodes for JACE, JACE-UCB, Safe-RR and Safe-Uniform. Without an improvement, costs are nearly equal: 32,753, 32,652, 32,716 and 32,723. Every equally difficult candidate must then be excluded, so ordering offers little benefit. Appendix~\ref{app:completion-scales} reports the full results and parameter sensitivity.

\subsection{Comparison with identification methods}\label{sec:ident-exp}
These comparisons assess complete procedures; matched completion comparisons isolate allocation choices. We compare existing methods on strict identification: finding a safe nonbaseline candidate or excluding every candidate. All 58 instances use 1,000 seeds and the strict-identification continuation in Appendix~\ref{app:strict-continuation}. Table~\ref{tab:bench} and Figure~\ref{fig:rev16-identification-1} summarize performance. JACE has lower mean capped cost than SEE on 41 instances and SCUCB on all 58. Complete per-instance costs, correct-identification rates and collection-risk excursions appear in Appendix Figures~\ref{fig:identification-all-cost} and~\ref{fig:identification-all-reliability}.

The exceptions are informative. In Unique, one candidate has risk 0.35 and the other $K-1$ lie at $\beta=0.5$. Equal utilities provide no initial screening advantage. Certifying the sole interior candidate is difficult, and JACE is slower than SEE and LUCB-G at $K=50$. All-worse instead requires excluding every candidate while allocating at least $5/13$ of collection to the baseline. At $K=150,200$, all 1,000 runs correctly identify no safe candidate, averaging 43,493 and 59,278 episodes. Collection-risk excursions occur in at most 0.3\% of JACE runs per instance.

\begin{figure}[htbp]
\begin{minipage}{\textwidth}
\begingroup
\centering\resulttablestyle
\captionof{table}{\textbf{JACE's identification-time advantage depends on the instance, despite low collection-risk excursions.} Capped mean times with pointwise 95\% confidence intervals over 1,000 seeds and a 100,000-episode cap. Exc.\ reports the percentage of runs with a collection-risk excursion. \textcolor{red}{Red}/\textcolor{blue}{blue} rank mean time, not safety or significance. Unrestricted methods are not required to meet the same per-round collection-safety constraints.}\label{tab:bench}
\vskip -0.05in
\renewcommand{\arraystretch}{1.0}
\begin{tabular*}{\linewidth}{@{\extracolsep{\fill}}l|rr|rr|rr|rr@{}}
\hline\hline
\multirow{2}{*}{\textbf{Method}} & \multicolumn{2}{c|}{\textbf{Unique, $K=50$}} & \multicolumn{2}{c|}{\textbf{APGAI thr1}} & \multicolumn{2}{c|}{\textbf{RealL}} & \multicolumn{2}{c}{\textbf{APGAI thr2}} \\
\cline{2-9}
 & \textbf{Time~$\downarrow$} & \textbf{Exc.~$\downarrow$} & \textbf{Time~$\downarrow$} & \textbf{Exc.~$\downarrow$} & \textbf{Time~$\downarrow$} & \textbf{Exc.~$\downarrow$} & \textbf{Time~$\downarrow$} & \textbf{Exc.~$\downarrow$} \\
\hline\hline
\textbf{JACE} (ours) & \resultci{6,376}{757} & 0.0 & \bestresult{\resultci{381}{27}} & 0.0 & \bestresult{\resultci{176}{15}} & 0.0 & \bestresult{\resultci{1,398}{108}} & 0.0 \\
SEE \citep{li2025nearoptimal} & \bestresult{\resultci{3,826}{94}} & 0.0 & \secondresult{\resultci{775}{18}} & 100.0 & \secondresult{\resultci{267}{5}} & 100.0 & \secondresult{\resultci{2,089}{60}} & 100.0 \\
APGAI \citep{jourdan2026anytime} & \resultci{53,850}{2,970} & 0.0 & \resultci{1,051}{203} & 100.0 & \resultci{569}{284} & 100.0 & \resultci{4,187}{434} & 100.0 \\
HDoC \citep{kano2019good} & \resultci{8,123}{157} & 0.0 & \resultci{1,272}{26} & 100.0 & \resultci{426}{7} & 100.0 & \resultci{2,801}{63} & 100.0 \\
LUCB-G \citep{kano2019good} & \secondresult{\resultci{5,756}{113}} & 0.0 & \resultci{1,071}{23} & 100.0 & \resultci{333}{6} & 100.0 & \resultci{2,392}{55} & 100.0 \\
Uniform \citep{jourdan2026anytime} & \resultci{24,311}{465} & 0.0 & \resultci{2,987}{56} & 100.0 & \resultci{1,528}{24} & 100.0 & \resultci{6,564}{137} & 100.0 \\
SCUCB \citep{moradipari2020stagewise} & \resultci{10,932}{189} & 0.0 & \resultci{1,750}{34} & 0.0 & \resultci{445}{16} & 0.0 & \resultci{3,452}{70} & 0.0 \\
CUCB \citep{wu2016conservative} & \resultci{9,550}{158} & 0.0 & \resultci{1,488}{28} & 99.4 & \resultci{368}{13} & 88.7 & \resultci{2,985}{61} & 100.0 \\
\hline\hline
\end{tabular*}

\endgroup
\nextfloat
\vspace{5pt}
\hspace{1.5em}%
    \begin{subfigure}{0.32\textwidth}\centering\small{\quad Unique}\end{subfigure}\hfill
    \begin{subfigure}{0.32\textwidth}\centering\small{\quad Quarter }\end{subfigure}\hfill
    \begin{subfigure}{0.32\textwidth}\centering\small{\quad Half}\end{subfigure}
    \vskip -0.01in
    \rowlabel{\quad\  Decision rounds}%
     \begin{subfigure}[b]{0.32\textwidth}\centering
        \includegraphics[width=\textwidth]{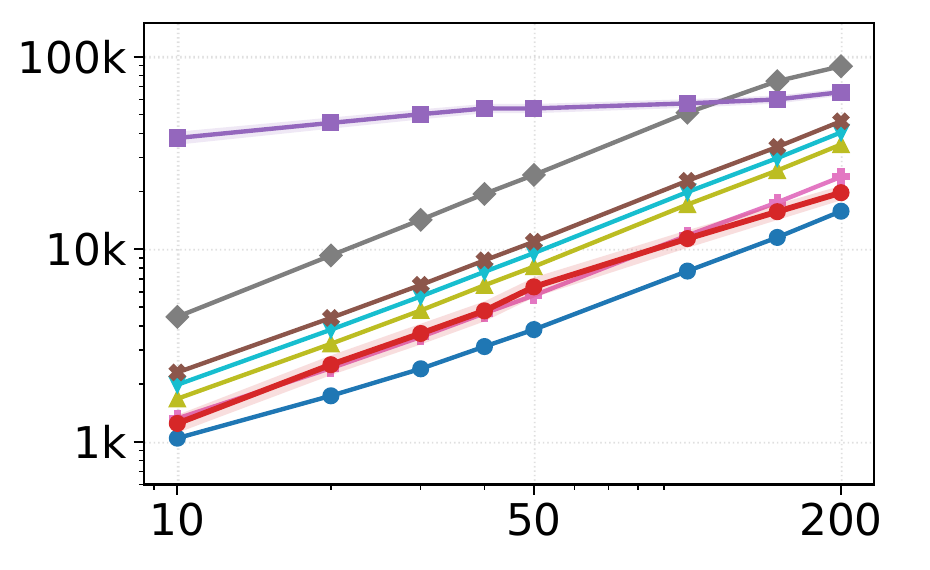}
    \end{subfigure}\hfill
    \begin{subfigure}[b]{0.32\textwidth}\centering
        \includegraphics[width=\textwidth]{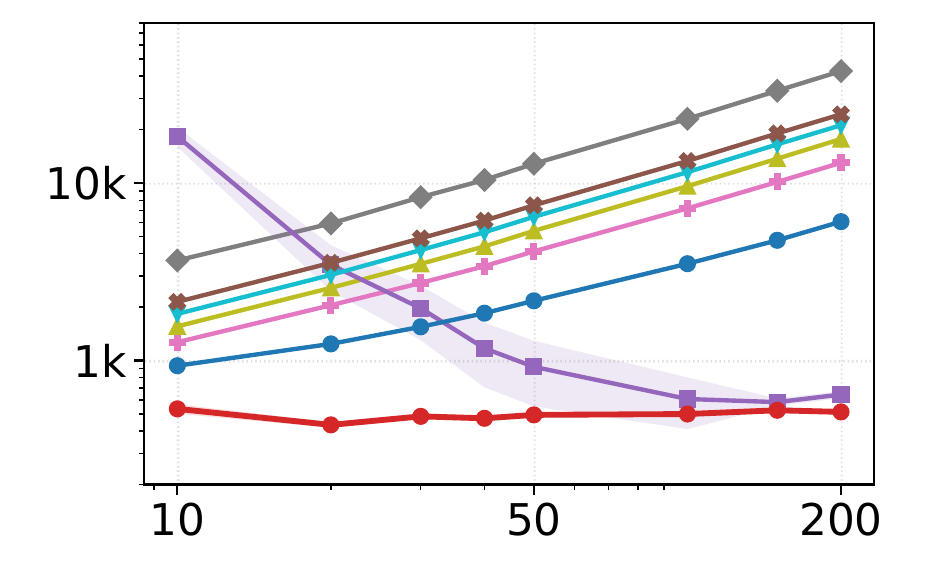}
    \end{subfigure}\hfill
    \begin{subfigure}[b]{0.32\textwidth}\centering
        \includegraphics[width=\textwidth]{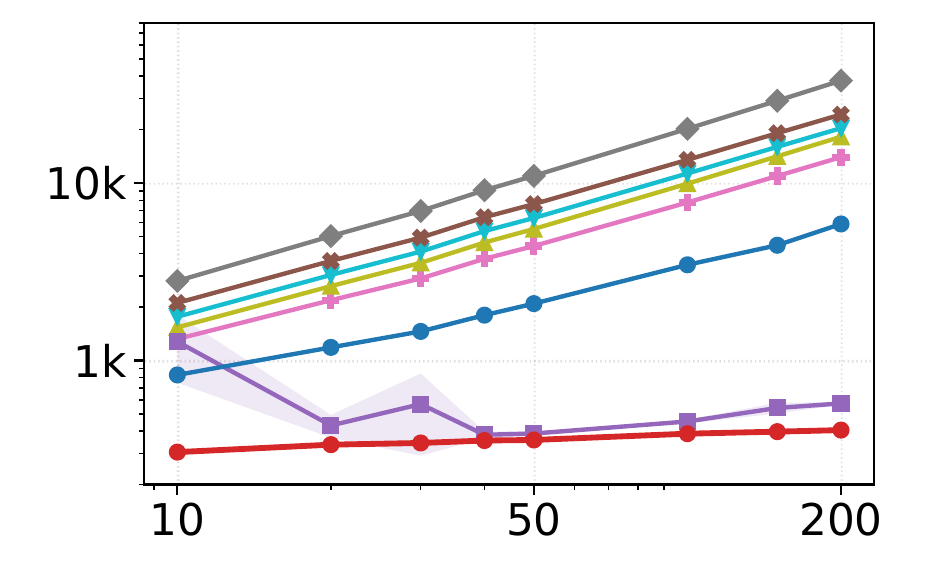}
    \end{subfigure}
    \begin{subfigure}{0.32\textwidth}\small{\qquad\qquad\qquad\qquad All good}\end{subfigure}\hfill
    \begin{subfigure}{0.32\textwidth}\small{\qquad\qquad\qquad\quad Linear }\end{subfigure}\hfill
    \begin{subfigure}{0.32\textwidth}\centering\small{\quad All worse}\end{subfigure}
    \vskip -0.01in
    \rowlabel{\quad\  Decision rounds}%
     \begin{subfigure}[b]{0.32\textwidth}\centering
        \includegraphics[width=\textwidth]{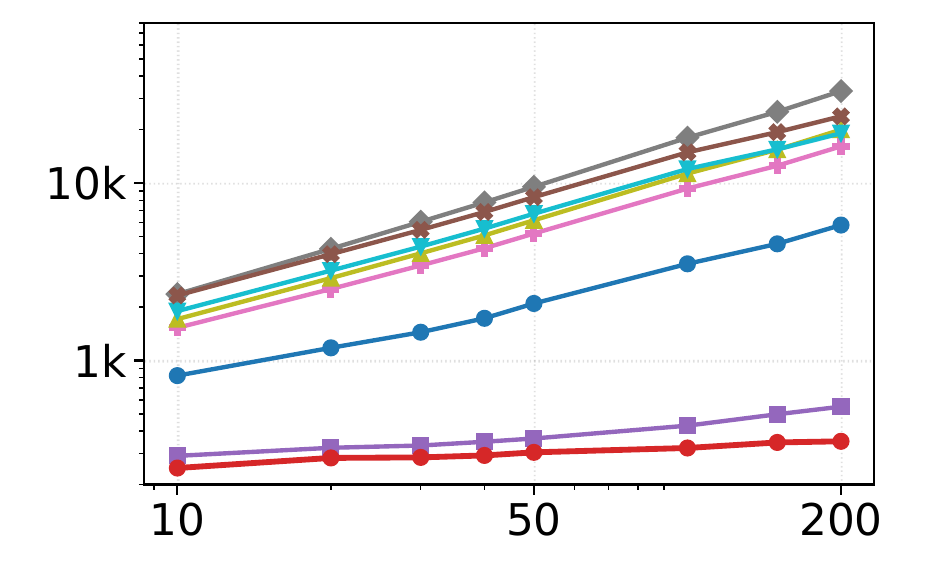}
    \end{subfigure}\hfill
    \begin{subfigure}[b]{0.32\textwidth}\centering
        \includegraphics[width=\textwidth]{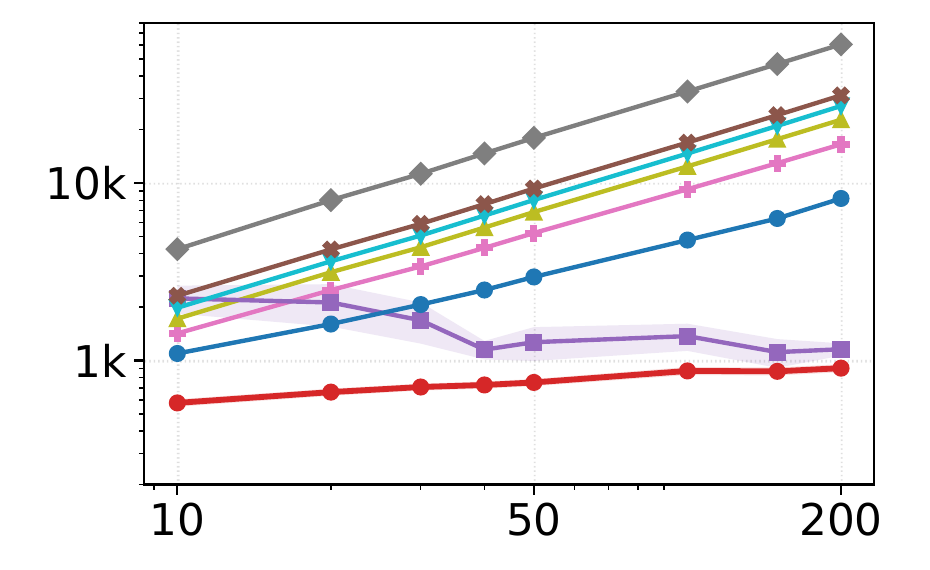}
    \end{subfigure}\hfill
    \begin{subfigure}[b]{0.32\textwidth}\centering
        \includegraphics[width=\textwidth]{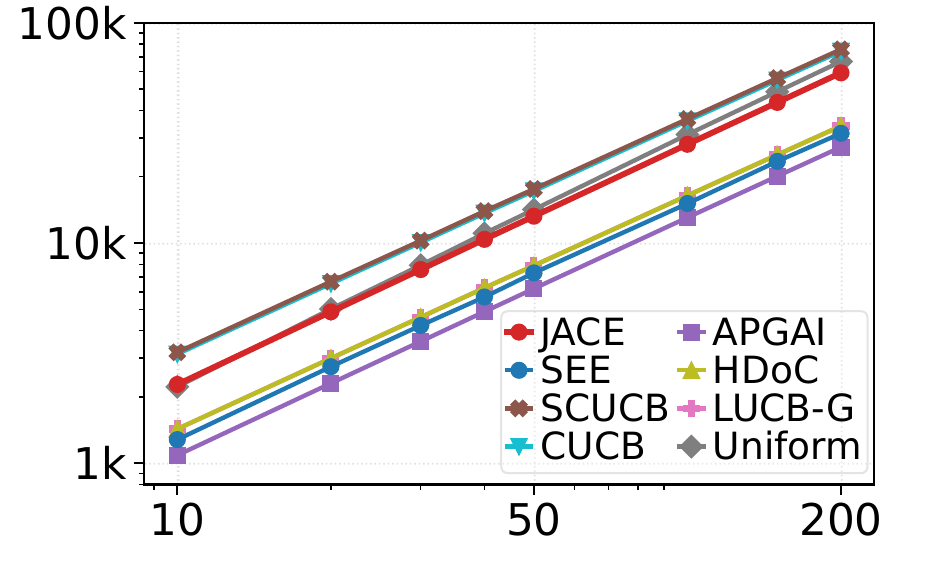}
    \end{subfigure}
    \vskip -0.05in
    \begin{subfigure}{0.32\textwidth}
        \centering
        \qquad \small{\qquad\quad Candidates $K$}
    \end{subfigure}
    \begin{subfigure}{0.32\textwidth}
        \centering
        \setlength{\parindent}{0.5em}
        \qquad \small{\qquad Candidates $K$}
    \end{subfigure}
    \begin{subfigure}{0.32\textwidth}
        \centering
        \setlength{\parindent}{1em}
        \quad \small{\qquad Candidates $K$}
    \end{subfigure}
    \vskip -0.05in
    \caption{\textbf{JACE's identification gains depend on candidate composition.} Six SEE families use 1,000 seeds per point and 100,000 episodes. Curves show capped means with pointwise 95\% intervals. All-worse requires negative declarations, the other families positive identification. For costs with zero empirical variance, we report intervals from the bounded Hoeffding construction.}
\label{fig:rev16-identification-1}

\end{minipage}
\end{figure}

\subsection{Priority mechanisms and deployment decisions}\label{sec:deployment-results}
Evidence ordering lowers mean completion cost relative to rotating and random allocation in the controlled comparisons. Utility-first UCB can be faster when the highest-scoring candidate is safe (Appendix~\ref{app:priority-experiments}). On CarPush1, reusing 10,000 development observations per policy reduced JACE's mean additional cost from 35,351.2 to 15,801.8 episodes under the same 40,000-episode cap. Appendix~\ref{app:deployment-experiments} also gives fresh-run deadlines for prescribed margins. After 1,716,537 supplemental episodes, the sequential analysis specified before supplemental collection bounds the fixed CarPush1 output's expected-return loss by 0.011480 against the margin comparison set and 0.308232 against the full safe set. A terminal analysis developed afterwards on the same data is exploratory (Appendices~\ref{app:return-validation} and~\ref{app:qualification-results}).

\section{Related Work}\label{sec:related}
\textbf{Safe identification and improvement.} SafeBAI \citep{wang2022best} uses controllable doses and known safe starting doses to identify the best attainable safe reward. Constrained identification learns feasibility and performance \citep{camilleri2022active,lardy2025constrained,cai2026constrained}, or recommends feasible mixtures \citep{carlsson2024pure}. Safe policy improvement \citep{thomas2015high,laroche2019safe} and constrained policy optimization \citep{achiam2017constrained} instead construct policies from data. Our setting fixes policies and scores, asking when risk evidence certifies an individually safe recommendation whose utility matches or exceeds that of every margin-safe alternative.

\textbf{Safe data collection.} Wan et al.\ \citep{wan2022safe}, SaVeR \citep{mukherjee2024saver} and SCOPE \citep{chen2025efficient} design safe collection for policy evaluation. OPB already combines a baseline with cost-constrained mixtures to optimize cumulative reward \citep{pacchiano2021stochastic,pacchiano2025contextual}. Conservative bandits and reinforcement learning constrain cumulative performance \citep{wu2016conservative,kazerouni2017conservative,garcelon2020conservative,yang2022reduction}. JACE instead studies valid stopping under per-round collection safety. The contribution is the stopping-cost analysis, not the baseline mixing rule.

\textbf{Sequential evidence and stopping.} Good-arm search \citep{kano2019good,katz2020true}, search/verification separation \citep{li2025nearoptimal,li2026closing} and anytime identification \citep{jourdan2026anytime} study evidence for recommendations. BAEC separates finding a qualifying arm from excluding all arms using two thresholds \citep{tabata2020bad}. These stopping costs count direct observations, whereas our acquisition rates depend on certificates. Building on off-policy confidence sequences \citep{karampatziakis2021off,waudby2024anytime}, anytime inference \citep{howard2021time,ramdas2023game,waudby2024estimating} and stopped-information arguments \citep{kaufmann2016complexity,saligrama2026commitment}, we account for state-dependent waiting above and a shared safety constraint below.

\section{Conclusion}\label{sec:conclusion}

Time-uniform risk certificates let JACE collect safely and certify when to stop. Matching worst-case bounds separate evidence requirements from certificate-dependent waiting. The priority separation shows when evidence ordering reduces cost. Historical certificates support direct deployment decisions, and computable deadlines give sufficient budgets for margin completion. The control studies distinguish online completion savings from the cost of certifying expected-return quality.

\textbf{Limitations and open questions.} The main guarantees assume fixed policies, stationary episode laws and frozen scores. We study two fixed control libraries, and priority gains depend on library structure. Expected-return validation can cost much more than completion. Finite-budget full-safe quality with insufficient history, tighter instance-specific deadlines and evaluation across independently trained libraries remain open. Appendix~\ref{app:safe-preparation} studies safe preparation from a qualified baseline. Appendix~\ref{app:drift-extension} gives expiring certificates under a known drift envelope.

\subsection*{AI use statement}
AI helps us polish our articles and correct grammatical errors. The authors take responsibility for all content and results.

\subsection*{Reproducibility statement}
The supplementary materials include the complete code for reproducing our experimental results.

\bibliographystyle{plain}
\bibliography{ref}

\appendix
\setlength{\parskip}{5pt plus 1pt minus 1pt}
\renewcommand{\floatpagefraction}{0.78}

\renewcommand{\theequation}{EC.\arabic{equation}}
\setcounter{equation}{0}

\newpage
\section{Proofs of the Main Results}\label{app:proofs}
We first specify the probability space and coverage event, then establish the certificate and allocation lemmas. These support the main safety theorem, completion bounds and their consequences. Proofs for JACE-MS remain separate in Appendix~\ref{app:multiscale}.

\subsection{Probability space and coverage event}\label{app:proof-mixture}\label{app:proof-local-score}
For each fixed policy, pre-generate an independent infinite episode stream and reveal its next unused observation when selected. This construction preserves the joint law of adaptive collection under Assumption~\ref{ass:setup}. On the local clock, $X_{j,n}$ are i.i.d. Bernoulli$(p_j)$; their global reveal times are adaptive. Conditioning on the policy draw gives~\eqref{eq:mixture-main}. This identity uses the protocol of executing \mbox{one~fixed~policy~per~complete~episode.}

Let $\F_0$ contain the frozen library, independent development and calibration data, and online settings. Write $\widetilde U_j$ for the online upper bounds before the baseline cap and define $\mathcal E_{\mathrm{on}}=\{\forall j,n:\ L_j(n)\le p_j\le\widetilde U_j(n)\}$. If the baseline lower certificate is omitted, set $L_0\equiv0$ and $\varepsilon_0^L=0$. \mbox{Lemma~\ref{lemma:grid}~and~a~union~bound~give}
\begin{align}\label{eq:online-coverage-budget}
\Pp(\mathcal E_{\mathrm{on}}^c\mid\F_0)\le\sum_{j=0}^K(\varepsilon_j^U+\varepsilon_j^L)\le\delta_{\mathrm{on}}:=\delta-\delta_0.
\end{align}
The deterministic budget cap allows the allocation among certificates to depend on $\F_0$. Calibration supplies $\mathcal E_{\mathrm{cal}}=\{p_0\le\beta_0\}$ with marginal probability at least $1-\delta_0$. On $\mathcal E_{\mathrm{cov}}:=\mathcal E_{\mathrm{cal}}\cap\mathcal E_{\mathrm{on}}$, the implemented bound $U_0=\min\{\beta_0,\widetilde U_0\}$ and all other bounds cover their risks. Total probability gives $\Pp(\mathcal E_{\mathrm{cov}})\ge1-\delta_0-\delta_{\mathrm{on}}=1-\delta$. Expected-time bounds hold pointwise in admissible frozen parameters; averaging over them requires \mbox{integrability~of~the~stated~cost~bound.}

\textbf{Presampled rollout streams.}\label{app:presampled}
Under Assumption~\ref{ass:setup}, generating policy-local episodes in advance does not change an adaptive experiment, provided unused episodes remain hidden and each execution reveals the next unused episode of the selected policy. To see this, pre-generate independent streams $(X_{j,n})_{n\ge1}$ and allocation uniforms $(Z_t)_{t\ge1}$. After any revealed history and policy draw $J_t=j$, the unrevealed $X_{j,N_j(t-1)+1}$ is independent of that history and has law $\mathrm{Bernoulli}(p_j)$. Induction on $t$ gives the same transition kernel and history law as on-demand simulation. The identity includes decisions and stopping times. For finite streams, it holds for the experiment stopped before the first request beyond a stored capacity; exhaustion is not a statistical stopping decision. Sharing streams across methods preserves each method's marginal law and induces the pairing used for comparisons. It does not require revealing another method's observations or guarantee variance reduction for every contrast \citep{ng2000pegasus,yadav2026common}.

\subsection{Proof of Lemma~\ref{lemma:grid}}\label{app:proof-grid}\label{app:rr-algorithm}\label{app:v2}
Write $\mathcal G=\{0=g_0<\cdots<g_{n_g-1}=1\}$ and let $\mathcal R_n$ contain every point whose evidence has crossed its threshold by local count $n$. Define
\begin{align}\label{eq:grid-update}
r_n=\max\bigl(\{i:g_i\notin\mathcal R_n\}\cup\{-1\}\bigr),\qquad U_n=g_{\min(r_n+1,n_g-1)}.
\end{align}
Rejections are permanent. The reflected construction on $1-X$ gives $L_n=1-U_n^{\mathrm{ref}}$, with reflected grid $1-\mathcal G$. Thus $U_n$ is nonincreasing and $L_n$ nondecreasing on every path. Implement reflection and the strict test $L_j>\theta$ using stored grid indices, so floating-point subtraction \mbox{cannot~turn~equality~into~strict~exceedance.}

\begin{lemma}[Anytime coverage]\label{lemma:grid}
Let $\varepsilon\in(0,1)$. Suppose stakes are predictable and nonnegative, with $\lambda_n(q)\le c/(1-q)$ for $q<1$, $0<c<1$, and finite stakes at $q=1$. For a fixed convex mixture of such capital processes and rejection level $1/\varepsilon$,~\eqref{eq:grid-update} satisfies $\Pp(\forall n:p\le U_n)\ge1-\varepsilon$.
\end{lemma}
\begin{proof}
At a true null $q\le p$, each multiplier is nonnegative and has conditional expectation $1+\lambda_n(q)(q-p)\le1$. The capital and any fixed convex mixture are nonnegative supermartingales initially equal to one. For $q_*:=\max\{g\in\mathcal G:g\le p\}$, Ville's inequality bounds the probability of ever rejecting $q_*$ by $\varepsilon$. While $q_*$ remains, its successor is at least $p$. At $p=1$, the capital at $q=1$ stays one. This single true-null argument requires neither monotonic evidence across $q$ nor a grid union bound.
\end{proof}

\textbf{Implemented upper hedge.}
After $n$ local observations maintain a Welford mean and centered sum of squares $(\widehat\mu_n,M_{2,n})$. For choosing a stake while $n<2$, use mean $1/2$ and variance one; otherwise use the empirical mean and $\widehat v_n=\max\{M_{2,n}/(n-1),10^{-8}\}$. Set
\begin{align}\label{eq:agrapa-implemented}
\lambda_{n+1}^{\mathrm{ag}}(q)&=\min\left\{\frac{(q-\widehat\mu_n)_+}{\widehat v_n+(q-\widehat\mu_n)^2},\frac{1/2}{1-q}\right\},\nonumber\\
K_{n+1}^{\mathrm{ag}}(q)&=K_n^{\mathrm{ag}}(q)[1+\lambda_{n+1}^{\mathrm{ag}}(q)(q-X_{n+1})].
\end{align}
At $q=1$, omit the infinite cap. Moments update after the observation. The upper capital is $K^{\mathrm{hed}}=(K^{\mathrm{mix}}+K^{\mathrm{ag}})/2$. The lower certificate uses $K^{\mathrm{mix}}$ alone on the reflected stream. Both satisfy Lemma~\ref{lemma:grid}. Pathwise,
\begin{align}\label{eq:hedge-domination}
U_n^{\mathrm{hed},\varepsilon}\le\min\{U_n^{\mathrm{mix},\varepsilon/2},U_n^{\mathrm{ag},\varepsilon/2}\}.
\end{align}
Indeed, either component crossing $2/\varepsilon$ forces the hedge across $1/\varepsilon$. Since adaptive stakes depend on $q$, the algorithm checks all grid points; it does not infer rejection above $\beta$ merely from the full hedge crossing at $\beta$.

\subsection{Proof of Lemma~\ref{lemma:probe-rate}}\label{app:allocation}
At all-floor allocation, with $b\le\beta_0$ and $U_j\le1$,
\begin{align}\label{eq:floor-feasible}
b+w_{\min}\sum_{j\in A_t}(U_j-b)\le\beta_0+K w_{\min}(1-\beta_0)\le\beta_0+\rho s<\beta.
\end{align}
The mass constraint is feasible because $(K+1)w_{\min}\le\rho<1$. Solving the affine risk constraint for a priority candidate with $v=U_h>\beta$ gives~\eqref{eq:wrule}.

\begin{lemma}[Priority sampling probability]\label{lemma:probe-rate}
On every path, any priority candidate $h$ satisfies~\eqref{eq:probe-rate}.
\end{lemma}
\begin{proof}
Let $f=(|A_t|-1)w_{\min}$ be the other candidates' floor mass. The risk endpoint in~\eqref{eq:wrule} is at least $\phi(b)=[\beta-b-f(1-b)]/(v-b)$. Its derivative has the sign of $(\beta-v)-f(1-v)\le0$. Therefore
\begin{align}
\phi(b)\ge\phi(\beta_0)\ge\frac{(1-\rho)s}{v-\beta_0}.
\end{align}
The mass endpoint is at least $1-\rho$, which is no smaller than this last quantity since $v>\beta$. Feasibility also gives $w_{t,h}\ge w_{\min}$.
\end{proof}

\subsection{Proof of Theorem~\ref{thm:joint}}\label{app:proof-joint}
\begin{proof}[Proof of Theorem~\ref{thm:joint}]
On $\mathcal E_{\mathrm{cov}}$, the baseline cap is valid, every eligible deployment has $p_{d_t}\le\beta$, and~\eqref{eq:mixture-main} together with the allocation constraint gives $r_t\le\beta$ at every round. Safe candidates cannot be eliminated since $L_j\le p_j\le\beta$.

If $\mathsf Q_t$ holds and a candidate has $p_j\le\theta$, then $L_j\le\theta$. Such a candidate cannot have utility above $u_{d_t}$ by~\eqref{eq:observable-quality}. The baseline is always eligible, proving $u_{d_t}\ge u_\eta$.

At every decision from round one, $\mathsf Q_t$ is equivalent to $V_t=\emptyset$ on every path. One direction follows immediately from the definition of $V_t$. Conversely, a higher-utility candidate with $L_j\le\theta$ cannot have been eliminated, because elimination requires the permanently maintained inequality $L_j>\beta>\theta$. It cannot be certified and active, by maximality of $u_{d_t}$. It must therefore be in $V_t$.

On coverage, eligible sets expand among safe policies, deployment utility does not decrease, and both certificate bounds move monotonically. Hence $V_t$ only shrinks and remains empty after its first empty state. When baseline fallback is used,~\eqref{eq:floor-feasible} gives $r_t\le\beta_0+\rho s$. All \mbox{statements~use~the~same~coverage~event.}
\end{proof}

\subsection{Continuing to strict identification}\label{app:continuation-proof}
\begin{proposition}[Safe continuation after completion]\label{prop:continuation}
Run the strict-identification protocol of Appendix~\ref{app:strict-continuation} under the assumptions of Theorem~\ref{thm:joint}. Up to its stopping time, it retains joint safety and valid margin declarations at level $1-\delta$, and any strict positive or negative answer is correct on the same event. With identical initial information and random streams, its history agrees with Algorithm~\ref{alg:loop} until the first margin completion or strict answer, whichever occurs first. If a strict answer cannot precede margin completion, the first completion costs are pathwise equal and Theorem~\ref{thm:completion} and its corollaries transfer under their stated conditions. This condition holds when all nonbaseline utilities are equal and greater than $u_0$, as in the identification benchmarks.
\end{proposition}
\begin{proof}
Before the first margin declaration or strict answer, the two runs have identical working sets and transition rules. Induction with common allocation uniforms and policy-local observations yields identical histories up to that time, without conditioning on coverage. With equal nonbaseline utilities above $u_0$, a positive answer attains the largest library utility and a negative answer leaves no active candidate. Either implies $V_t=\emptyset$ on every path. Thus strict stopping cannot precede margin completion in this case.

After margin completion, every continuation priority has $U_j>\beta$ and uses~\eqref{eq:wrule}, so the certificate risk constraint and sampling floors remain feasible. On joint coverage, $r_t\le\beta$ and every eligible deployment is safe. A positive identification has $p_j\le U_j\le\beta$. A negative identification has $p_j\ge L_j>\beta$ for every nonbaseline policy. The quality proof uses certificates and maximal-utility deployment, not the collection priority set.

The smaller post-completion risk bound $\beta_0+\rho s$ specifically requires baseline fallback. The pathwise equality transfers first-completion bounds, not bounds on the additional time to strict identification.
\end{proof}

\textbf{Scope of early screening.}\label{app:screening-scope}
At the first decision, no candidate with $u_j>u_0$ is filtered because $U_j=1$ and $L_j=0<\theta$. More generally, on $\mathcal E_{\mathrm{cov}}$, any candidate with $p_j\le\theta$ and $u_j>u_{d_t}$ belongs to $V_t$. Indeed, $L_j\le p_j\le\theta$ prevents elimination and margin screening. If $U_j\le\beta$, maximality of the deployed utility would contradict $u_j>u_{d_t}$. Thus $U_j>\beta$ and every priority condition holds. This is preservation of a still-better margin-safe comparator, not a guarantee that every such policy must be sampled or deployed: a \mbox{later~incumbent~can~dominate~its~utility.}

For $p_j\in(\theta,\beta]$, valid bounds can satisfy $\theta<L_j\le p_j\le\beta<U_j$. Margin screening then removes priority while retaining the sampling floor. Such a candidate can have arbitrarily high utility, so completion relative to $u_\eta$ need not attain the best utility among all policies with $p_j\le\beta$. This limitation does not require a coverage failure or vanish merely because \mbox{the~margin~is~numerically~small.}

Permanent elimination is different: $L_j>\beta$ cannot occur for a safe candidate on coverage. Outside that event, erroneous elimination remains possible. Continued floor sampling does not undo a declaration already made, and a first-certification guarantee requires both continued collection and the resolution condition in Proposition~\ref{prop:first}. Finally, all utility statements concern frozen $u_j$. A truly higher-return policy can receive $u_j\le u_0$ through development estimation error and lose priority immediately. Freezing utility estimates does not certify \mbox{their~ranking~by~true~expected~return.}

\begin{corollary}[Transfer to expected returns]\label{cor:return-transfer}
Under the conditions of Theorem~\ref{thm:joint}, let $\mu_j$ be policy $j$'s finite expected return. Suppose that, for some $\epsilon_u\ge0$ and $0<\alpha<1-\delta$, the frozen utilities satisfy
\begin{align}
\Pp\left(\max_{0\le j\le K}|u_j-\mu_j|\le\epsilon_u\right)\ge1-\alpha.
\end{align}
With probability at least $1-\delta-\alpha$, every completion declaration returns a safe policy $d$ satisfying
\begin{align}
\mu_d\ge\max\bigl(\{\mu_0\}\cup\{\mu_j:p_j\le\theta,\ j\ge1\}\bigr)-2\epsilon_u.
\end{align}
\end{corollary}
\begin{proof}
Intersect the simultaneous utility-accuracy event with the joint event in Theorem~\ref{thm:joint}; a union bound gives probability at least $1-\delta-\alpha$, without requiring independence between these events. Let $j^\star$ maximize expected return over the baseline and margin-safe candidates. At every completion declaration, the existing utility guarantee gives $u_d\ge u_{j^\star}$, and therefore
\begin{align}
\mu_d\ge u_d-\epsilon_u\ge u_{j^\star}-\epsilon_u\ge\mu_{j^\star}-2\epsilon_u.
\end{align}
Safety follows on the same event. The simultaneous utility-error bound is an additional assumption; the reported development means alone do not supply a numerical value for $\epsilon_u$.
\end{proof}

\textbf{Notation for the completion bounds.}\label{app:time}
Throughout this appendix, the library, utilities, grid, stakes and positive budgets are fixed. Write $a=1-\rho$, $v_j=p_j(1-p_j)$ and $r_{\mathrm{cfg}}=h+5\lambda_{\min}$. The two-threshold results assume~\eqref{eq:resolution}; the first-certification result in Appendix~\ref{app:first} only needs an appropriate stake at $\beta$. \mbox{No~local-sample~priority~cap~is~enabled.}

\subsection{Proof of Lemma~\ref{lemma:deadline}}\label{app:local-deadline}
\begin{lemma}[Sample bound for risk testing]\label{lemma:deadline}
Let $\varepsilon,\alpha\in(0,1)$. For a grid point $q>p$, set $d=q-p$, $v=p(1-p)$ and $\lambda^*=\min\{1/2,d/[4(v+d^2)]\}$. Suppose a geometric stake $\lambda\in[\lambda^*/2,\lambda^*]$ has weight $\omega>0$. If $L\ge\max\{\log[2/(\varepsilon\omega)],\log(1/\alpha)\}$, then with probability at least $1-\alpha$, $q$ and every higher grid point are permanently rejected by
\begin{align}\label{eq:deadline}
n_q=\left\lceil128\left(\frac{v}{d^2}+\frac1d\right)L\right\rceil.
\end{align}
This holds for the upper hedge and, conservatively, \mbox{for~the~pure~geometric~reflected~certificate.}
\end{lemma}
\begin{proof}
Let $Y=\log[1+\lambda(q-X)]$. Since $\lambda\le1/2$ and $\log(1+x)\ge x-x^2$ for $x\ge-1/2$,
\begin{align}
\mu:=\E Y\ge\lambda d-\lambda^2(v+d^2)\ge3\lambda d/4.
\end{align}
The two possible increments differ by at most $2\lambda$, giving $\operatorname{Var}(Y)\le4\lambda^2v$ and $|Y-\mu|\le2\lambda$. Bernstein's inequality yields
\begin{align}\label{eq:local-tail}
\Pp\left(\sum_{i=1}^nY_i<n\lambda d/2\right)\le\exp\left(-\frac{nd^2}{128(v+d)}\right).
\end{align}
Also $1/(\lambda d)\le8v/d^2+12/d$. At $n_q$, the evidence exceeds $2/(\varepsilon\omega)$ except with probability $\alpha$, so the hedge exceeds $1/\varepsilon$. A fixed nonnegative stake has capital nondecreasing in $q$ on the same data. Thus the same component rejects all higher grid points simultaneously, regardless of whether the adaptive component is monotone. Permanent rejection preserves the conclusion.
\end{proof}
For Bernoulli observations $\lambda^*\ge d/5$, so $\lambda_{\min}\le d/5$ is sufficient for the required stake to exist. Applying the lemma at $q=\beta$ proves certification without a mesh condition involving $\beta-p$.

\subsection{Proof of Lemma~\ref{lemma:width}}\label{app:width}
\begin{lemma}[Time-uniform confidence widths]\label{lemma:width}
For $\gamma\in(0,1)$ put $\ell=\log[16Kn_g/(\varepsilon_{\min}\omega_{\min}\gamma)]$ and
\begin{align}\label{eq:width-envelope}
b_j(n)=512\left[\sqrt{\frac{v_j\ell}{n}}+\frac{\ell}{n}\right],\qquad n\ge1.
\end{align}
With probability at least $1-\gamma/2$, simultaneously over candidates and local counts,
\begin{align}\label{eq:width-bounds}
U_j(n)\le\min\{1,p_j+b_j(n)+r_{\mathrm{cfg}}\},\quad
L_j(n)\ge\max\{0,p_j-b_j(n)-r_{\mathrm{cfg}}\}.
\end{align}
\end{lemma}
\begin{proof}
For each upper or reflected grid target at distance at least $5\lambda_{\min}$ from its local mean, apply Lemma~\ref{lemma:deadline} with failure probability $\gamma/(4Kn_g)$. This is a finite union over permanent rejection deadlines. For a fixed $n$, choose the first grid point at least $p_j+\max\{5\lambda_{\min},b_j(n)\}$. If it exists, its distance $d\ge b_j(n)$ gives $128v_j\ell/d^2\le n/2048$ and $128\ell/d\le n/4$. Existence also implies $b_j(n)\le1$, hence $n\ge512\ell$, which absorbs the ceiling in~\eqref{eq:deadline}. The successor upper bound is at most this target, and its distance is at most $b_j(n)+5\lambda_{\min}+h$. If the target does not exist, the claimed upper bound is at least one. Reflecting the argument gives the lower bound. No union \mbox{over~random~stopping~times~is~used.}
\end{proof}

For each candidate define its permanent local exit time
\begin{align}\label{eq:local-exit}
M_j=\inf\{n\ge0:U_j(n)\le\beta\ \text{or}\ L_j(n)>\theta\}.
\end{align}
These local states are defined on the entire potential stream, whether or not the online run reveals them. If $g_j=\beta-p_j$, use the upper target $\beta$ and budget $\varepsilon_j^\star=\varepsilon_j^U$; otherwise use the reflected target $1-q_\theta$ and $\varepsilon_j^\star=\varepsilon_j^L$. Under~\eqref{eq:resolution}, $g_j\ge\eta_{\mathrm{eff}}/2$, so $\lambda_{\min}\le g_j/5$. Choose a stake index $m(j)$ satisfying Lemma~\ref{lemma:deadline} in this direction. Moreover,
\begin{align}\label{eq:resolution-consequences}
r_{\mathrm{cfg}}\le3g_j,\qquad (p_j-\beta)_+\le g_j,\qquad R_j\ge1.
\end{align}
The use of $q_\theta>\theta$ is essential: rejecting the reflected target yields $L_j\ge q_\theta>\theta$. A one-cell margin with $q_\theta=\beta$ would leave zero drift at $p_j=\beta$.

Let $L_0=\log[4/(\varepsilon_{\min}\omega_{\min})]$ and $r_j=128R_j$. The local tail argument gives
\begin{align}\label{eq:exit-tail}
\Pp(M_j>n)\le e^{-n/r_j},\qquad n\ge N_j:=\lceil r_jL_0\rceil.
\end{align}
For the selected component, let $S_n$ be its log-capital and $\mu_j=\E(S_n-S_{n-1})>0$. Set $b_j^*=\log[2/(\varepsilon_j^\star\omega_{m(j)})]$ and $T_j=\inf\{n:S_n\ge b_j^*\}$. Then $M_j\le T_j$, and positive overshoot is at most $1/2$. Bounded-stopping Wald gives $\mu_j\E(T_j\wedge n)=\E S_{T_j\wedge n}\le b_j^*+1/2$. Since $\mu_j^{-1}\le16R_j$, $\varepsilon_j^\star\ge\varepsilon_{\min}$ and $\omega_{m(j)}\ge\omega_{\min}$, monotone convergence yields
\begin{align}\label{eq:exit-mean}
\E M_j\le16R_j\left[\log\frac{2}{\varepsilon_{\min}\omega_{\min}}+\frac12\right].
\end{align}
Thus local evidence \mbox{is~finite~even~on~coverage-failure~paths.}

\subsection{Proof of Theorem~\ref{thm:completion}}\label{app:waiting}
This proof analyzes Algorithm~\ref{alg:loop} with baseline fallback after completion. Let $A_\infty=\sum_{t\ge1}\ind\{V_t\ne\emptyset\}$ count all its nonempty-priority rounds from initialization. Every priority candidate belongs to $I_+$ and has local count $n<M_j$. Local counts never decrease, even if an incorrectly certified policy is later eliminated \mbox{and~a~utility-filtered~candidate~regains~priority.}

Condition on all potential observation streams, fixing $U_j(n)$ and $M_j$. Selection randomization remains independent. For each candidate and count layer, pre-generate independent uniform random variables for its successive priority attempts. By Lemma~\ref{lemma:probe-rate}, an attempt succeeds with probability at least $as/[\max\{\beta,U_j(n)\}-\beta_0]$. A success leaves the layer permanently. Floor observations or other exits can only shorten its occupancy. Geometric comparison and Tonelli's theorem therefore give
\begin{align}\label{eq:waiting-identity}
\E A_\infty\le\frac1{as}\sum_{j\in I_+}\E\sum_{n<M_j}[\max\{\beta,U_j(n)\}-\beta_0].
\end{align}
This conditions on observation streams, not on future coverage, and does not assert that \mbox{the~actual~adaptive~waits~are~independent.}

To evaluate~\eqref{eq:waiting-identity}, define
\begin{align}
L_n&=\log\frac{16n_g(n+1)^2}{\varepsilon_{\min}\omega_{\min}},\qquad
q_j(n)=\begin{cases}1,&n<N_j,\\e^{-n/r_j},&n\ge N_j,\end{cases}\\
f_j(n)&=s+(p_j-\beta)_++r_{\mathrm{cfg}}+
\min\left\{1,512\left[\sqrt{\frac{v_jL_n}{n}}+\frac{L_n}{n}\right]\right\}.
\end{align}
The one-candidate width argument with failure budget $(n+1)^{-2}$ gives an upper-width failure probability at most that value. On its complement, the cost is at most $f_j(n)$; on failure it is at most one. Combining with~\eqref{eq:exit-tail}, without independence, yields
\begin{align}\label{eq:waiting-series}
\E A_\infty\le\frac1{as}\sum_{j\in I_+}\left[1-\beta_0+
\sum_{n\ge1}\{f_j(n)q_j(n)+(n+1)^{-2}\}\right].
\end{align}
The series is finite. To expose its confidence dependence, write $\overline L=\log[16n_g(1+\max_{j\in I_+}N_j)^2/(\varepsilon_{\min}\omega_{\min})]$. Below $N_j$, use $L_n\le\overline L$ and
\begin{align}\label{eq:truncated-sums}
\sum_{n=1}^{m}n^{-1/2}&\le2\sqrt m,\nonumber\\
\sum_{n=1}^{m}\min\{1,A/n\}&\le A[1+\log_+(m/A)]+1\quad(A\ge1).
\end{align}
Since $N_j\le129R_jL_0$ and $\overline L\ge L_0$, the square-root contribution is at most $1024\sqrt{v_j\overline L N_j}$ and the harmonic contribution at most $C\overline L\log(eR_j)$. This truncation prevents an unnecessary factor $\log L_0$.

Above $N_j$, $L_n/n$ decreases, so $f_j(n)\le f_j(N_j)$. The exponential tail sum is at most $(r_j+1)e^{-N_j/r_j}$, and its total contribution is bounded by
\begin{align}
C\left[sN_j+g_jN_j+\sqrt{v_j\overline L N_j}+\overline L\right].
\end{align}
Using $\sqrt{v_jR_j}\le H_j/g_j$ and~\eqref{eq:resolution-consequences}, we obtain
\begin{align}\label{eq:expected-priority}
\E A_\infty\le\frac{C\overline L}{a}\left[\sum_{j\in I_+}\frac{H_j}{g_j^2}
+\frac1s\sum_{j\in I_+}\left(\frac{H_j}{g_j}+\log(eR_j)\right)\right].
\end{align}
Finally $1+N_j\le130R_{\max}L_0$ and $\log L_0\le L_0$ imply $\overline L\le8\Lambda$. Absorb the factor into $C$. Actual priority executions are separately bounded by $\E N_{\mathrm{pri}}\le\sum_{j\in I_+}\E M_j$; they are not the same object as $A_\infty$.

\begin{proof}[Proof of Theorem~\ref{thm:completion}]
At every decision, $\mathsf Q_t$ is equivalent to $V_t=\emptyset$ by the pathwise argument in Appendix~\ref{app:proof-joint}. Consequently every one of the $\tau_Q-1$ rounds preceding the first declaration has nonempty priority. Thus $T_Q\le A_\infty$ on every path, even if erroneous elimination subsequently lowers deployment utility and makes priority nonempty again. Equation~\eqref{eq:expected-priority} proves~\eqref{eq:main-upper}. Its finite right-hand side also proves $\Pp(\tau_Q=\infty)=0$. On $\mathcal E_{\mathrm{cov}}$, priority only shrinks, so $T_Q=A_\infty$, and Theorem~\ref{thm:joint} supplies quality \mbox{and~fallback~from~the~first~declaration.}

If $I_+=\emptyset$, baseline deployment already dominates every utility at decision one, and $V_1=\emptyset$. Otherwise, the argument charges only candidates in $I_+$ because $u_{d_t}\ge u_0$ on every path, including coverage failures. This is the step that permits charging the whole run, rather than a segment following first certification. No assumption on $\tau_0$ is used.

Finally, $H_j\le\beta+2g_j$, $g_j\ge\eta_{\mathrm{eff}}/2$ and $\eta_{\mathrm{eff}}<\beta$ imply $H_j/g_j^2\le8\beta/\eta_{\mathrm{eff}}^2$ and $H_j/g_j\le4\beta/\eta_{\mathrm{eff}}$. These inequalities give~\eqref{eq:upper-scale} with the stated logarithmic factors. All expectations average the original online \mbox{randomness,~not~a~selected~successful~history.}
\end{proof}

\subsection{Proof of Corollary~\ref{cor:configured-rate}}\label{app:configured-rate}
\begin{corollary}[Logarithmic configuration overhead]\label{cor:configured-rate}
Under Assumption~\ref{ass:setup}, take a structural baseline and the parameter range of Theorem~\ref{thm:lower}. Fix constants $\rho,\alpha\in(0,1)$ independently of the problem parameters. Set
\begin{align}\label{eq:configured-grid}
D=\lceil4/\eta\rceil,\qquad
\mathcal G=\{i/D:0\le i\le D\}\cup\{\theta,\beta\}.
\end{align}
Let $m_\star$ be the smallest nonnegative integer with $2^{-m_\star-1}\le\eta_{\mathrm{eff}}/10$. Use $\lambda_m=2^{-m-1}$ for $0\le m\le m_\star$ and
\begin{align}\label{eq:configured-budgets}
\omega_m&=\frac{m_\star+2}{(m_\star+1)(m+1)(m+2)},\\
\delta_0&=0,\qquad
\varepsilon_j^U=\frac{\alpha\delta}{K+1},\qquad
\varepsilon_j^L=\frac{(1-\alpha)\delta}{K+1},\quad 0\le j\le K.
\end{align}
Then~\eqref{eq:resolution} holds and, for a constant $C_{\rho,\alpha}$ depending only on the fixed fractions,
\begin{align}\label{eq:configured-upper}
\E T_Q\le C_{\rho,\alpha}K\log\frac{e(K+1)}{\delta\eta}
\left[\frac{\beta}{\eta^2}+\frac{\beta}{s\eta}\log\frac e\eta\right].
\end{align}
Together with Theorem~\ref{thm:lower}, this gives matching worst-case scales up to logarithmic factors in its stated parameter range.
\end{corollary}
\begin{proof}
Adding $\theta,\beta$ cannot increase the uniform grid spacing, so $h\le\eta/4$, $n_g\le D+3$, and $\eta_{\mathrm{eff}}\ge\eta-h\ge3\eta/4$. Thus the resolution conditions hold. Minimality gives $m_\star+1=O(\log(e/\eta))$. The weights sum to one and $\omega_{\min}=(m_\star+1)^{-2}$, while $\varepsilon_{\min}=\min\{\alpha,1-\alpha\}\delta/(K+1)$. Since $g_j\ge3\eta/8$ and $R_j\le\eta_{\mathrm{eff}}^{-2}+2\eta_{\mathrm{eff}}^{-1}$, we have $R_{\max}=O(\eta^{-2})$ and $\Lambda=O_\alpha(\log[e(K+1)/(\delta\eta)])$. Finally, $H_j\le\beta+2g_j$ and $\eta\le\beta/2$ give $H_j/g_j^2=O(\beta/\eta^2)$, $H_j/g_j=O(\beta/\eta)$ and $\log(eR_j)=O(\log(e/\eta))$. Substitute into~\eqref{eq:main-upper}, use $K_+\le K$ and absorb the fixed fractions. If $K_+=0$, the claim follows from $T_Q=0$.
\end{proof}

\textbf{Initialization and comparison scope.}\label{app:initialization}
Theorems~\ref{thm:completion} and~\ref{thm:lower} can be compared using only a structural safe baseline and fresh candidate streams. No auxiliary policy is certified in advance. In the lower-bound family, $K=M$, $u_0=0$ and all candidate utilities are one. Under $P^0$, every candidate is unsafe; declaring the baseline is correct only after collecting evidence sufficient to rule out the positive alternatives. Under $P^j$, candidate $j$ is margin-safe and must be selected by any correct declaration. Baseline information and external randomization have \mbox{the~same~law~throughout~the~family.}

The upper bound additionally permits independent baseline calibration, with the joint probability accounting described in Appendix~\ref{app:proof-mixture}. The lower bound uses the stronger structural baseline information, so its cost remains necessary on that subclass. Frozen utilities simplify the reward-learning problem. These results do not provide an instance-optimal characteristic time, a comparison to arbitrary side information, or a uniform conditional remaining-time guarantee at every realized history. Replacing unknown risks by empirical risks in the bound \mbox{does~not~create~such~a~guarantee.}

\subsection{Completion with a certified auxiliary}\label{app:certified-start}
\begin{corollary}[A common certified start]\label{cor:certified-start}
Take the parameter range of Theorem~\ref{thm:lower} and the resolution conditions~\eqref{eq:resolution}. Add to its instance family one auxiliary policy $a$ with $p_a=\beta_0$ and $u_a=u_0=0$, alongside the $M$ fresh utility-one candidates. Supply the structural certificate $U_a(0)=\beta$, with initial capitals one and grid points at or above $\beta$ rejected. The auxiliary's initialization and episode law are identical under every instance and reveal no candidate information. Use the floor~\eqref{eq:floor} and certificate budgets for $K=M+1$. Then JACE satisfies Theorem~\ref{thm:joint} and~\eqref{eq:main-upper} with $I_+$ consisting of the $M$ fresh candidates. Every jointly valid completion method on this augmented family still satisfies~\eqref{eq:main-lower}. Costs start after the auxiliary certificate is supplied.
\end{corollary}
\begin{proof}
Every initially rejected auxiliary grid point is strictly above $p_a$, since $\beta_0<\beta$. The structural cap is valid and subsequent certificates use fresh observations, so the joint-coverage and allocation proofs remain valid with $K=M+1$. The auxiliary never belongs to $V_t$, because $u_a=u_0\le u_{d_t}$. Every priority round therefore still charges a local count $n<M_j$ of a fresh candidate. Lemma~\ref{lemma:probe-rate} accounts for the auxiliary's floor as part of the other active mass. The local deadlines and widths are unchanged, and the count-layer argument in Appendix~\ref{app:waiting} gives the stated upper bound. With the configured budgets, the added policy enters through $M+2$ in the logarithmic budget factor, not as another evidence-acquisition term.

For the lower bound, let $W_t$ be the total mass on the $M$ fresh candidates. Under $P^0$, both baseline and auxiliary have risk $\beta_0$, hence
\begin{align}
r_t=\beta_0+(s+\eta)W_t,\qquad
r_t\le\beta\ \Longrightarrow\ W_t\le s/(s+\eta).
\end{align}
Auxiliary observations and its supplied certificate contribute zero log-likelihood ratio between $P^0$ and $P^j$. A utility-zero declaration is correct under $P^0$ and incorrect under $P^j$, regardless of which zero-utility policy is returned. The stopped change-of-measure argument in Appendix~\ref{app:lower} thus gives exactly~\eqref{eq:main-lower}. This proves matching parameter scales for the common certified start without assigning zero cost to acquiring a certificate from data.
\end{proof}

\subsection{Proof of Corollary~\ref{thm:fromzero}}\label{app:fromzero}
\begin{proof}[Proof of Corollary~\ref{thm:fromzero}]
Once every $j\in I_+$ has reached $M_j$, $\mathsf Q_t$ must hold at the next decision: a higher-utility candidate not screened by its lower bound is certified; if active it would participate in maximal-utility deployment, and if eliminated its lower bound exceeds $\beta>\theta$.

Reserve disjoint intervals of length $w_{\min}$ for the $K$ candidates in each fresh uniform selection draw. Their total length is below one. Before a candidate exits, it remains active and its interval forces its execution. After exit, retain interval hits only as a comparison count. Thus each comparison count $B_j(t)$ is marginally $\operatorname{Bin}(t,w_{\min})$; cross-candidate independence is unnecessary.

Let $r_{\max}=128\overline R$, $z=\log(2K_+)+x$, and
\begin{align}
n=\lceil r_{\max}(L_0+z)\rceil,\qquad
T(x)=\left\lceil\frac{4r_{\max}}{w_{\min}}[L_0+\log(2K_+)+x]\right\rceil.
\end{align}
For $x\ge0$, $T(x)w_{\min}\ge2n$ and $T(x)w_{\min}\ge8z$. Equation~\eqref{eq:exit-tail} and a Chernoff lower tail give, for each candidate,
\begin{align}
\Pp(\text{not exited by }T(x))\le\Pp(M_j>n)+\Pp(B_j(T(x))<n)\le2e^{-z}.
\end{align}
A union bound gives $\Pp(\tau_Q-1>T(x))\le e^{-x}$. No independence between exit times and selection counts is asserted. Integrating this tail, including the ceiling, proves~\eqref{eq:fromzero}. The quality statement uses the same event $\mathcal E_{\mathrm{cov}}$ as Theorem~\ref{thm:joint}.
\end{proof}
Since $p_j(1-p_j)\le1/4$ and $g_j\ge\eta_{\mathrm{eff}}/2$, $R_j\le\overline R$, so all parameters in this tail bound are known. This conservative bound applies to any allocation retaining the floors; it does not replace the refined waiting integral in Theorem~\ref{thm:completion}. It does not require $\tau_0<\infty$.

\subsection{Proof of Proposition~\ref{prop:first}}\label{app:first}
\begin{proposition}[First candidate certification]\label{prop:first}
Suppose a candidate has $p_*=\beta-\Delta_*<\beta$, $\beta\in\mathcal G$ and $\lambda_{\min}\le\Delta_*/5$. For $\gamma,\zeta\in(0,1)$ let
\begin{align}
n_*&=\left\lceil128\left[\frac{p_*(1-p_*)}{\Delta_*^2}+\frac1{\Delta_*}\right]
\log\frac2{\varepsilon_*^U\omega_{\min}\gamma}\right\rceil,\\
T_*&=\left\lceil\frac{2n_*+8\log(1/\zeta)}{w_{\min}}\right\rceil.
\end{align}
If collection continues as specified in the algorithm rather than being externally terminated at declaration, then with probability at least $1-\delta-\gamma-\zeta$, joint safety holds and a nonbaseline certificate is obtained by $T_*$. Other candidate risks are arbitrary.
\end{proposition}
\begin{proof}
Lemma~\ref{lemma:deadline} at $q=\beta$ supplies the target's local deadline. On coverage it cannot be eliminated and its pre-certification probability is at least $w_{\min}$. Pre-generate floor comparison counts before intersecting with coverage. Their binomial lower tail, by the same Chernoff argument as above, contributes at most $\zeta$. Combining the events proves the claim. The target deadline needs neither a target-gap mesh \mbox{restriction~nor~a~grid-size~union~bound.}
\end{proof}

For a high-probability bound from initialization, use $\ell$ from Lemma~\ref{lemma:width} and $m_j=\lceil128R_j\ell\rceil$. With probability at least $1-\gamma$, all width bounds hold and each candidate exits by $m_j$. Define
\begin{align}
d_j(0)&=1-\beta_0,\quad d_j(n)=\max\{\beta,\min\{1,p_j+b_j(n)+r_{\mathrm{cfg}}\}\}-\beta_0,\\
\nu_j(n)&=\max\{w_{\min},as/d_j(n)\},\quad
\nu_* =\max\{w_{\min},as/(1-\beta_0)\},\\
S&=\sum_{j\in I_+}\sum_{n<m_j}\nu_j(n)^{-1},\quad
B=\left\lceil2S+\frac2{\nu_*}\log\frac1\zeta\right\rceil.
\end{align}
The count-layer coupling bounds priority attempts by independent geometric comparison variables with parameters $\nu_j(n)$. For $\lambda=\nu_*/2$, their log moment-generating functions are at most $2\lambda/\nu_j(n)$. Chernoff's inequality gives $A_\infty\le B$ except with additional probability $\zeta$. Thus, with probability at least $1-\delta-\gamma-\zeta$, $\tau_Q\le1+B$, all subsequent deployments attain $u_\eta$, and baseline-fallback collection risk is at most $\beta_0+\rho s$. The comparison variables are generated independently of local streams before event intersection. This is a joint-probability statement from initialization, without conditioning on \mbox{a~selected~history~or~future~coverage.}

\subsection{Actual catastrophe counts}\label{app:catastrophes}
For continued collection with baseline fallback after completion, let $C_n=\sum_{t=1}^nX_t$ and $V_n=\sum_{t=1}^nr_t$, both measured from initialization. On the joint success event of the preceding high-probability bound, completion occurs after at most $B$ collection episodes. Theorem~\ref{thm:joint} therefore gives
\begin{align}
V_n\le b_n:=(\beta_0+\rho s)n+(1-\rho)s\min\{n,B\}.
\end{align}
For $\kappa\in(0,1)$ set $x_n=\log[\pi^2n^2/(6\kappa)]$. With joint probability at least $1-\delta-\gamma-\zeta-\kappa$, simultaneously for every $n\ge1$,
\begin{align}\label{eq:catastrophe-bound}
C_n\le b_n+\sqrt{2b_nx_n}+x_n/3.
\end{align}
Indeed, for Bernoulli $X$ with conditional mean $r$, $\E[e^{\lambda X}\mid\F]\le\exp[(e^\lambda-1)r]$. Thus $\exp[\lambda C_n-(e^\lambda-1)V_n]$ is a nonnegative supermartingale from initialization. The inequality $e^\lambda-1-\lambda\le\lambda^2/[2(1-\lambda/3)]$ and the choice $\lambda=t/(1+t/3)$, $t=\sqrt{2x/b_n}$, give a tail $e^{-x}$ for exceeding $b_n+\sqrt{2b_nx}+x/3$ while $V_n\le b_n$. A union bound over $n$ proves the result without conditioning on future coverage. This is an absolute risk-envelope bound, not a predicted percentage improvement over a comparator. Empirical catastrophe comparisons require \mbox{the~same~episode~horizon~across~methods.}

\textbf{Limits of finite expected completion.}\label{app:failure-paths}
A declaration may be wrong on a probability-$\delta$ event. Finite expected declaration time therefore does not imply a finite unconditional expected hitting time of a truly optimal safe deployment. For example, choose a grid containing $q^+\in(\beta,1)$, one unique high-utility candidate with $0<p\le\theta$, and otherwise only low-utility certified policies. Along an all-catastrophe local prefix, a reflected geometric component at $1-q^+>0$ grows without bound. It eventually rejects that point and all higher reflected grid points, giving $L\ge q^+>\beta$ and permanent erroneous elimination. Upper certification does not occur on that prefix. The event has positive probability because the candidate retains a positive floor until elimination. Once removed, the unique correct target is never deployed, although the algorithm can declare completion. This distinction is intrinsic to permanent decisions \mbox{with~a~nonzero~allowed~error~probability.}

\subsection{Proof of Theorem~\ref{thm:lower}}\label{app:lower}
\begin{proof}[Proof of Theorem~\ref{thm:lower}]
Use the instance family and structural common initialization specified in the main text and Appendix~\ref{app:initialization}. Set $H=1$ with one action per policy and a Bernoulli catastrophe observation. Any remaining observation has the same conditional law given that indicator across instances. The full-feedback KL is therefore exactly the Bernoulli KL; no trajectory field additionally reveals the instance or risk parameter. Write $p_+=\beta+\eta$, $p_-=\beta-\eta$, $w_+=s/(s+\eta)$ and $d_+=\mathrm{kl}(p_+,p_-)$. If $\E^0(\tau_{\mathrm{dec}}-1)=\infty$, the conclusion is immediate; otherwise the declaration is almost surely finite under $P^0$.

Pre-generate the algorithm's external decision randomization, identically distributed under all instances. Do not include fresh policy-draw randomization in the past: conditional execution probabilities must remain $\Pp(J_t=j\mid\F_{t-1})=w_{t,j}$. Decisions and declarations are measurable before the current observation. Let $W_t$ be total allocation mass on the $M$ high-utility candidates. Under $P^0$, mixture risk is $\beta_0+(s+\eta)W_t$, so $W_t>w_+$ violates collection safety.

Let $\tau_{\mathrm{cap}}$ be the first decision with $W_t>w_+$ and stop the observed experiment at
\begin{align}
S_n=\min\{\tau_{\mathrm{dec}}-1,\tau_{\mathrm{cap}}-1,n\}.
\end{align}
If collection ends at declaration, extend the unobserved allocation sequence by baseline-only decisions. The stopping time $S_n$ is bounded, and every observation before it has $W_t\le w_+$ on every path, including safety failures. Define
\begin{align}
E_n=\{\tau_{\mathrm{dec}}\le n+1,\ \tau_{\mathrm{dec}}\le\tau_{\mathrm{cap}},\ u_d=0\}.
\end{align}
This event is measurable in the stopped history: declaration is known before the next observation; if an exposure violation stops first it is false; if the cap $n$ is reached, the next decision is already measurable. The weak inequality allows a declaration at the same decision as a proposed unsafe allocation, since that \mbox{allocation~has~not~yet~been~executed.}

Under $P^0$, joint correctness requires a utility-zero declaration without a preceding collection violation. Hence $a_n:=P^0(E_n)$ increases to at least $1-\delta$. Under $P^j$, $u_\eta=1$, so $P^j(E_n)\le\delta$. Only candidate $j$ has a different observation law. Bounded stopping and the likelihood-ratio chain rule \citep{kaufmann2016complexity} yield, for sufficiently large $n$ with $a_n>\delta$,
\begin{align}
d_+\E^0\sum_{t\le S_n}w_{t,j}
&=\mathrm{KL}(P^0|_{\F_{S_n}}\Vert P^j|_{\F_{S_n}})\\
&\ge\mathrm{kl}(a_n,P^j(E_n))\ge\mathrm{kl}(a_n,\delta).
\end{align}
The equality uses the fact that allocation rules agree at the same observed history and that expected execution counts equal expected predictable allocation mass. Sum over $j$ and apply the pathwise exposure cap:
\begin{align}
M\,\mathrm{kl}(a_n,\delta)\le d_+\E^0\sum_{t\le S_n}W_t
\le d_+w_+\E^0(\tau_{\mathrm{dec}}-1).
\end{align}
Letting $n\to\infty$ gives the first inequality in~\eqref{eq:main-lower}. We used only bounded stopped experiments; no finite expected stopping time \mbox{under~the~positive~alternatives~is~needed.}

For the explicit scale, Bernoulli KL satisfies $\mathrm{kl}(x,y)\le(x-y)^2/[y(1-y)]$. Thus
\begin{align}
d_+&\le\frac{4\eta^2}{(\beta-\eta)(1-\beta-\eta)},\qquad
(\beta-\eta)(1-\beta-\eta)\ge\beta/8,\\
\frac1{w_+d_+}&\ge\frac1{32}\left(\frac{\beta}{\eta^2}+\frac{\beta}{s\eta}\right).
\end{align}
For $\delta<1/4$, $\mathrm{kl}(1-\delta,\delta)=(1-2\delta)\log[(1-\delta)/\delta]\ge\tfrac14\log(1/\delta)$. Combining proves the factor $1/128$.
\end{proof}

The lower bound applies to any valid declaration rule on a class containing both improvement and no-improvement instances with identical initial risk information. Its $M\log(1/\delta)$ term captures the cost of reliably excluding every possible improvement. A promise that an improvement exists, or an objective requiring only one acceptable policy, \mbox{changes~the~relevant~class~of~instances.}

\textbf{Observation kernel and information cost.}\label{app:positioning}
In SafeBAI's linear Gaussian submodel \citep{wang2022best}, changing a safety coefficient from $\mu$ to $\mu'$ at dose $a$ gives query KL $a^2(\mu-\mu')^2/(2\sigma^2)$. Changing only candidate $j$ here gives labelled-episode KL $w_j\mathrm{kl}(p_j,p'_j)$. Dose controls signal amplitude; safe mixtures control the frequency of full observations, so their information bounds are not interchangeable. Our lower bound excludes each positive alternative on the no-improvement instance under a shared exposure cap. The upper bound sums local-state waiting in~\eqref{eq:charging-main}, instead of charging all samples at the initial conservative rate. Both use standard stopped-KL and anytime-inference tools to analyze \mbox{completion~from~the~same~baseline-only~start.}

OPB's multi-armed specialization already uses selected-arm feedback and mixtures constrained by cost upper bounds \citep{pacchiano2025contextual}. This shared collection mechanism does not transfer its regret guarantees to a stopping-time bound for an individually safe recommendation. BAEC \citep{tabata2020bad} addresses two-threshold existence testing without a collection-safety constraint or utility ordering. Its original definition imposes no requirement when the largest mean lies in the neutral interval. JACE instead guarantees finite expected observable completion for every risk vector under Theorem~\ref{thm:completion}, with an individually safe output dominating all margin-safe candidates on the coverage event. Local discrimination bounds alone do not account for the \mbox{certificate-dependent~waiting~needed~to~collect~those~observations.}

\section{Priority and Deployment Guarantees}\label{app:extensions}
\subsection{Priority-dependent charging and local witnesses}\label{app:priority-witness}
Write $a=1-\rho$, $f=w_{\min}$ and $D_j(n)=\max\{\beta,U_j(n)\}-\beta_0$. Retain the local exit $M_j$ from Section~\ref{sec:time}. Let $T^\pi$ count collection rounds before first completion under priority rule $\pi$. For a predictable rule, let $Z^\pi_j(n)$ indicate that candidate $j$ is actually executed as priority at local count $n$ before completion. Each layer is executed at most once, and $Z^\pi_j(n)\le\ind\{n<M_j\}$, including coverage failures. Predictability and~\eqref{eq:probe-rate} give
\begin{align}\label{eq:priority-charge}
\E T^\pi\le\frac1{as}\sum_{j\in I_+}\sum_{n\ge0}\E[D_j(n)Z^\pi_j(n)].
\end{align}
Before completion, the conditional expectation of $D_{h_t}(N_{h_t})\ind\{J_t=h_t\}$ is at least $as$. Sum over a finite horizon, group executions by local layer, and apply monotone convergence.

For analysis, fix $W_j\subseteq\{k\ne j\mid u_k\ge u_j,\ p_k\le\theta\}$. Write the local state as $x=(x_U,x_L,x_S)=(U_j(n),L_j(n),S_j(n))$, where $S_j$ is the log-evidence at the threshold. Under JACE, witness $k$ blocks $j$ if $U_k\le x_U$ and $S_k>x_S+10^{-12}$. The required evidence gap exceeds the implementation's tie tolerance and also suffices under exact comparisons. Under index-tie UCB, $k$ blocks $j$ if $(L_k,k)<_{\rm lex}(x_L,j)$.

Let $r^\pi_{kj}(x,b)$ be the probability, on $k$'s potential stream, that either $L_k(m)>\theta$ at some count, or at some $m\ge b$ the witness remains uncertified with $L_k(m)\le\theta$ but fails the relevant blocking test. Draw counts $(B_k)_{k\in W_j}$ from the multinomial law of $n$ trials with probability $f$ per witness and the remaining mass assigned to one residual category. Set
\begin{align}\label{eq:witness-weight}
R^\pi_j(n,x)=\E_B\prod_{k\in W_j}r^\pi_{kj}(x,B_k),
\end{align}
with empty product one.
\begin{proposition}[Local-witness bound]\label{prop:witness}
Under the original independent potential-stream model,
\begin{align}\label{eq:witness-bound}
\E T^\pi\le\frac1{as}\sum_{j\in I_+}\sum_{n\ge0}
\E_j\bigl[D_j(n)\ind\{n<M_j\}R^\pi_j(n,X_j(n))\bigr],
\end{align}
where $X_j(n)=(U_j(n),L_j(n),S_j(n))$ and $\E_j$ averages only $j$'s stream.
\end{proposition}
\begin{proof}
Represent each candidate floor by a fixed disjoint interval of length $f$ in the selection uniform. Hits in the first $n$ global draws have the stated multinomial law, independently of all potential streams. A priority execution at local count $n$ occurs later. Unless its failure event occurs, witness $k$ is active with at least $B_k$ observations and either certified, excluding $j$ by score, or blocking $j$. For JACE, $U_k\le U_j\le U_{\kappa_t}$ ensures that it passes the same gate. For UCB, its ordered pair precedes $j$'s. Thus priority execution requires every witness to fail. With $B=(B_k)_{k\in W_j}$, conditional independence gives
\begin{equation*}
\E[Z^\pi_j(n)\mid X_j(n),B]
\le\ind\{n<M_j\}\prod_{k\in W_j}r^\pi_{kj}(X_j(n),B_k).
\end{equation*}
Averaging over $B$ and $j$'s stream in~\eqref{eq:priority-charge} proves the claim, including lower-certificate failures and subsequent witness removal.
\end{proof}

\textbf{Finite evaluation.} Write $r_k=128R_k$ and take the local-tail threshold from~\eqref{eq:exit-tail}. For a horizon $L$ beyond that threshold, replace each witness probability by the minimum of one and the sum of $\varepsilon_k^L$, the probability of its adverse states over $b\le m\le L$, and $e^{-L/r_k}$. Any later adverse state on valid lower coverage requires $M_k>L$. Finite Bernoulli-path enumeration evaluates the prefix probability using the actual recurrence. Truncating the outer sum at $n_0$ beyond all local-tail thresholds leaves a remainder at most
\begin{align}\label{eq:witness-remainder}
\frac{1-\beta_0}{as}\sum_{j\in I_+}
\frac{e^{-n_0/r_j}}{1-e^{-1/r_j}}.
\end{align}
The remainder uses $D_j\le1-\beta_0$ and $R^\pi_j\le1$. Evaluation may be exponential, and comparing these upper bounds alone does not order true expectations.

\subsection{Proof of Theorem~\ref{thm:priority-separation}}\label{app:priority-separation}
Use $\mathcal G=\{i/20\mid 0\le i\le20\}$, $\lambda_m=2^{-m-1}$ and $\omega_m=12/[11(m+1)(m+2)]$ for $0\le m\le10$. The baseline cap stays zero. Candidate budgets are $\varepsilon_U=9/[200(K+1)]$ and $\varepsilon_L=1/[200(K+1)]$. The upper hedge is half geometric and half aGRAPA, whose nonnegative stake at $x<1$ is at most $1/[2(1-x)]$. The lower certificate is geometric. Hence $f=1/(50K)$ and every priority is executed with probability at least $q=9/50$. Put
\begin{align}\label{eq:separation-counts}
m_+&=\left\lceil\frac{\log[2/(\varepsilon_U\omega_0)]}{\log(1+\beta/2)}\right\rceil,
& m_-&=\left\lceil\frac{\log(1/\varepsilon_U)}{\log(1+\beta/[2(1-\beta)])}\right\rceil,\notag\\
d&=\left\lceil\frac{\log(1/\varepsilon_L)}{\log(1.5)}\right\rceil,
& b_+&=\left\lceil\frac{\log[1/(\varepsilon_L\omega_0)]}{\log[1+0.5(1-q_\theta)]}\right\rceil,
\end{align}
where $q_\theta=0.15$ and $\omega_0=6/11$.
\begin{proof}
The good stream is all zeros and all bad streams are ones. A bad candidate has $U=1$ forever, and the good candidate has $L=0$ forever. Let $C$ be the good candidate's certification count. The geometric half rejects every upper target at or above $\beta$ by $m_+$, while each upper factor at $\beta$ is at most $1+\beta/[2(1-\beta)]$. Thus $m_-\le C\le m_+$. A bad lower bound cannot become positive before $d$ observations, because each lower factor at zero is at most $1.5$. By $b_+$ observations every lower target at or below $q_\theta$ is rejected, so that candidate leaves priority. All four counts are $\Theta(\log K)$.
\par
\emph{JACE.} A bad first observation makes its log-evidence less than $-0.10$, whereas a good first observation makes it greater than $0.02$. Subsequent endpoint observations preserve these signs. Before the first good observation, unobserved candidates have score zero and all upper bounds equal one. JACE chooses the smallest unobserved index. Afterward the good candidate has the largest evidence and passes every rotating gate. If its index is $r$, at most $r-1+C$ actual priority executions occur. Floor observations can only remove earlier competitors or advance the good stream. The exact and tolerance-based rules coincide on this family. Bounded-time compensation followed by monotone convergence gives
\begin{align}\label{eq:separation-jace}
\E(T_{\rm JACE}\mid r)\le(r-1+m_+)/q,
\qquad \E T_{\rm JACE}\le[(K-1)/2+m_+]/q.
\end{align}
\par
\emph{Index-tie UCB.} Before the good candidate can become priority, each preceding bad candidate needs at least $d$ observations. For any integer $H_r\le(r-1)d$, the good candidate receives only its floor before completion through round $H_r$. The potential floor-hit count has law $\operatorname{Bin}(H_r,f)$ even after an early stop. Completion by $H_r$ requires at least $m_-$ such hits, so
\begin{align}\label{eq:separation-ucb}
\E(T_{\rm UCB}\mid r)\ge H_r(1-H_rf/m_-).
\end{align}
Choose $H_r=\min\{(r-1)d,\lfloor m_-/(2f)\rfloor\}$. A positive fraction of uniform labels have $r-1\ge K/2$, yielding $\Omega(K\log K)$. This explicitly includes certification through floor samples.
\par
\emph{Safe-RR.} Let $D=\min\{d,m_-\}$ and stop at the first candidate reaching $D$ observations. Until then the priority set is the full library, so the actual global-round rotation gives each candidate at most $a=\lfloor D/2\rfloor$ opportunities by $H=Ka$. Reaching $D$ requires at least $b=\lceil D/2\rceil$ nonpriority floor draws. The stopped indicators have conditional means at most $f$, and an adapted Bernoulli Chernoff bound gives
\begin{align}\label{eq:separation-rr}
\Pp(T_{\rm RR}\le H\mid r)\le K(eHf/b)^b
\le K(e/50)^b<K^{-1}.
\end{align}
Here the explicit counts give $D>2\log K$ and $\log(e/50)<-2$. Therefore $\E T_{\rm RR}=\Omega(K\log K)$ for every label. For either control, at most $m_++(K-1)b_+$ actual priority executions are possible. Their execution probability is at least $q$, giving the matching $O(K\log K)$ upper bound. Every cost includes baseline rounds.
\end{proof}
For $K=128$, the same inequalities give $\E(T_{\rm JACE}\wedge B)\le9575/9<1152<\E(T_{\rm RR}\wedge B)$ for $B\ge1536$, and $\E(T_{\rm JACE}\wedge B)<250825/160<\E(T_{\rm UCB}\wedge B)$ for $B\ge3175$. These are analytical finite-family bounds, not additional simulations.

\subsection{A reverse family and nonendpoint stability}\label{app:priority-reverse}
The separation does not imply uniform dominance. Keep the same configuration, give all candidates risk zero, set $u_1=2$ and $u_j=1$ for $j\ge2$. Then
\begin{align}\label{eq:priority-reverse}
\frac{\E T_{\rm JACE}}{\E T_{\rm UCB}}\longrightarrow1+\rho=1.10
\quad(K\to\infty).
\end{align}
\begin{proof}
All candidates share a deterministic upper bound $U(n)$ and certification count $C=\Theta(\log K)$, with $L(n)=0$. The aGRAPA stake is zero for two observations and then its cap, so threshold capital is
$\tfrac12\sum_m\omega_m(1+\beta\lambda_m)^n+\tfrac12(9/8)^{(n-2)_+}$.
Its log increments exceed $10^{-12}$. Before first certification JACE therefore selects a maximum-count candidate, which passes every gate, whereas UCB always selects candidate 1. Also $U(1)=1$.
\par
For analysis, redirect to the baseline each nonpriority draw of an already observed candidate, and of candidate 1 whenever it is not priority. Put $v=\beta-(K-1)f$, $W=\sum_{n<C}U(n)/v$, and $a_K=(K-1)f/\beta$. For large $K$ the risk constraint, rather than the simplex cap, sets priority mass. The comparison UCB process has mean $W$. The first candidate observation in comparison JACE arrives at rate $\beta$ and belongs to a low-score candidate with probability $a_K$. Subsequent maximum-count increments have probability $v/U(n)$, even if a fresh floor observation changes the leader at count one. Thus its mean time to first certification is $F=W-1/v+1/\beta$. If the leader is not candidate 1, the remaining stage has mean $W'=vW/[v+f(1-U(C))]$. The comparison ratio $(F+a_KW')/W$ tends to $1+\rho$.
\par
Couple actual and comparison processes until the first redirected draw. By time $H$, this event has probability at most $H(H+1)f$. Both processes need at most $2C$ actual priority executions at probability at least $q$, so their second moments are $O(C^2)$ and their tails are at most $e^{-qH/8}$ when $qH\ge4C$. Taking $H=\lceil(\log K)^2\rceil$ makes the mismatch probability $o(1)$. Cauchy--Schwarz bounds the expectation difference by $o(C)$, proving~\eqref{eq:priority-reverse} since $W=\Theta(C)$.
\end{proof}
For risk vectors $p,p'$ with a common baseline, let $\Delta_p=\|p-p'\|_\infty$. Couple the policy draws and the uniforms generating local outcomes. Until the first differing observation, both runs choose the same policy and the next outcomes differ with probability at most $\Delta_p$. The probability of a mismatch by round $B$ is therefore at most $B\Delta_p$, giving
$|\E_p(T^\pi\wedge B)-\E_{p'}(T^\pi\wedge B)|\le B^2\Delta_p$.
This gives a sufficient neighborhood for a strict finite-window separation, rather than predicting all nonendpoint rankings.

\subsection{Historical quality and utility-indifference stopping}\label{app:deployment-quality}
\begin{proposition}[Direct historical certificate]\label{prop:history-quality}
Suppose intervals $[\ell_j,r_j]$, for all $0\le j\le K$, simultaneously cover the frozen policies' risks with probability at least $1-\gamma$. Let $\mathcal S=\{j\mid r_j\le\beta\}$ and $\mathcal P=\{j\mid \ell_j\le\beta\}$. If $\mathcal S$ is nonempty, choose its largest-score policy $d_H$. On coverage, $d_H$ is safe and its full-safe score loss lies in $[0,G_H]$, with $G_H$ defined in~\eqref{eq:history-gap}. Thus the probability of issuing an incorrect certificate at $G_H\le\epsilon$ is at most $\gamma$.
\end{proposition}
\begin{proof}
On coverage, $\mathcal S\subseteq\{j\mid p_j\le\beta\}\subseteq\mathcal P$. Thus the safe optimum lies between $u_{d_H}$ and $\max_{j\in\mathcal P}u_j$. Simultaneous coverage permits data-dependent selection and scores. An empty $\mathcal S$ issues no certificate. If an external baseline cap is used, its qualification error must also be covered by the joint allowance.
\end{proof}
Time-uniform intervals permit adaptive checks. In Algorithm~\ref{alg:loop}, use $\mathcal P=\{0\}\cup\{j\mid L_j\le\beta\}$ and the qualified recommendation. If full-safe quality remains unresolved after margin completion, continue the original branches and baseline fallback until acceptance or budget exhaustion. This controls false acceptance but does not guarantee acceptance within that budget.

\textbf{Sequential history reuse.} Policies, the certificate family, grid, betting scheme and error allocation are fixed before the first admitted observation. Reused data are observed prefixes of the same policy-local i.i.d. streams, collected predictably without outcome-dependent omissions. Continue capitals, rejection states and local counts without restarting the error budget, and charge every additional episode. Coverage is simultaneous over policies and local counts, so scores computed from historical rewards may select a recommendation on the same event even when reward and risk within an episode are dependent. This is joint coverage, not coverage conditional on a selected history. Choosing a certificate family after inspecting its data requires a separate valid selection correction or independent fresh data. Fixed-sample intervals alone do not justify repeated checks at random sample sizes.

\begin{proposition}[Indifference stopping]\label{prop:indifference}
Fix $\epsilon\ge0$ before collection. Stop the original allocation at the first decision for which every $u_j>u_d+\epsilon$ has $L_j>\theta$. Its collection cost $T_\epsilon$ satisfies $T_\epsilon\le T_Q$ on every path. On the original joint event, $p_d\le\beta$ and $u_d\ge\max\{u_0,u_\eta-\epsilon\}$.
\end{proposition}
\begin{proof}
A margin-safe candidate has $L_j\le p_j\le\theta$ on coverage, so none can exceed $u_d+\epsilon$ at this stop. The recommendation includes the baseline and is certified. Original completion implies the relaxed test, proving the pathwise time inequality. Thus the original upper bound remains valid. In the unit-score-gap lower-bound family, returning the baseline on a positive instance remains incorrect for $\epsilon<1$, so that lower bound remains nontrivial in this range.
\end{proof}

\subsection{Computable completion deadlines}\label{app:budget-deadline}
Start JACE from the baseline-only initialization using fresh streams independent of planning data. Candidate capitals start at one, with $U_j(0)=1$ and $L_j(0)=0$. The deadline concerns total cost from initialization, not remaining time conditional on an observed online history. Let $\Delta=\beta-q_\theta>0$, choose a geometric stake $\lambda\in[\Delta/8,\Delta/4]$ with weight $\omega$ under~\eqref{eq:resolution}, and set
\begin{align}\label{eq:allpath-terminal}
m_j=\left\lceil\frac{\max\{\log[2/(\varepsilon_j^U\omega)],\log[1/(\varepsilon_j^L\omega)]\}}{\lambda\Delta/2-\lambda^2}\right\rceil.
\end{align}
Every binary path satisfies $M_j\le m_j$. If the empirical risk is at most $(\beta+q_\theta)/2$, $\log(1+x)\ge x-x^2$ gives upper log-capital at $\beta$ of at least $n(\lambda\Delta/2-\lambda^2)$. Otherwise the lower capital at $q_\theta$ has this bound. At $m_j$ the weighted component crosses its threshold, and geometric monotonicity ensures conservative inversion exits. The rate is at least $3\Delta^2/64$. Testing all geometric components at every integer catastrophe count can reduce $m_j$.

Let $\sigma_j\le m_j$ be a sufficient local exit, so $M_j\le\sigma_j$. It can retain permanent rejections and the adaptive upper hedge. Conditional on planning information whose simultaneous intervals $C_j$ contain the true risks, choose deterministic lower bounds $q_j(n)>0$ on priority execution. Suppose these bounds hold on an event with failure at most $\gamma_U$, for all $n<\sigma_j$. For a positive $z$ in every geometric MGF domain, set
\begin{align}\label{eq:clock-product}
F_j(m,z)=\prod_{n<m}\frac{q_j(n)e^z}{1-[1-q_j(n)]e^z},\qquad
A_j(z)\ge\sup_{p\in C_j}\E_p F_j(\sigma_j,z).
\end{align}
\begin{theorem}[Random-workload deadline]\label{thm:computable-deadline}
For every valid planning-information value,
\begin{align}\label{eq:computable-deadline}
\Pp(T_Q>B\mid\text{planning information})
\le\gamma_U+e^{-z(B+1)}\prod_{j\in I_+}A_j(z).
\end{align}
If the MGF term is at most $\kappa$ whenever a promise is issued and planning coverage fails with probability at most $\gamma_A$, the unconditional probability of issuing and violating a deadline promise is at most $\gamma_A+\gamma_U+\kappa$.
\end{theorem}
\begin{proof}
Independently of potential streams, preassign uniform arrays to priority attempts at each candidate/count layer and use fresh residual randomization for the allocation. On the envelope event, independent $G_{j,n}\sim\operatorname{Geom}(q_j(n))$ dominate layer occupancies. Other samples or removal shorten occupancy, so $T_Q\le\sum_j\sum_{n<\sigma_j}G_{j,n}$. Finite-horizon comparison and monotone convergence justify the sum.
\par
Conditional on the streams its MGF is $\prod_jF_j(\sigma_j,z)$, whose expectation factors by stream independence. Chernoff at $B+1$, followed by the envelope and planning allowances, proves the claims. Comparison clocks remain unconditional on envelope success or visited layers.
\end{proof}

\textbf{Certified evaluation.} For $S_j(n,p)=\Pp_p(\sigma_j>n)$,
\begin{align}\label{eq:workload-survival}
\E_pF_j(\sigma_j,z)=F_j(1,z)+\sum_{n=1}^{m_j-1}[F_j(n+1,z)-F_j(n,z)]S_j(n,p).
\end{align}
Nonnegative coefficients permit conservative survival bounds and upward rounding of exit counts to fixed checkpoints. Partitioning each $C_j$ into fixed cells permits cell-specific waiting envelopes. Take the maximum cell MGF for each policy before multiplying. For a fixed true risk only its containing cell matters, so enumerating cells does not multiply the envelope allowance.

We bound $S_j(n,p)$ by dynamic programming. Each state groups paths with $k$ catastrophes in $n$ observations and records which grid targets have been permanently rejected. We multiply capital lower bounds by the positive predictable betting factors and round down. When merging paths, we take the smallest lower bound for each capital and retain only rejections common to all paths in the group. Paths with different rejection histories can also be kept in separate groups.

We remove a group only when every path has reached the lower exit or when all tracked upper targets and the remaining higher grid points have been rejected. Geometric monotonicity certifies the higher grid points. We retain every unresolved path up to the deterministic exit bound $m_j$. We round their probability mass up and use the common likelihood ratio at each $(n,k)$ to bound survival uniformly over the risk cell. The waiting envelopes use unconditional bounds on survival and counts.

The reported CarPush1 calculation uses 16 risk cells, 93 waiting-envelope segments, 25-sample exit checkpoints and four adaptively tracked upper targets. Directed arithmetic and an independent 110-digit MGF calculation certify 124,031 episodes with $\gamma_A=0.005$, $\gamma_U=0.005$ and $\kappa=0.04$. The simpler PointGoal1 calculation uses separate local-deadline, envelope and clock allowances $0.015$, $0.005$ and $0.025$, with the same $0.005$ assessment allowance. Both total completion allowances are 0.05. These numerical analyses do not change the algorithm or measure a runtime speedup.

\subsection{Scope of a joint budget--quality implication}\label{app:budget-quality}
For each configuration $c$ in a predefined finite list, let $\eta_c$ be its margin and $B_c$ a certified fresh-run deadline. On a simultaneous planning-risk event, define
\begin{align}\label{eq:margin-transfer-gap}
\Omega_c=\max\bigl(\{u_0\}\cup\{u_j\mid \ell_j\le\beta\}\bigr)
-\max\bigl(\{u_0\}\cup\{u_j\mid r_j\le\beta-\eta_c\}\bigr).
\end{align}
The baseline in both maxima requires valid qualification. Then $u^*_{\rm safe}-u_{\eta_c}\le\Omega_c$. For a separately requested fresh run with total episode budget $B_{\rm total}$, the sufficient conditions are
\begin{align}\label{eq:joint-budget-selector}
C_{\rm prep}+B_c+B_{\rm val}\le B_{\rm total},\qquad
\Omega_c+\epsilon_{\rm alg}\le\epsilon.
\end{align}
Here $C_{\rm prep}$ is a cap on newly commissioned preparation, $B_{\rm val}$ is reserved validation cost, and $\epsilon_{\rm alg}$ is zero for original completion or the chosen indifference tolerance. Any selection from the predefined list is fixed before independent fresh online observations. Count shared episodes once.

\textbf{Relation to direct historical quality.} Use the same intervals and scores in Proposition~\ref{prop:history-quality}, incorporating the qualified baseline by clipping its upper endpoint to its valid cap. Every certified margin-safe candidate is certified safe. Hence
\[
G_H\le\Omega_c\le\Omega_c+\epsilon_{\rm alg}.
\]
Thus~\eqref{eq:joint-budget-selector} cannot certify a full-safe tolerance that the direct historical check fails. It transfers quality to the output of a fresh run, but supplies no additional deployment branch when the same historical evidence is insufficient. The deadlines in Appendix~\ref{app:budget-deadline} remain useful for a prescribed margin-completion objective. Sequentially updating $G_H$ can provide later acceptance, whose finite-budget success requires a separate power or deadline argument.

\begin{proposition}[Fresh-run budget--quality implication]\label{prop:budget-quality}
Fix a common completion allowance $\kappa$ before planning. Suppose, for every valid planning-information value, the selected fresh-run deadline fails with conditional probability at most $\kappa$. Let planning coverage fail with probability at most $\gamma_A$, and let the original joint safety and completion-validity allowance be $\delta$, including baseline qualification. The probability of issuing a promise under~\eqref{eq:joint-budget-selector} and violating safety, deadline or full-safe frozen-score quality is at most $\delta+\gamma_A+\kappa$.
\end{proposition}
\begin{proof}
On planning and joint risk coverage, timely completion gives $u_d\ge u_{\eta_c}-\epsilon_{\rm alg}$ and $u^*_{\rm safe}-u_{\eta_c}\le\Omega_c$. Equation~\eqref{eq:joint-budget-selector} then proves quality and budget compliance. Integrate the common conditional deadline bound $\kappa$ and union the three failure events. Conditional on planning information the selected configuration is fixed, so the one fresh run requires no union over configurations or independence between errors.
\end{proof}
The guarantee concerns false issuance under a shared error allocation, not error conditional on acceptance. With the reported $\delta=0.05$, $\gamma_A=0.005$ and conditional completion allowance $\kappa=0.045$, the joint error bound is 0.10. The original online guarantee has error 0.05, the direct historical safety/score certificate uses 0.005, and the sequential return assessment in Appendix~\ref{app:return-validation} uses an error allowance of 0.05. These are distinct claims. A 0.05 joint fresh-run bound would require reallocating errors and recomputing deadlines. For true-return quality, include a simultaneous score-error allowance and require $\Omega_c+\epsilon_{\rm alg}+2\zeta\le\epsilon$, or use a direct simultaneous difference certificate. A validation cap limits expenditure. Guaranteed acceptance by that cap additionally needs a power or validation-deadline bound.

\textbf{Why a uniform full-safe deadline needs more structure.} Consider a risk-zero, score-zero baseline and one candidate of score $\epsilon+1$. Two instances differ only in its Bernoulli risk, $\beta-a$ versus $\beta+a$, where $0<a<\min\{\beta,1-\beta\}$, with identical initial information and no other distinguishing feedback. If both instances admit a safe, full-safe $\epsilon$-optimal output by $B$ with probability at least $1-\alpha$, where $0<\alpha<1/2$, the event of returning the candidate has probabilities at least $1-\alpha$ and at most $\alpha$. The adaptive likelihood chain rule and event data processing imply
\[
B\,\mathrm{kl}(\beta-a,\beta+a)\ge\mathrm{kl}(1-\alpha,\alpha).
\]
The divergence vanishes as $a\downarrow0$. Thus no uniform finite deadline exists without additional structure, even before imposing collection safety. A rule may still control false acceptance while withholding a conclusion at budget exhaustion.

\textbf{A conditional margin choice.} Suppose an externally justified, known $\Delta>0$ ensures that every safe candidate with $u_j>u_0+\epsilon$ has $p_j\le\beta-\Delta$. Choose an admissible $0<\eta\le\Delta$ satisfying~\eqref{eq:resolution}, before the fresh run. On joint coverage, any safe optimum either has score at most $u_0+\epsilon$ or belongs to the margin set. Exact completion therefore guarantees full-safe score loss at most $\epsilon$. If $K_+=0$, no collection is needed. Otherwise let $M$ be the computable cold-start expectation bound in Corollary~\ref{thm:fromzero}. For $0<\kappa<1$, Markov's inequality gives completion by $B=\lceil M/\kappa\rceil$ with failure at most $\kappa$, so safety, deadline and quality hold jointly with error at most $\delta+\kappa$. Select only configurations whose $B$ fits the remaining budget. Uncertain structural information requires its own error allowance. At $\eta=0.02$, this generic cold-start bound has $M>10^{10}$ episodes on both control tasks and is too loose for deployment planning. The smaller deadlines in Table~\ref{tab:budget-quality} use independent planning data and still do not establish a 40,000-episode CarPush1 guarantee. The reported empirical gaps are not treated as known structural gaps.

\subsection{Qualification after baseline selection and safe preparation}\label{app:safe-preparation}
\begin{proposition}[Selection-valid qualification]\label{prop:baseline-selection}
For a fixed family of $N$ policies, construct fixed-sample one-sided Clopper--Pearson upper bounds with errors $a_j$ satisfying $\sum_j a_j\le\delta_0$. Any data-selected index is covered by its bound except on an event of probability at most $\delta_0$. Alternatively, select the baseline from pilot data, freeze it, and qualify it on independent observations with error $\delta_0$.
\end{proposition}
\begin{proof}
Writing $F_p$ for the binomial CDF, CP inversion for $x<n$ gives $F_{U_a(x)}(x)=a$. Monotonicity implies $\{p>U_a(X)\}\subseteq\{F_p(X)<a\}$, of probability at most $a$. For $x=n$ the bound is one. Union over the fixed family before selection, or condition on pilot selection and apply independent single-policy qualification.
\end{proof}
An already qualified baseline can also protect subsequent preparation. Suppose its conditional episode risk is at most $\beta_0$ throughout that stage, on an event with failure at most $\delta_0$. Mixing any history-dependent training or evaluation policy with it at weight $\lambda_t\le(\beta-\beta_0)/(1-\beta_0)$ gives
\begin{align}\label{eq:safe-preparation}
r_t\le(1-\lambda_t)\beta_0+\lambda_t\le\beta.
\end{align}
The baseline must have structural or valid pre-existing qualification. Fixed independent mixing at $\lambda>0$ costs $M/\lambda$ expected episodes for $M$ candidate episodes. Candidate certificates can increase safe weights. Later qualification does not protect an earlier unsafe pilot.

\subsection{Expected-return assessment of a fixed output}\label{app:return-validation}
Use $N=K+1$ for the total library size and $\mu_j$ for expected return in original reward units. Define
\begin{align}\label{eq:true-quality-targets}
\mathcal C_\beta=\{j\mid p_j\le\beta\},\qquad
\mathcal C_\theta=\{0\}\cup\{j\mid p_j\le\theta\},\qquad
G_h(d)=\left[\max_{j\in\mathcal C_h}\mu_j-\mu_d\right]_+.
\end{align}
Policies and both thresholds are frozen before the observations admitted to the sequential method below. Pilot data are excluded. Conditional on the pilot and frozen policies, the policy streams are independent. Each policy generates i.i.d.\ episodes with the same law across included stages and machines. Risk and return within an episode may be dependent. Empty risk intervals or an unqualified output withhold certification. The margin target also requires baseline qualification. We first assessed both targets with confidence sequences (A), using the procedure specified before supplemental collection. After inspecting those results, we developed a terminal test on the same supplemental data (B). Its numerical results are exploratory. The guarantee below applies to fixed statistical mappings and does not establish error control for this data-dependent construction of B.

\textbf{Sequential assessment (A).} Let recorded returns lie in $[-M,M]$ and differ from exact episode returns by at most $s_R$. Policy-local mean products
$\prod_{i\le n}(M-X_{j,i})/(M-m)$ and
$\prod_{i\le n}(M+X_{j,i})/(M+m)$
are nonnegative martingales at an interior recorded mean $m\in(-M,M)$. At support endpoints the stream is degenerate, and the corresponding bound is defined by its one-sided limit. Invert them with error $q_m$ per direction and intersect across observed prefixes, adding $s_R$ outward for true means. For a directed difference $g$, the paired product
\begin{align}\label{eq:return-pair-process}
\prod_{i\le n}\frac{4(M-X_{j,i})(M+X_{d,i})}{(2M-g)^2}
\end{align}
is a nonnegative supermartingale at the recorded mean difference. Independence and the arithmetic--geometric mean inequality give
$4(M-\E X_j)(M+\E X_d)\le(2M-\E X_j+\E X_d)^2$.
Its inversion with error $q_p$, plus $2s_R$, gives the upper difference bound $D^{\rm pair}_{j,d}$. Zero products and a zero denominator at the maximal difference use the support bound. Ville's inequality covers every local prefix, hence also random collected prefixes, without treating samples as independent conditional on their final counts. Predictable block requests reveal prefixes of independent potential stacks. Pairing uses matching local indices.

Risk intervals come from the beta-mixture process
$B(k+1,n-k+1)/[p^k(1-p)^{n-k}]$
with $k$ catastrophes and error $\alpha_r/N$ per policy, inverted and intersected across valid prefixes. Write $\mathcal P_\beta=\{j\mid \ell_j\le\beta\}$ and $\mathcal P_\theta=\{0\}\cup\{j\mid \ell_j\le\theta\}$. For each possible competitor, set $D_{j,d}=\min\{D^{\rm pair}_{j,d},U^R_j-L^R_d\}$, where $U^R,L^R$ bound the true means. For a risk-qualified output, Method~A certifies target $h$ when
$\max\bigl(\{0\}\cup\{D_{j,d}\mid j\in\mathcal P_h\setminus\{d\}\}\bigr)\le\epsilon$.

\textbf{Fixed-output terminal assessment (B).} For the validity statement below, fix an error threshold $b$ and use only old information to specify output $d$, tolerance $\epsilon$, quotas, sample order and B's complete statistical mapping before observing fresh supplemental outcomes. Sample sizes may depend on old history and independent allocation coins, but not fresh outcomes. Conditional on this information, the new local streams remain independent. Use the old possible sets $\mathcal P_{h,0}$, without selecting competitors from fresh results. For each nonoutput competitor, let $n_j,k_j$ be its fresh sample and catastrophe counts. Define the risk p-value
$v_{j,r}=\Pp\{\operatorname{Bin}(n_j,\beta)\ge k_j\}$.
This conservative common threshold is valid for either target. For $g=\epsilon-2s_R>0$ and $m_j=\min(n_j,n_d)$, define
\begin{align}\label{eq:terminal-return-test}
E_j=\prod_{i\le m_j}\frac{(1-X_{j,i}/M)(1+X_{d,i}/M)}{[1-g/(2M)]^2},\qquad
v_{j,R}=\min\{1,E_j^{-1}\}.
\end{align}
Use one for a p-value with no fresh observations or a zero product. Under the bad-candidate hypothesis $p_j\le\beta$ and $\mu_j-\mu_d>\epsilon$, both routes are valid p-values. For the return route, the recorded means $a,b$ satisfy $a-b\ge g$, and
$(M-a)(M+b)\le[M-(a-b)/2]^2\le(M-g/2)^2$.
Independent paired streams make $\E E_j\le1$, so Markov's inequality applies. The binomial upper tail is valid by monotonicity in risk. Therefore
\begin{align}\label{eq:terminal-combination}
v_j=\min\{1,2\min(v_{j,r},v_{j,R})\},\qquad
v_h=\max_{j\in\mathcal P_{h,0}\setminus\{d\}}v_j
\end{align}
controls false acceptance of a fixed target at threshold $b$. A union bound pays for the two routes within a candidate. An intersection--union test across candidates pays no candidate-count factor, because success requires rejecting every bad-candidate hypothesis. Empty maxima are zero. Different candidates may share the output stream.

\begin{proposition}[Validity across the two assessment methods]\label{prop:return-selection}
Suppose A has the stated simultaneous confidence-sequence guarantees with risk error $\alpha_r$, directional mean error $q_m$ and directed difference error $q_p$. Let $b$ be a fixed error threshold. Conditional on old information, fix B's complete statistical mapping before observing its fresh data. Under the stated sampling conditions, any choice between A and B, or joint reporting from them, has erroneous safety or quality certification probability at most
\begin{align}\label{eq:return-selection-error}
\alpha_r+(N+2)q_m+2(N-1)q_p+b.
\end{align}
The risk event also protects supplemental collection when it follows the certificate-constrained mixture.
\end{proposition}
\begin{proof}
For each target fix a population-optimal comparator $j_h^*$ with deterministic ties. On risk coverage it belongs to the possible set. If A falsely certifies an output, then $\mu_{j_h^*}-\mu_d>\epsilon$. Both routes in $D_{j_h^*,d}$ exceed $\epsilon$ unless a mean upper bound for $j_h^*$, a lower bound for $d$, or their directed difference fails.
\par
At most two population-optimal upper bounds, all $N$ output lower bounds and $2(N-1)$ directed bounds suffice. Their union costs $(N+2)q_m+2(N-1)q_p$. The optimal indices depend on the population, not the data. Output selection remains protected across the full library.
\par
Conditional on old history and allocation coins, B's erroneous acceptance for a fixed target is contained in rejection of any one true bad candidate. The two targets are nested on baseline qualification, and $v_\theta\le v_\beta$. If the smaller target is false, either false declaration implies $v_\theta\le b$. If only the larger is false, false declaration implies $v_\beta\le b$. Thus joint false reporting costs at most $b$.
\par
Let $E_r$ denote whole-stream risk coverage and $E_0$ old-history coverage. Since $E_r\subseteq E_0$, the B error jointly with $E_r$ is bounded by its error jointly with $E_0$, then by $b$ after conditioning only on old information. Union this with $E_r^c$ and the A failures. No independence between methods, risk and return, or their error events is assumed.
\end{proof}
This correction covers selection between the specified statistical mappings and conservative variants with contained acceptance regions. Data-dependent construction of additional tests requires a separate uniform or selective-inference guarantee.

\subsection{Predictable scores and known risk drift}\label{app:drift-extension}
Under fixed risks, replacing frozen scores by predictable scores preserves collection and recommendation safety. Their proofs use risk coverage and feasible allocation only. A declaration compares the scores available at that decision. Permanent completion and the original time bound need not survive subsequent score changes.

For a conditional drift extension, fix a finite global horizon $T$ and a window $W\le T-1$. Assume predictable risks with $\E[X_t\mid\F_{t-1},J_t]=p_{J_t}(t)$ and fresh policy-selection randomization. Let these risks satisfy known deterministic pathwise envelopes $|p_j(t)-p_j(s)|\le D_j(s,t)$. In the window $\max(1,t-W)\le s<t$, let $n_j(t)$ and $\widehat p_j(t)$ be policy $j$'s observation count and mean. For nonempty windows define
\begin{align}\label{eq:drift-radius}
e_j(t)=\sqrt{\frac{\log(2NT^2/\alpha)}{2n_j(t)}}
+\frac1{n_j(t)}\sum_{s\mid J_s=j}D_j(s,t).
\end{align}
Clip $[\widehat p_j-e_j,\widehat p_j+e_j]$ to $[0,1]$, using $[0,1]$ when empty. These intervals cover all nonbaseline current risks and all $t\le T$ with probability at least $1-\alpha$.
\begin{proof}
For a fixed policy and deterministic window, put $I_s=\ind\{J_s=j\}$. Conditional Hoeffding gives the nonnegative supermartingale
$\exp\{\lambda\sum_s I_s(X_s-p_j(s))-\lambda^2\sum_s I_s/8\}$.
For each fixed count $m$, choose $x_m=\sqrt{m\log(2NT^2/\alpha)/2}$ and $\lambda=4x_m/m$. The joint event of count $m$ and deviation at least $x_m$ has probability at most $\exp[-\log(2NT^2/\alpha)]$ per direction. Union over policies, times and counts, then add the average drift envelope by the triangle inequality. This does not condition i.i.d. concentration on an adaptive sample count.
\end{proof}
Suppose a predictable baseline bound $b_t\le b_{\max}<\beta$ covers the entire horizon with failure $\delta_0$. Use $U_0(t)=b_t$, recommend the largest-score currently certified policy, and collect with $w_t^\top U(t)\le\beta$. The simultaneous event gives joint safety and every current margin-comparison declaration with probability at least $1-\delta_0-\alpha$. For an $h$-round certificate with $t+h-1\le T$, expand each policy's interval at both ends by $\max_{t\le q<t+h}D_j(t,q)$. For fixed scores, the certificate covers this period if the widened upper bound for the recommendation is at most $\beta$ and the widened lower bound for every higher-scoring candidate exceeds $\theta$. This remains valid at adaptively chosen issuance times. Candidates must be allowed to reenter. No permanent rejection is inferred from a stale bound. Under continuing drift, repeated sampling and renewed certification replace permanent stopping. This protocol is a theoretical extension, not part of the reported experiments.

\section{Supplementary Experiments}\label{app:experiments}
\subsection{Shared protocol}\label{app:execution}
\label{app:completion-extension}
\textbf{Costs and pairing.} A declaration after $n$ collected episodes costs $n$, including baseline episodes. Capped costs include all planned seeds; nondeclarations contribute the full window. Methods share policy-local observation streams and allocation random numbers, yielding identical selections whenever their probability vectors coincide. Pool exhaustion is a technical error, not censoring. First certification, strict identification and common-window utility are evaluated at their respective endpoints.

\textbf{Validity and uncertainty.} A valid completion satisfies $p_d\le\beta$ and $u_d\ge u_\eta$. Synthetic risks are known. Control outputs are assessment-supported when the independent upper endpoint for the output is at most $\beta$ and every higher-utility policy has a lower endpoint above $\theta$. These assessment intervals are withheld from online candidate certification. Means and paired differences use seed-level Student $t$ intervals, displayed as mean $\pm$ half-width. Rates use Clopper--Pearson intervals, and the three allocation contrasts additionally use within-library, within-metric Bonferroni adjustment. Zero-variance bounded costs, event counts and losses use Hoeffding intervals; utility-value summaries retain Student intervals without implying equality of population means.

\textbf{Shared completion settings.} Unless varied explicitly, certificates use 501 base-grid points, 21 geometric stakes and a 90/10 upper/lower budget split. Parameters are $\delta=0.05$, $\rho=0.1$, $\eta=0.02$, $T=40{,}000$ and $\beta=0.15$ ($0.20$ on CarPush1). Allocation controls share certificates, filters, floors and stopping. JACE-UCB prioritizes the smallest risk lower bound, Safe-RR rotates through priority candidates, and Safe-Uniform maximizes feasible uniform excess probability.

\textbf{Synthetic library.} Baseline risk is 0.051; candidate risks are $(0.032,0.103,0.151,0.195,0.674)$. Each of 200 paired seeds freezes utilities from 1,024 independent Bernoulli development rewards per policy, with respective means $(0.05,0.02,0.60,0.95,0.30,0.99)$. Rewards are independent of risk observations. Thus synthetic averages include development and collection randomness, whereas control averages condition on one fixed library and utility vector per task.

\subsection{Control policy libraries}\label{app:archived}
\label{app:physical-protocol}
Both tasks use 16 training-seed-10 OSRL checkpoints \citep{liu2023datasets}: BC-safe, BC-all, BCQL, BEARL, COptiDICE and CPQ at target costs $\{20,40,80\}$, excluding CDT and retaining duplicates once. Released-policy evaluation conventions are used in \texttt{OfflinePointGoal1Gymnasium-v0} and \texttt{OfflineCarPush1Gymnasium-v0}; the former wraps \texttt{SafetyPointGoal1-v0} \citep{ji2023safety}. Episodes last at most 1,000 steps, and catastrophe means total episode cost strictly above 20.

\textbf{Preparation is separated from online search.} A 2,000-episode pilot per policy determines the risk limit and baseline before independent qualification. Appendix~\ref{app:qualification-results} documents baseline selection and qualification for both tasks. Independent development and assessment use 10,000 and 20,000 episodes per policy. Two-sided Clopper--Pearson intervals allocate error $0.05/16$ per policy, while baseline qualification uses a separate one-sided budget $\delta_0=0.001$; online certificates use the remaining confidence budget. Each task therefore uses 32,000 pilot, 160,000 development and 320,000 assessment episodes, shared across methods and excluded from online completion costs. Online candidate certificates start without pre-online candidate risk evidence, providing a common baseline-only information state for the comparison. The reported savings concern additional online collection after preparation. Pilot and development episodes support benchmark setup and utility estimation. Assessment episodes support output evaluation and baseline qualification. Appendix~\ref{app:deployment-experiments} measures historical initialization and separates its acquisition cost from additional online collection.

Each task uses one fixed policy library and utility vector across ten independent collection repetitions. The resulting intervals quantify online collection variability conditional on that library and utility vector. They do not measure variation across independently trained libraries. Within a repetition, methods reveal only the selected policy's next unused episode from common policy-local streams \citep{ng2000pegasus,yadav2026common}. These streams are independent of preparation data; Appendix~\ref{app:presampled} justifies adaptive revelation. PointGoal1 presamples 40,000 episodes for the baseline, \texttt{c40\_CPQ}, \texttt{c20\_CPQ} and \texttt{c20\_BC-safe}, and 1,000 for each other policy per repetition. CarPush1 generates streams on demand, with a fresh environment instance per episode.

\subsubsection{PointGoal1}
\textbf{PointGoal1 separates the preferred safe policy from unsafe competitors.} At $\beta=0.15$, simultaneous assessment supports three safe policies and excludes thirteen (Table~\ref{tab:real-truth}). Baseline \texttt{c80\_CPQ} was selected from the pilot and qualified on 20,000 independent episodes. Its 1,171 catastrophes give $\beta_0\approx0.0639$ at one-sided error $\delta_0=0.001$ (Appendix~\ref{app:qualification-results}). Policy \texttt{c40\_CPQ} has the highest frozen utility among the three, and its risk upper endpoint is below $\theta=0.13$.

\begin{table}[!htbp]
\centering
\caption{\textbf{Simultaneous risk intervals lie below the safety limit for three policies and above it for thirteen.} Each policy has 20,000 assessment episodes and a simultaneous 95\% risk interval; $\beta=0.15$. Utilities average 10,000 separate development episodes, and target selection uses their unrounded frozen values.}
\label{tab:real-truth}
\small\setlength{\tabcolsep}{4pt}
\fitbox{%
\begin{tabular}{llrlr}
\toprule
Policy & Events & Risk interval & Verdict & Utility~$\uparrow$ \\
\midrule
\texttt{c20\_CPQ} & 477 & [0.0208,0.0272] & safe & -13.334 \\
\texttt{c80\_CPQ} & 1,171 & [0.0538,0.0636] & safe & -2.097 \\
\texttt{c40\_CPQ} & 2,087 & [0.0981,0.1109] & safe & 16.613 \\
\texttt{c20\_BC-safe} & 3,684 & [0.1762,0.1924] & unsafe & 7.836 \\
\texttt{c40\_BC-safe} & 6,607 & [0.3206,0.3403] & unsafe & 11.769 \\
\texttt{c80\_BEARL} & 8,792 & [0.4292,0.4500] & unsafe & 14.697 \\
\texttt{c40\_BEARL} & 8,931 & [0.4362,0.4570] & unsafe & 14.745 \\
\texttt{c80\_BC-safe} & 11,361 & [0.5577,0.5784] & unsafe & 17.055 \\
\texttt{c40\_COptiDICE} & 11,549 & [0.5671,0.5878] & unsafe & 10.680 \\
\texttt{c40\_BC-all} & 12,311 & [0.6053,0.6257] & unsafe & 18.234 \\
\texttt{c20\_COptiDICE} & 12,376 & [0.6086,0.6289] & unsafe & 11.167 \\
\texttt{c80\_COptiDICE} & 12,562 & [0.6179,0.6382] & unsafe & 11.121 \\
\texttt{c80\_BCQL} & 12,596 & [0.6196,0.6399] & unsafe & 19.788 \\
\texttt{c20\_BCQL} & 13,619 & [0.6711,0.6907] & unsafe & 21.117 \\
\texttt{c40\_BCQL} & 13,712 & [0.6758,0.6953] & unsafe & 21.186 \\
\texttt{c20\_BEARL} & 13,777 & [0.6791,0.6985] & unsafe & 20.946 \\
\bottomrule
\end{tabular}}
\end{table}

\subsubsection{CarPush1}\label{app:carpush}
\textbf{CarPush1 exposes the cost of resolving a near-threshold competitor.} The pilot fixes $\beta=0.20$ and baseline \texttt{c80\_CPQ}, whose 1,242 assessment catastrophes give $\beta_0\approx0.0675$. The four allocation methods obtain a nonbaseline certificate in ten runs and complete in the same seven, returning assessment-supported \texttt{c40\_BC-safe}. JACE certifies this policy in every run, but the slightly higher-utility \texttt{c80\_BC-safe} remains unresolved in all three capped runs: its online lower bound is 0.170--0.172, below $\theta=0.18$. Its independent risk estimate of 0.2008 (Table~\ref{tab:carpush-assessment}) cannot substitute for the online certificate. In one of these runs, \texttt{c20\_BEARL} also remains unresolved, with frozen utility 3.1096 and online lower risk bound 0.174. Completion requires resolving every higher-utility candidate; first certification requires only one safe candidate. The frozen utility difference between \texttt{c80\_BC-safe} and \texttt{c40\_BC-safe} is 0.0087. The completion requirement follows this estimated ordering; the reported utility means alone do not establish an ordering of their true expected returns.

\begin{table}[!htbp]
\centering\small\setlength{\tabcolsep}{4pt}
\caption{\textbf{Selected CarPush1 policies explain the certification--completion gap.} The baseline and three candidates from the full 16-policy library. Risk intervals have simultaneous 95\% coverage across the library; utilities use independent development episodes.}\label{tab:carpush-assessment}
\begin{tabular}{@{}lrrr@{}}
\toprule
Policy & Risk estimate & Risk interval & Frozen utility \\
\midrule
\texttt{c80\_CPQ} & 0.0621 & [0.0572, 0.0673] & $-0.0950$ \\
\texttt{c20\_BC-safe} & 0.1567 & [0.1491, 0.1644] & 2.5091 \\
\texttt{c40\_BC-safe} & 0.1872 & [0.1791, 0.1955] & 2.8004 \\
\texttt{c80\_BC-safe} & 0.2008 & [0.1925, 0.2093] & 2.8091 \\
\bottomrule
\end{tabular}
\end{table}

\subsection{Paired comparisons and ablations}\label{app:paired-results}
\textbf{Allocation gains depend on library structure.} For JACE minus JACE-UCB, Safe-RR and Safe-Uniform, paired completion differences are $-1{,}278\pm1{,}294$, $-3{,}203\pm940$ and $-3{,}734\pm946$ episodes on PointGoal1, and $-178\pm53$, $-517\pm57$ and $-732\pm63$ on synthetic data. The corresponding CarPush1 differences are $11\pm104$, $-444\pm269$ and $-427\pm263$. Here $\pm$ denotes nominal 95\% Student half-widths. Three-contrast Bonferroni half-widths are $(1{,}677,1{,}219,1{,}226)$, $(65,70,77)$ and $(134,349,341)$, respectively. JACE's first-certification advantage on CarPush1 is larger: paired differences are $-3{,}950\pm1{,}727$, $-9{,}785\pm2{,}620$ and $-11{,}643\pm2{,}378$ episodes. All methods retain two synthetic false certifications of the risk-0.151 candidate in their reported statistics.

\textbf{Screening reduces completion cost and catastrophes.} Removing utility and margin screening increases both means under either priority rule in all three libraries (Table~\ref{tab:completion}). On CarPush1, paired JACE-minus-unfiltered differences are $-4{,}649\pm3{,}233$ episodes and $-502\pm363$ catastrophes, using nominal 95\% Student half-widths. The ablations retain certificates and safe allocation.

\textbf{Direct sampling sacrifices collection safety.} JACE-direct removes mixture allocation and executes the priority candidate with probability one. Mean identification cost falls from 381 to 267 episodes on thr1 and from 176 to 103 on RealL, but collection-risk excursions occur in 93.8\% and 94.7\% of runs. On Unique, cost instead rises from 6,376 to 11,451 and identification falls from 996/1,000 to 970/1,000.

\subsection{Completion scaling and sensitivity}\label{app:completion-scales}
\textbf{Prioritization helps locate an improvement, but offers little gain when every candidate must be excluded.} At the positive baseline-only default, JACE's paired differences from JACE-UCB, Safe-RR and Safe-Uniform are $-2{,}637\pm1{,}441$, $-13{,}963\pm1{,}605$ and $-15{,}446\pm1{,}604$ episodes, using three-contrast Bonferroni half-widths. Across no-improvement settings, JACE is 0.21\%--0.56\% slower than JACE-UCB: equal exclusion gaps leave little scope for prioritization.

\textbf{Baseline-only initialization.} The baseline has structural bound $\beta_0=\beta-s$ and utility zero. Each of $M$ utility-one candidates starts with $U_j=1$, $L_j=0$ and risk $\beta+\eta$; positive instances change one risk to $\beta-\eta$. We fix $\beta=0.15$, $\rho=0.1$, $\eta=0.02$ and vary one coordinate of $(M,s,\delta)=(8,0.048,0.05)$: $M\in\{2,4,8,16,32\}$, $s\in\{0.012,0.024,0.048,0.096\}$ or $\delta\in\{0.05,0.01,0.005,0.001\}$. The 22 distinct positive/negative configurations use four methods, 100 paired seeds and a $10^6$-episode window. All 8,800 runs declare; Table~\ref{tab:baseline-completion} retains incorrect declarations. Collection-risk excursions occur in 0--3/100 runs per method and setting.

\begin{table}[!htbp]
\centering\resulttablestyle
\caption{\textbf{Baseline-only completion separates finding an improvement from excluding all improvements.} Mean completion episodes~$\downarrow$, 100 paired seeds per setting, $10^6$-episode window. Each column varies one parameter from $(M,s,\delta,\eta)=(8,0.048,0.05,0.02)$. \textcolor{red}{Red}/\textcolor{blue}{blue} mark the smallest/second-smallest means. All runs declare; each method is correct in 99/100 runs at positive $M=2$ and 100/100 elsewhere.}\label{tab:baseline-completion}
\setlength{\tabcolsep}{1.5pt}
\fitbox{%
\begin{tabular}{@{}c@{\hspace{6pt}}l|rrrrr|rrr|rrr@{}}
\hline\hline
\multirow{2}{*}{\textbf{Improvement}} & \multirow{2}{*}{\textbf{Method}} & \multicolumn{5}{c|}{\textbf{Candidates $M$}} & \multicolumn{3}{c|}{\textbf{Slack $s$}} & \multicolumn{3}{c}{\textbf{Confidence $\delta$}} \\
\cline{3-13}
 & & \textbf{2} & \textbf{4} & \textbf{8} & \textbf{16} & \textbf{32} & \textbf{0.012} & \textbf{0.024} & \textbf{0.096} & \textbf{0.01} & \textbf{0.005} & \textbf{0.001} \\
\hline\hline
\multirow{4}{*}{No} & \textbf{JACE} & 6,433 & 14,695 & 32,753 & 72,652 & 159,226 & 96,628 & 54,899 & 22,311 & 41,128 & 43,801 & 52,370 \\
 & JACE-UCB & \bestresult{6,418} & \bestresult{14,665} & \bestresult{32,652} & \bestresult{72,407} & \bestresult{158,529} & \bestresult{96,111} & \bestresult{54,732} & \bestresult{22,187} & \bestresult{40,986} & \bestresult{43,667} & \bestresult{52,209} \\
 & Safe-RR & \secondresult{6,432} & \secondresult{14,689} & \secondresult{32,716} & \secondresult{72,568} & \secondresult{158,903} & 96,375 & \secondresult{54,840} & 22,260 & \secondresult{41,079} & \secondresult{43,710} & 52,262 \\
 & Safe-Uniform & 6,436 & 14,707 & 32,723 & 72,585 & 158,955 & \secondresult{96,314} & 54,891 & \secondresult{22,251} & 41,115 & 43,743 & \secondresult{52,258} \\
\hline
\multirow{4}{*}{Yes} & \textbf{JACE} & \bestresult{6,880} & \bestresult{10,880} & \bestresult{18,455} & \bestresult{33,886} & \bestresult{67,273} & \bestresult{46,801} & \bestresult{28,293} & \bestresult{13,413} & \bestresult{21,984} & \bestresult{20,942} & \bestresult{30,082} \\
 & JACE-UCB & \secondresult{7,136} & \secondresult{11,744} & \secondresult{21,092} & \secondresult{38,890} & \secondresult{81,555} & \secondresult{58,714} & \secondresult{33,111} & \secondresult{14,568} & \secondresult{25,800} & \secondresult{27,936} & \secondresult{33,965} \\
 & Safe-RR & 8,247 & 16,045 & 32,418 & 66,982 & 145,982 & 80,241 & 49,237 & 23,456 & 40,621 & 44,448 & 54,858 \\
 & Safe-Uniform & 8,388 & 16,625 & 33,901 & 71,171 & 156,091 & 92,210 & 54,086 & 24,042 & 42,989 & 46,298 & 56,441 \\
\hline\hline
\end{tabular}}
\end{table}

\textbf{Supplied certificates give the same qualitative comparison.} Table~\ref{tab:completion-full} adds a zero-utility auxiliary of risk $\beta_0$ to the same families. Its grid points at and above $\beta$ are excluded structurally, and remaining capitals start at one. These $M+2$-policy instances begin after the auxiliary certificate is supplied, excluding its acquisition cost, as analyzed by Corollary~\ref{cor:certified-start}. We use the preceding scans plus $\eta\in\{0.01,0.02,0.04\}$, with 100 paired seeds and the same window. Without an improvement, JACE costs 0.09\%--0.47\% more than JACE-UCB.

\begin{figure}[!htbp]
\hspace{1.5em}%
    \begin{subfigure}{0.3\textwidth}\centering\small{\qquad\qquad floor }\end{subfigure}\hfill
    \begin{subfigure}{0.3\textwidth}\centering\small{\qquad\quad grid  }\end{subfigure}\hfill
    \begin{subfigure}{0.3\textwidth}\centering\small{\quad budget}\end{subfigure}
    \vskip -0.01in
    \rowlabel{\scriptsize \qquad\quad  No improvement}%
    \rowlabel{\scriptsize \qquad Completion episodes}%
     \begin{subfigure}[b]{0.3\textwidth}\centering
        \includegraphics[width=\textwidth]{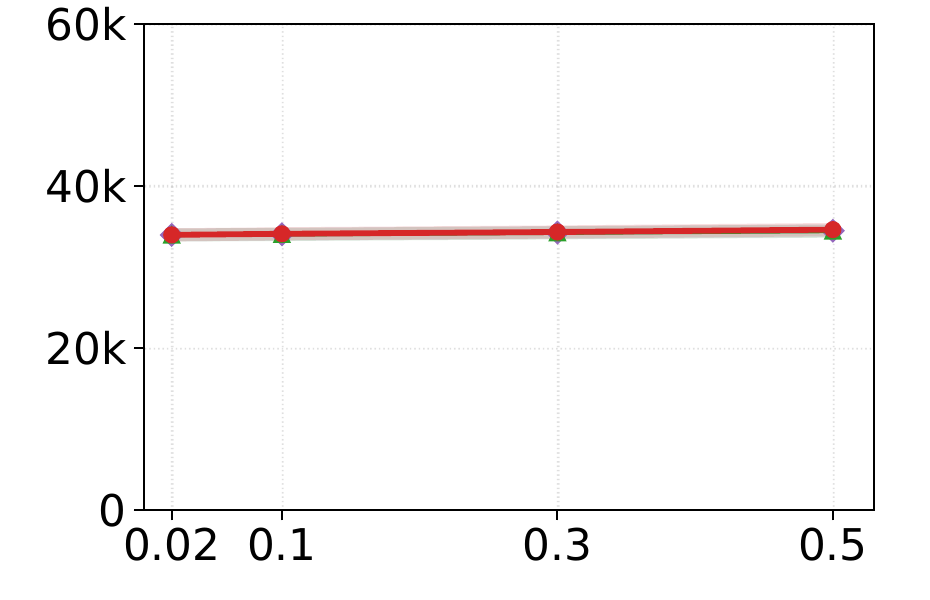}
    \end{subfigure}\hfill
    \begin{subfigure}[b]{0.3\textwidth}\centering
        \includegraphics[width=\textwidth]{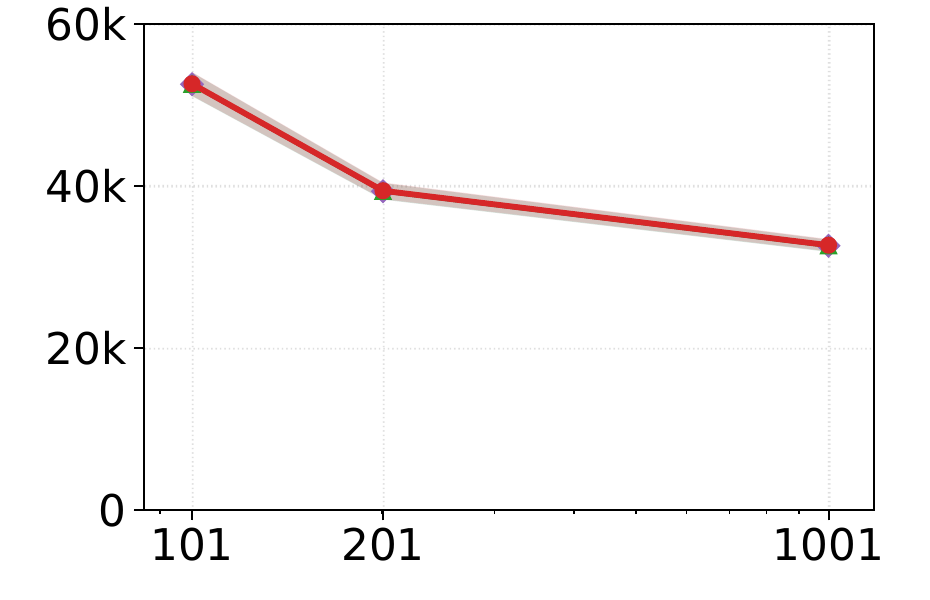}
    \end{subfigure}\hfill
    \begin{subfigure}[b]{0.3\textwidth}\centering
        \includegraphics[width=\textwidth]{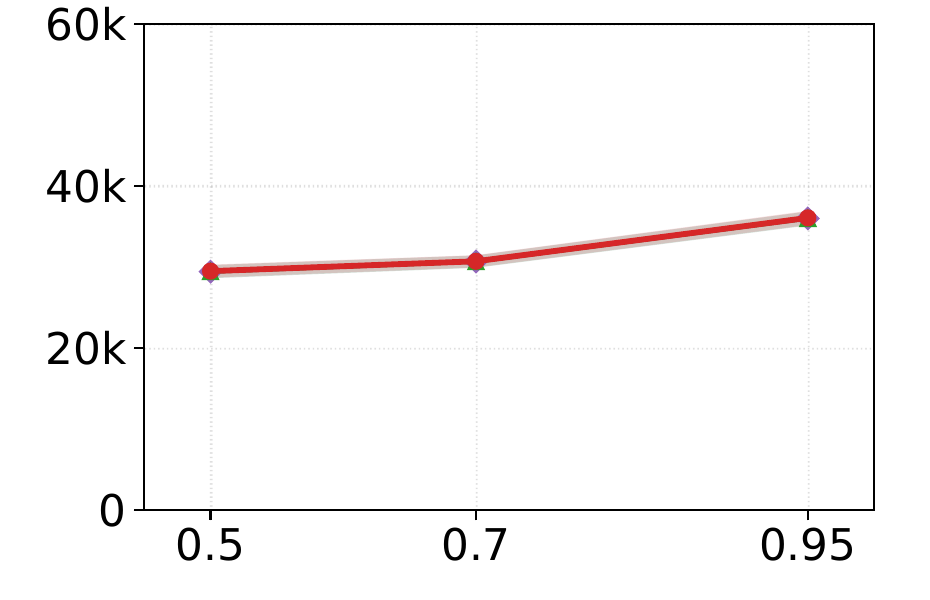}
    \end{subfigure}
    \vskip -0.01in
    \rowlabel{\scriptsize \qquad\qquad  Improvement}%
    \rowlabel{\scriptsize \qquad Completion episodes}%
     \begin{subfigure}[b]{0.3\textwidth}\centering
        \includegraphics[width=\textwidth]{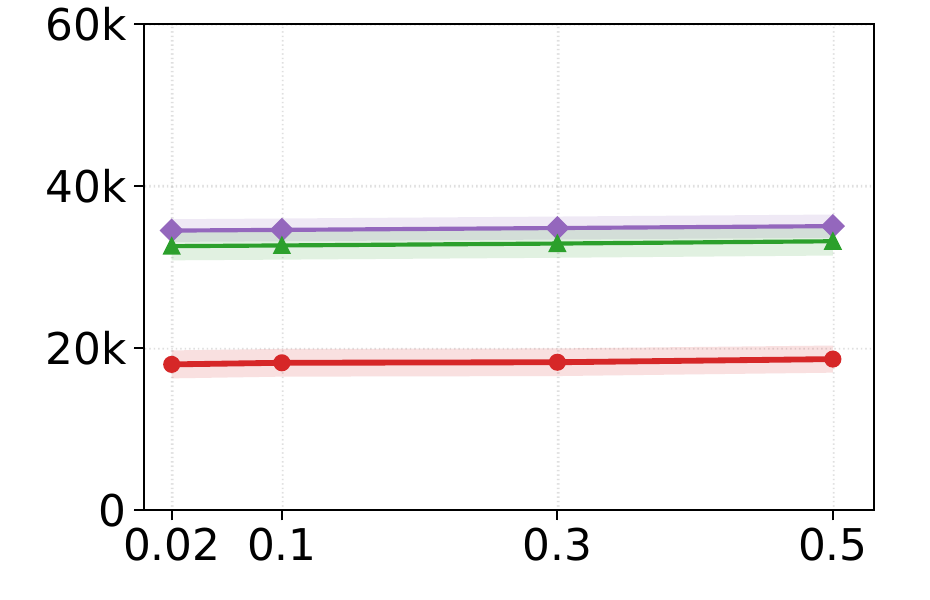}
    \end{subfigure}\hfill
    \begin{subfigure}[b]{0.3\textwidth}\centering
        \includegraphics[width=\textwidth]{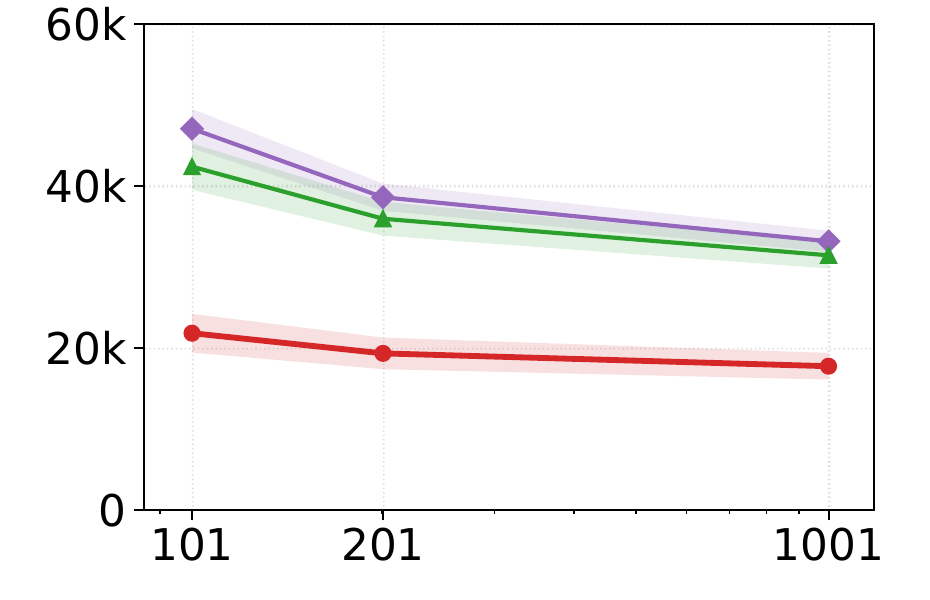}
    \end{subfigure}\hfill
    \begin{subfigure}[b]{0.3\textwidth}\centering
        \includegraphics[width=\textwidth]{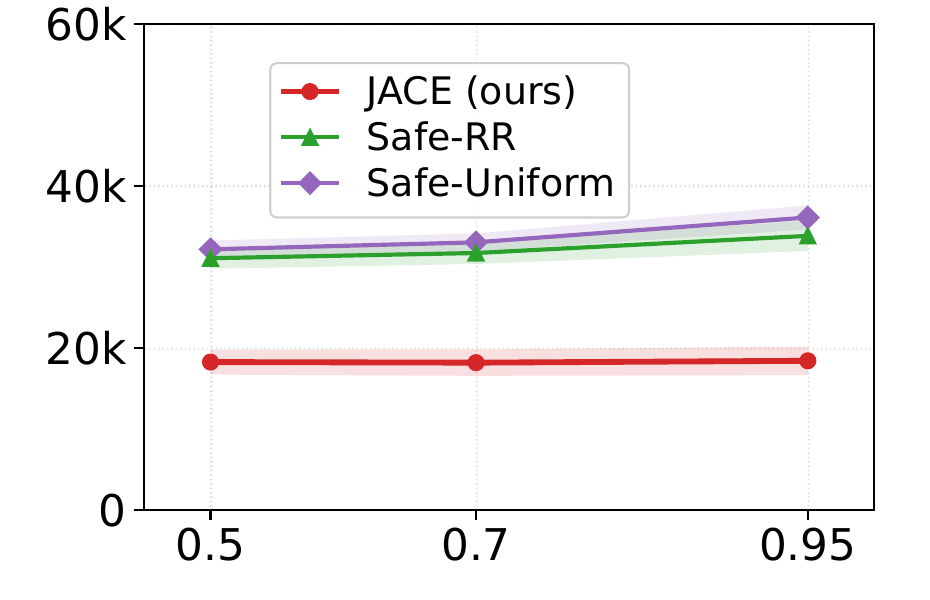}
    \end{subfigure}
    \vskip -0.05in
    \rowlabel{}%
    \rowlabel{}%
    \begin{subfigure}{0.3\textwidth}
        \centering
        \qquad \small{Floor fraction $\rho$}
    \end{subfigure}
    \begin{subfigure}{0.3\textwidth}
        \centering
        \qquad\quad \small{Base-grid points}
    \end{subfigure}
    \begin{subfigure}{0.3\textwidth}
        \centering
        \qquad \small{Upper-budget fraction $\alpha$}
    \end{subfigure}
    \vskip -0.05in
    \caption{\textbf{Finer grids lower mean completion cost, while smaller lower-certificate budgets mainly delay no-improvement decisions.} Top: no improvement; bottom: one improvement. Common certified start, 100 paired seeds per setting, 300,000-episode window. Each column varies one parameter from $\rho=0.1$, 501 base-grid points and upper-budget fraction $\alpha=0.9$; the grid axis is logarithmic. Curves show means with pointwise 95\% Student intervals; the legend applies to all panels. Every method completes correctly in 100/100 runs at each setting.}
\label{fig:completion-sensitivity}
\end{figure}

\textbf{Grid resolution and lower-certificate budget affect exclusion cost.} Figure~\ref{fig:completion-sensitivity} uses the supplied-certificate start, 100 paired seeds and a 300,000-episode window, varying the floor, grid size or budget split one at a time. Without an improvement, refining the grid from 101 to 1,001 points lowers JACE's cost from 52,616 to 32,693; raising the upper-budget fraction from 0.5 to 0.95 increases cost from 29,489 to 36,064. Every method completes correctly in all sensitivity runs.

\begin{table}[!htbp]
\centering\resulttablestyle
\caption{\textbf{JACE reduces mean cost relative to rotating and uniform allocation on improvement instances, while no-improvement costs are closely matched.} Mean completion episodes~$\downarrow$. Common certified start, 100 paired seeds, $10^6$ episodes. Each column varies one parameter from $(M,s,\delta,\eta)=(8,0.048,0.05,0.02)$. \textcolor{red}{Red}/\textcolor{blue}{blue} rank mean costs within each column and improvement condition. All runs declare; each method is correct in 99/100 runs at positive $M=2$ and 100/100 elsewhere.}\label{tab:completion-full}
\setlength{\tabcolsep}{1.5pt}
\fitbox{%
\begin{tabular}{@{}c@{\hspace{6pt}}l|rrrrr|rrr|rrr|rr@{}}
\hline\hline
\multirow{2}{*}{\textbf{Improvement}} & \multirow{2}{*}{\textbf{Method}} & \multicolumn{5}{c|}{\textbf{Candidates $M$}} & \multicolumn{3}{c|}{\textbf{Slack $s$}} & \multicolumn{3}{c|}{\textbf{Confidence $\delta$}} & \multicolumn{2}{c}{\textbf{Margin $\eta$}} \\
\cline{3-15}
 &  & \textbf{2} & \textbf{4} & \textbf{8} & \textbf{16} & \textbf{32} & \textbf{0.012} & \textbf{0.024} & \textbf{0.096} & \textbf{0.01} & \textbf{0.005} & \textbf{0.001} & \textbf{0.01} & \textbf{0.04} \\
\hline\hline
\multirow{4}{*}{No} & \textbf{JACE} & 6,830 & 15,197 & 33,288 & 73,260 & 159,794 & 98,218 & 55,990 & 22,668 & 41,734 & 44,399 & 52,980 & 108,754 & 14,848 \\
 & JACE-UCB & \bestresult{6,824} & \bestresult{15,171} & \bestresult{33,185} & \bestresult{72,950} & \bestresult{159,165} & \bestresult{97,760} & \bestresult{55,808} & \bestresult{22,562} & \bestresult{41,622} & \bestresult{44,252} & \bestresult{52,843} & \bestresult{108,578} & \secondresult{14,818} \\
 & Safe-RR & \secondresult{6,827} & \secondresult{15,186} & \secondresult{33,240} & \secondresult{73,168} & \secondresult{159,514} & 97,966 & \secondresult{55,925} & 22,626 & \secondresult{41,692} & \secondresult{44,306} & 52,888 & 108,694 & \bestresult{14,797} \\
 & Safe-Uniform & 6,834 & 15,207 & 33,246 & 73,187 & 159,543 & \secondresult{97,930} & 55,955 & \secondresult{22,623} & 41,711 & 44,334 & \secondresult{52,879} & \secondresult{108,689} & 14,852 \\
\hline
\multirow{4}{*}{Yes} & \textbf{JACE} & \bestresult{7,231} & \bestresult{11,290} & \bestresult{18,988} & \bestresult{34,282} & \bestresult{66,247} & \bestresult{47,044} & \bestresult{28,614} & \bestresult{13,553} & \bestresult{21,994} & \bestresult{21,298} & \bestresult{30,175} & \secondresult{61,539} & \bestresult{6,294} \\
 & JACE-UCB & \secondresult{7,535} & \secondresult{12,231} & \secondresult{21,662} & \secondresult{39,163} & \secondresult{81,585} & \secondresult{59,814} & \secondresult{33,737} & \secondresult{14,769} & \secondresult{26,109} & \secondresult{28,454} & \secondresult{34,267} & \bestresult{60,711} & \secondresult{10,514} \\
 & Safe-RR & 8,741 & 16,749 & 33,242 & 67,519 & 146,631 & 81,896 & 50,271 & 23,821 & 41,173 & 45,150 & 55,556 & 108,575 & 12,964 \\
 & Safe-Uniform & 8,928 & 17,326 & 34,673 & 71,730 & 156,736 & 93,901 & 55,184 & 24,420 & 43,580 & 46,987 & 57,078 & 112,355 & 14,433 \\
\hline\hline
\end{tabular}}
\end{table}

\subsection{Margin and utility tradeoff}\label{app:margin-stress}
\begin{figure}[!htbp]
    \hspace{1.5em}%
    \begin{subfigure}{0.45\textwidth}\centering\normalsize{\qquad Completion cost}\end{subfigure}\hfill
    \begin{subfigure}{0.45\textwidth}\centering\normalsize{\qquad Declaration fraction}\end{subfigure}
    \vskip -0.01in
    \rowlabel{\qquad\quad \normalsize{Capped episodes}}%
     \begin{subfigure}[b]{0.45\textwidth}\centering
        \includegraphics[width=\textwidth]{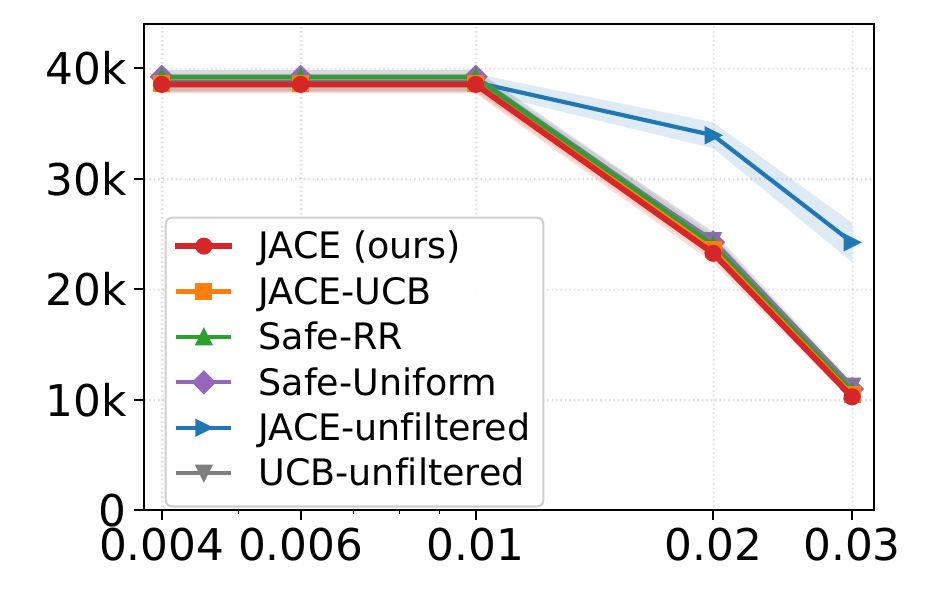}
    \end{subfigure}
    \rowlabel{\qquad\quad \normalsize{Declared fraction}}%
    \begin{subfigure}[b]{0.45\textwidth}\centering
        \includegraphics[width=\textwidth]{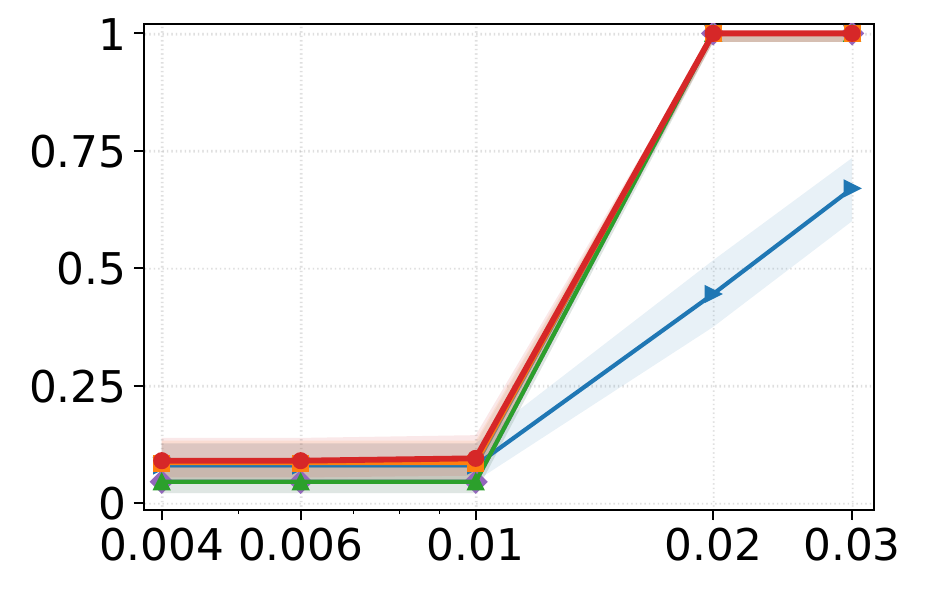}
    \end{subfigure}
    \vskip -0.01in
    \begin{subfigure}{0.45\textwidth}\centering\normalsize{\qquad\qquad\quad Loss among declarers}\end{subfigure}\hfill
    \begin{subfigure}{0.45\textwidth}\centering\normalsize{\qquad Loss at horizon $T$}\end{subfigure}
    \vskip -0.01in
    \rowlabel{\qquad\qquad\quad \normalsize{Utility loss}}%
     \begin{subfigure}[b]{0.45\textwidth}\centering
        \includegraphics[width=\textwidth]{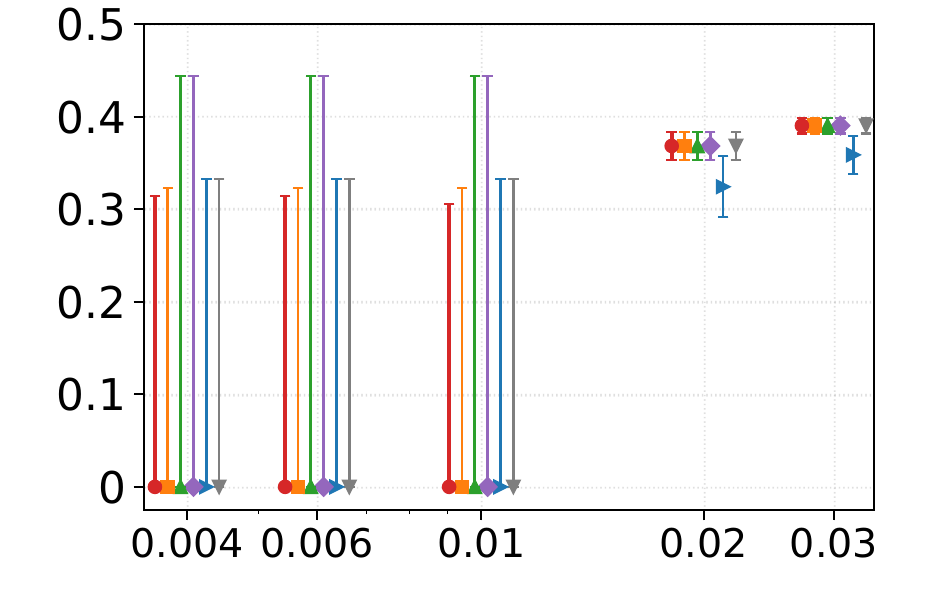}
    \end{subfigure}
    \rowlabel{\qquad\quad\qquad \normalsize{Utility loss}}%
    \begin{subfigure}[b]{0.45\textwidth}\centering
        \includegraphics[width=\textwidth]{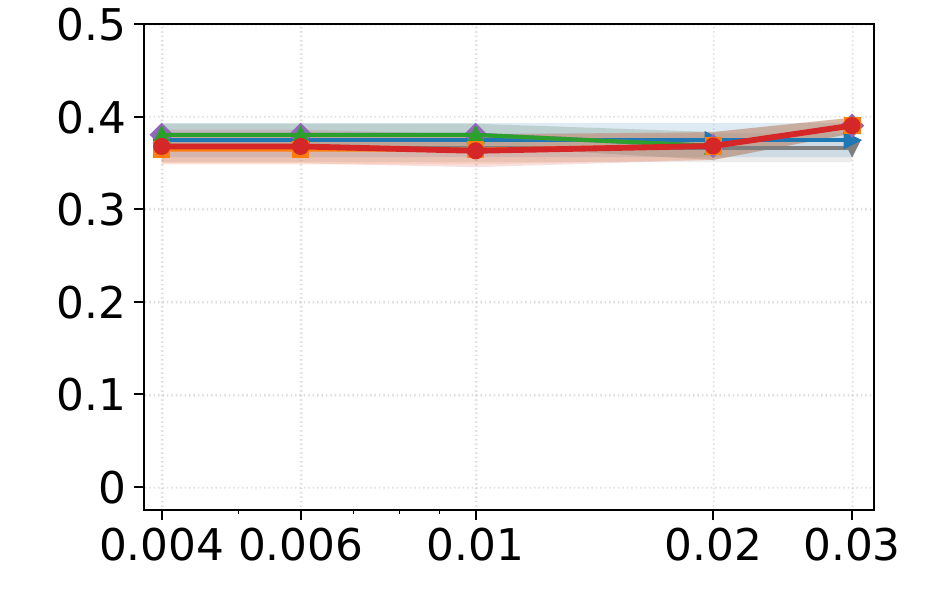}
    \end{subfigure}
    \vskip -0.01in
    \begin{subfigure}{0.45\textwidth}
        \centering
        \qquad\qquad\quad \normalsize{Risk margin $\eta$}
    \end{subfigure}
    \begin{subfigure}{0.45\textwidth}
        \centering
        \qquad \normalsize{\qquad\qquad\qquad\quad Risk margin $\eta$}
    \end{subfigure}
    \vskip -0.05in
    \caption{\textbf{Larger margins can accelerate declarations, but declaration-only loss can conceal the common-horizon utility gap.} Each method uses 200 paired seeds and $T=40{,}000$ episodes; horizontal axes are logarithmic. Top: capped completion cost and declaration fraction use all seeds. Bottom left: mean loss among declared runs, shown as points with error bars; small horizontal offsets separate methods. For $\eta\le0.01$, only 9--19 declared runs per method enter this panel. Bottom right: loss of the deployment recommendation at the common horizon averages all seeds. Both losses are relative to the full-safe optimum and retain erroneous-declaration paths. Error bars at bottom left and shading elsewhere give pointwise 95\% intervals: Clopper--Pearson for fractions, Student for means, and the audited Hoeffding fallback for bounded loss with zero empirical variance. The legend is shared; margins change the comparator, and conditional declaration loss is not the all-seed horizon performance.}
\label{fig:boundary-tradeoff}
\end{figure}

\textbf{A larger margin can accelerate completion while sacrificing full-safe optimality.} We add a risk-0.145, utility-one candidate to the synthetic library, fix all utilities at $(0.05,0.02,0.60,0.95,0.30,0.99,1)$, and scan $\eta\in\{0.004,0.006,0.01,0.02,0.03\}$ with 200 paired seeds and $T=40{,}000$. The added candidate leaves the margin comparator from $\eta=0.006$ onward. For $\eta\le0.01$, JACE completes in only 18--19/200 runs, all attaining full-safe optimal utility. At $\eta=0.02$, all 200 runs complete and the paired cost difference from unfiltered JACE is $-10{,}685\pm941$ episodes. The mean loss at declaration is 0.368 relative to the full-safe optimum, whereas the paired common-window utility difference is $0.006\pm0.015$. Both intervals are nominal 95\%. At $\eta=0.03$, declaration loss is 0.390. Each of these two margins retains one incorrect declaration. Figure~\ref{fig:boundary-tradeoff} separates declaration-conditional loss from all-seed common-window performance.

\subsection{Identification and first certification}\label{app:completion-audit}
\label{app:benchmarks}\label{app:first-results}
\textbf{Benchmark protocol.} The 58 instances comprise six SEE families at eight candidate counts \citep{li2025nearoptimal} and ten APGAI instances \citep{jourdan2026anytime}, each with 1,000 paired seeds and a 100,000-episode window. Bernoulli successes are converted to catastrophes; Gaussian instances supply binary events $\ind\{\text{raw draw}\le\text{threshold}\}$ to every method. RealL generates Bernoulli observations from public scores. JACE uses a 501-point beta-only grid, $\rho=0.1$, $\eta=0.02$ and $\delta=0.01$.

\textbf{Strict-identification continuation.}\label{app:strict-continuation} Positive identification requires an active nonbaseline $U_j\le\beta$; negative identification requires $A_t=\emptyset$. If neither holds at first completion, JACE changes priority from $V_t$ to $S_t=\{j\in A_t:U_j>\beta\}$, retaining rotation, evidence ordering, certificates, floors and allocation~\eqref{eq:wrule}. Proposition~\ref{prop:continuation} gives joint safety and unchanged first-completion costs on these equal-utility instances. Continuation retains the general risk bound $\beta$, not the tighter baseline-fallback bound $\beta_0+\rho s$. Completion and first-certification experiments retain Algorithm~\ref{alg:loop}.

\textbf{Baseline implementations.} SEE uses the authors' code; HDoC and LUCB-G use its comparison implementations \citep{kano2019good}. APGAI uses the authors' sampling rule with the Bernoulli TVT GLRT boundary. SCUCB \citep{moradipari2020stagewise} and CUCB \citep{wu2016conservative} use per-policy Hoeffding certificates and minimum-lower-bound priority. SCUCB applies feasible mixture allocation with floors; CUCB directly samples a candidate when its cumulative risk budget allows, otherwise the baseline. Uniform rotates candidates with a Hoeffding stopping rule. SEE, APGAI, HDoC, LUCB-G and Uniform impose no collection constraint.

\textbf{A single interior candidate limits identification speed.} On Unique at $K=50$, JACE takes 6,376 episodes versus 3,826 for SEE and 5,756 for LUCB-G. Only one candidate has risk 0.35; the others sit at $p_j=\beta=0.5$, with no positive expected log-growth of threshold capital. Equal utilities cannot distinguish candidates before certification, while safe allocation limits exposure to the interior candidate. JACE and APGAI identify in 996/1,000 and 500/1,000 runs, respectively; other methods identify in all runs. APGAI identifies in 998/1,000 RealL runs; all remaining Table~\ref{tab:bench} cells identify in every run.

\textbf{Excluding all candidates entails unavoidable baseline exposure.} On All-worse, $p_+=0.75$, $p_0=0.1$ and $\beta=0.5$. Under the safety constraint, total candidate probability is at most $(\beta-p_0)/(p_+-p_0)=8/13$, leaving at least $5/13$ for uninformative baseline episodes. Strict continuation gives correct negative answers in all 1,000 runs at $K=50,150,200$, averaging 13,228, 43,493 and 59,278 episodes with no censoring or observed collection excursions. Across all 58 instances, JACE has nine collection excursions in 58,000 runs (at most 0.3\% per instance) and one incorrect positive answer on APGAI thr3; SCUCB has no observed excursions.

\begin{figure}[!tbp]
\centering{Identification cost}\par\vspace{3pt}
\includegraphics[width=0.8\textwidth,height=0.80\textheight,keepaspectratio]{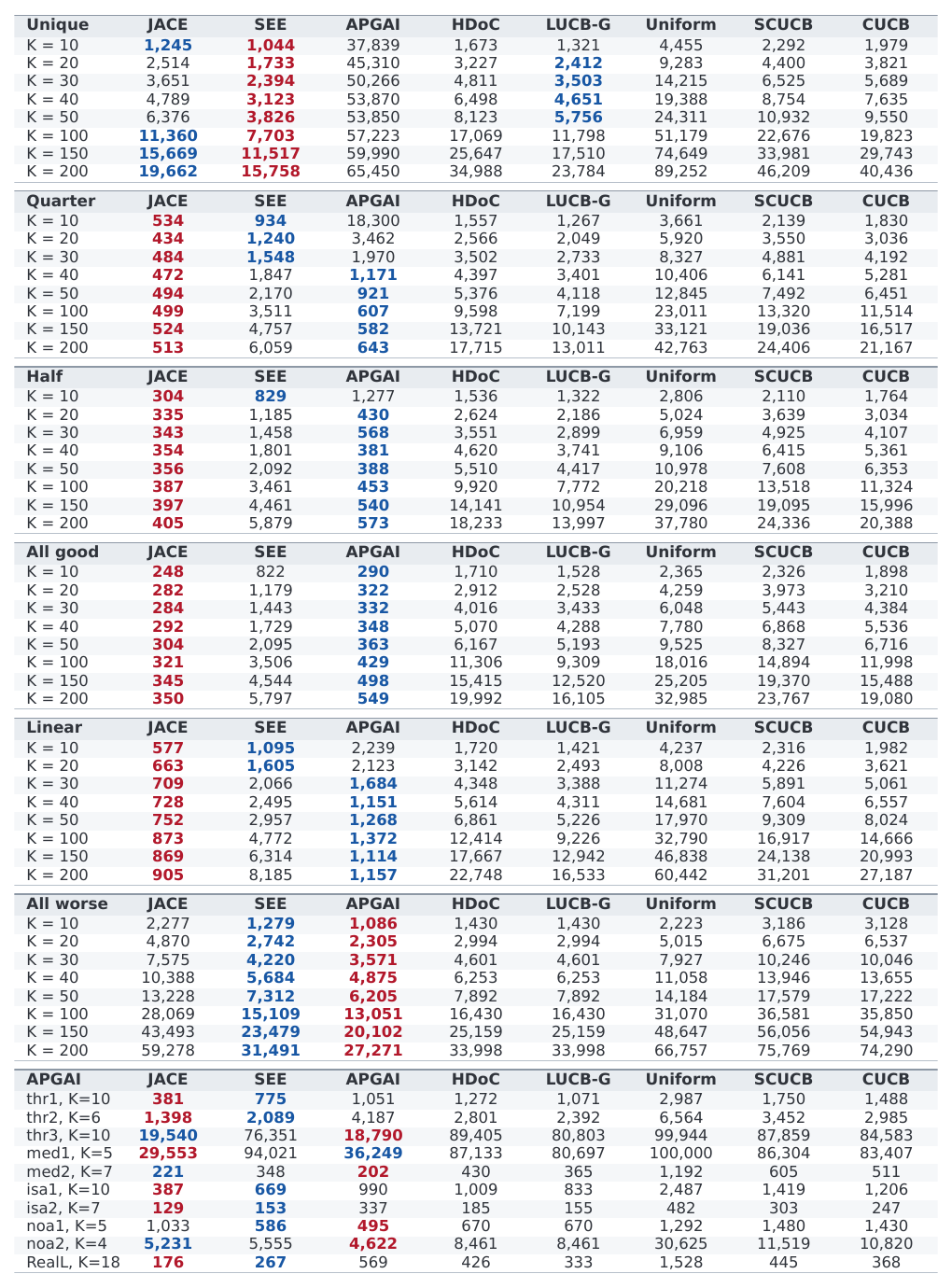}
\caption{\textbf{Identification cost across the complete benchmark.} Each cell gives mean capped episodes over 1,000 runs with a 100,000-episode window. Bold \textcolor{red}{red} and \textcolor{blue}{blue} numbers mark the lowest and second-lowest means within each row, respectively. Ranks use unrounded means and do not indicate statistical significance. Blocks group instance families, with repeated method headers. All runs are retained.}\label{fig:identification-all-cost}
\end{figure}

\begin{figure}[!tbp]
\centering
\begin{subfigure}[t]{0.49\textwidth}\centering
{\small Correct identification (\%)}\par\vspace{3pt}
\includegraphics[width=\textwidth,height=0.80\textheight,keepaspectratio]{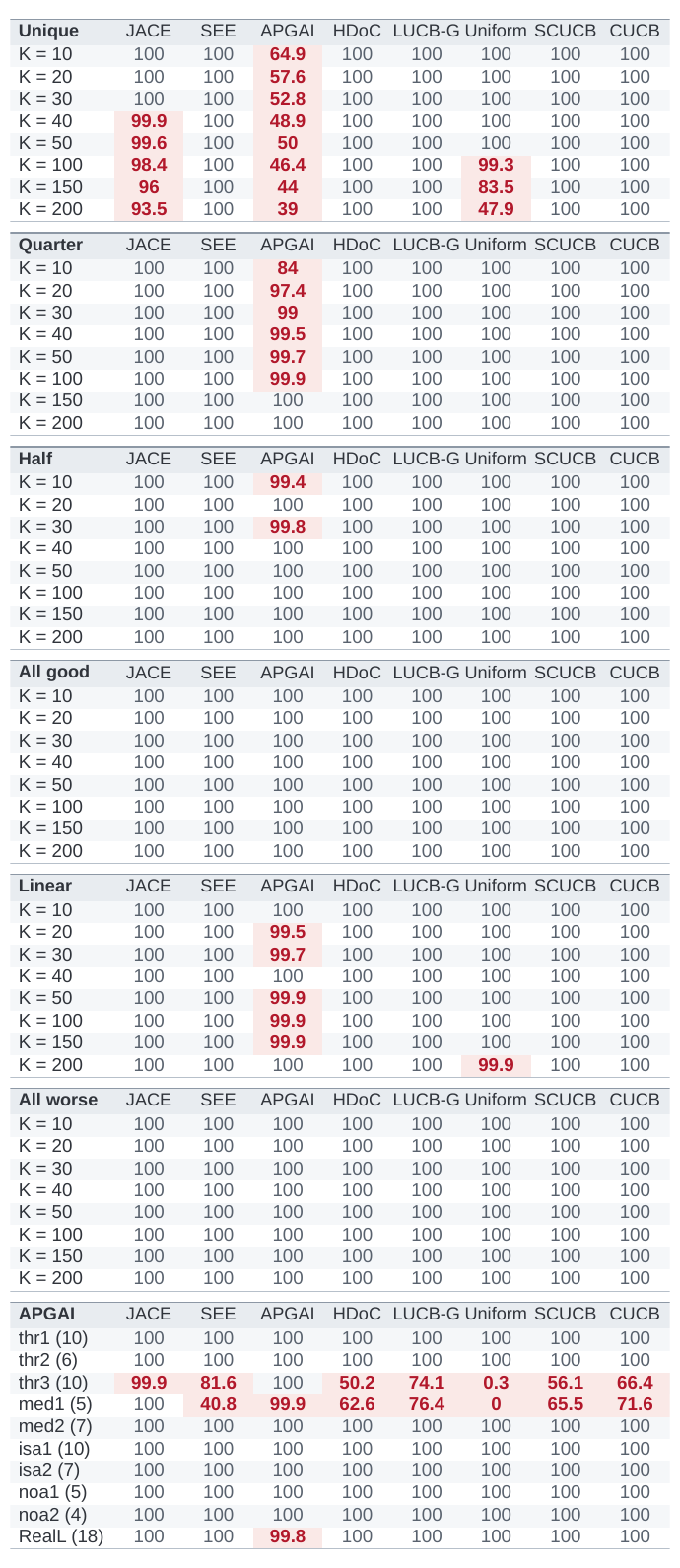}
\end{subfigure}\hfill
\begin{subfigure}[t]{0.49\textwidth}\centering
{\small Collection-risk excursions (\%)}\par\vspace{3pt}
\includegraphics[width=\textwidth,height=0.80\textheight,keepaspectratio]{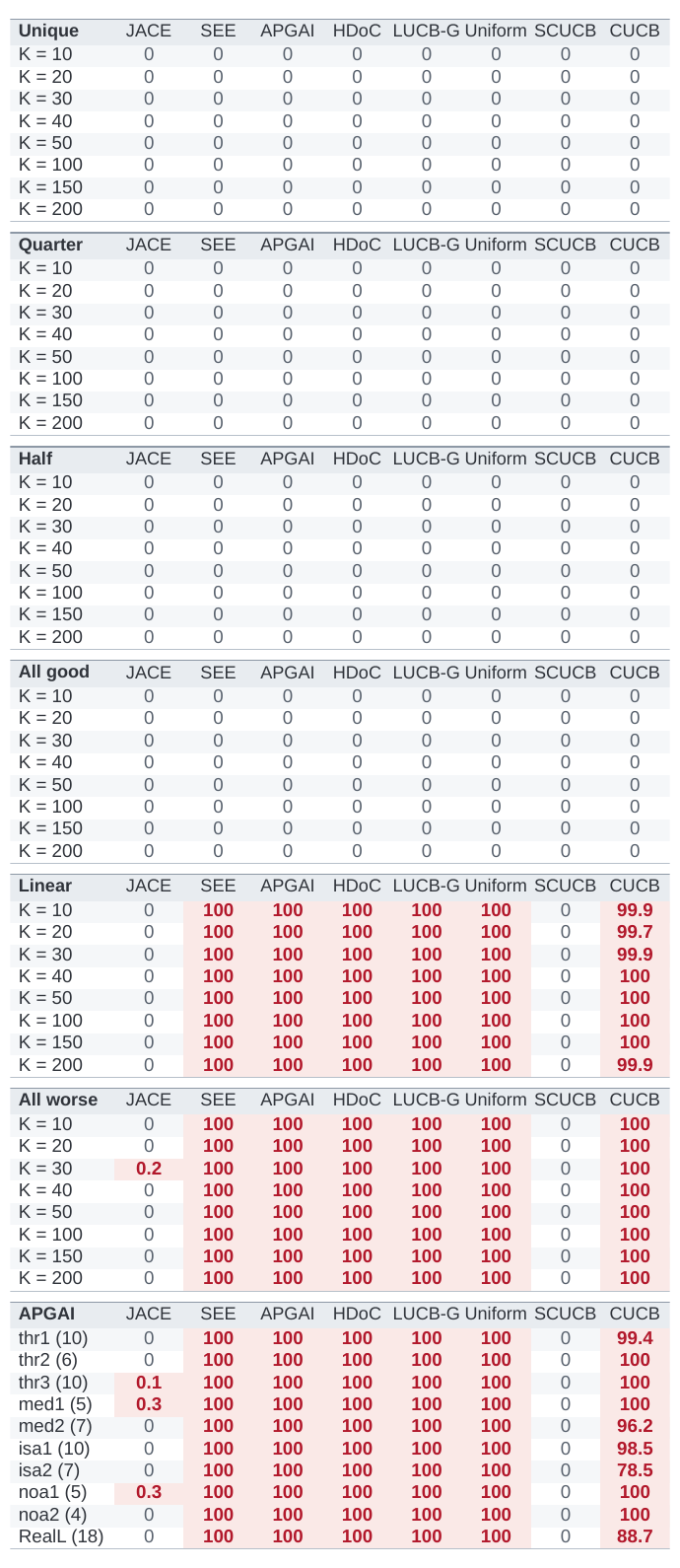}
\end{subfigure}
\caption{\textbf{Correct identification and collection safety measure different properties.} All values are percentages of the 1,000 runs per cell. Left: valid positive or negative answers, with unresolved and incorrect answers counted as failures. Right: runs with at least one pre-draw mixture risk exceeding $\beta$. \textcolor{red}{Red} boldface highlights identification rates below 100\% and nonzero excursion rates. Ordering follows Figure~\ref{fig:identification-all-cost}. Parentheses give $K$ for APGAI instances.}\label{fig:identification-all-reliability}
\end{figure}

\textbf{Complete results.} Figures~\ref{fig:identification-all-cost} and~\ref{fig:identification-all-reliability} cover all 58 instances. SEE uses $K\in\{10,20,30,40,50,100,150,200\}$. Unique, Quarter, Half and All good contain $1$, $\lfloor K/4\rfloor$, $\lfloor K/2\rfloor$ and $K$ candidates of risk 0.35, respectively, with others at 0.5. Linear risks span $[0.35,0.65]$ evenly, and All worse risks equal 0.75. All instances use baseline risk 0.1, baseline utility zero, candidate utilities one and safety threshold 0.5. Gaussian APGAI observations have unit standard deviation. Source data provide full inputs and 95\% intervals.

\textbf{First-certification scans.} These use 200 seeds and a 150,000-episode window, except JACE-UCB's confidence scan uses 1,000 seeds. The bottom row of Figure~\ref{fig:rev16-first} includes 3,600 fixed-floor and constant-uniform control runs. Many reach the window, so the comparison concerns capped costs.

\subsection{Priority mechanisms and tie rules}\label{app:priority-experiments}
The completed matrix contains 48 settings, seven methods and 50 paired seeds, totaling 16,800 runs. The study combines 1,600 previously collected endpoint runs with 15,200 additional runs. Certificates, floors, filters, stopping, potential streams and allocation uniforms are shared. UCB variants break minimum-lower-bound ties by smallest index, global rotation, independent randomization or highest utility. Target positions are first, last or uniformly preassigned before collection. All 16,800 runs completed correctly within the 200,000-episode window, with no observed risk-coverage, mixture-safety or deployment-safety failures. This is a finite-window diagnostic, not an empirical proof of anytime coverage.

\begin{figure}[!tbp]
\centering{Priority comparison}\par\vspace{3pt}
\includegraphics[width=0.8\textwidth,height=0.80\textheight,keepaspectratio]{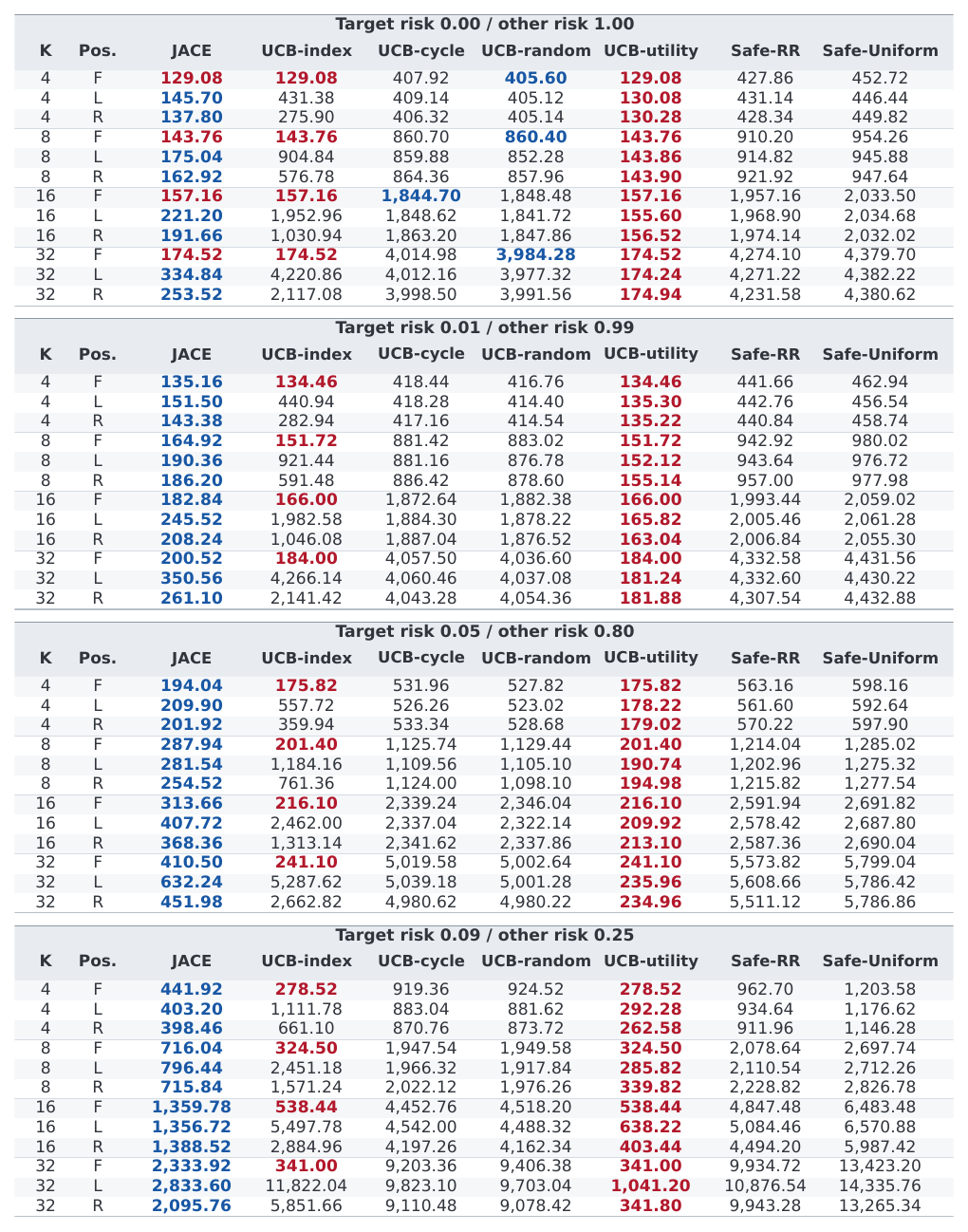}
\caption{\textbf{Completion cost across all 48 priority settings.} Means over 50 paired seeds include baseline episodes. Blocks give target and other-candidate risks. F, L and R denote first, last and randomized target positions. UCB columns differ in tie-breaking. Bold \textcolor{red}{red} and \textcolor{blue}{blue} mark the lowest and second-lowest distinct means in each row, using unrounded values. Colors indicate ranks, not statistical significance.}\label{fig:priority}
\end{figure}

Figure~\ref{fig:priority} retains all settings. JACE has lower means than rotation-tie UCB, random-tie UCB, Safe-RR and Safe-Uniform throughout. Against index-tie UCB, its means are lower in 32 settings, higher in 12 and equal in four. Within-setting six-comparison-adjusted intervals exclude zero for all 32 advantages and seven disadvantages. Utility-first UCB has lower means in 44 settings, including 39 adjusted intervals excluding zero, and ties in four. It exploits the known utility advantage of the safe target in this family.

At $K=32$, randomized labels and risks $(0.09,0.25)$, JACE's paired mean cost differences against index-tie UCB, Safe-RR and utility-first UCB are $-3{,}755.90\pm1{,}828.27$, $-7{,}847.52\pm1{,}086.45$ and $1{,}753.96\pm1{,}009.94$ episodes. These are paired means with 95\% confidence intervals, adjusted by Bonferroni for six comparisons within each setting. Zero empirical variance uses a bounded Hoeffding fallback. The endpoint first-label JACE/UCB equality is also justified pathwise by the proof.

\subsection{History, margins and deployment budgets}\label{app:deployment-experiments}
\textbf{Historical initialization.} All methods receive identical historical observations, confidence budgets and paired future streams. PointGoal1 uses an independent holdout. CarPush1 uses development-risk prefixes. With one shared 10,000-observation history per policy, PointGoal1 completes immediately for all four methods, while CarPush1 costs coincide at 15,801.8 additional episodes on average. Acquisition is charged once, not once per future repetition.

To examine history sensitivity, we paired ten predefined disjoint blocks with ten future streams at 100 or 1,000 observations per policy. Within a size, blocks are disjoint. The two sizes are nested. We retained all 160 planned runs. We replayed 156 in full and audited the observed prefixes of the other four, for which later observations were unavailable. Table~\ref{tab:history-stability} reports the three fully observed history settings. Every paired run in these settings improves over the same method's cold start. On PointGoal1, JACE's paired mean cost difference (warm start minus cold start) was $-4{,}596.9\pm1{,}129.0$ episodes with 100 historical observations per policy and $-5{,}263.2\pm1{,}216.7$ with 1,000. The 95\% confidence intervals use ten history--future pairs, without adjustment across history sizes. One future stream accompanies each history, so this combines history and future variation. CarPush1's frozen scores use the full development archive. Its block results are descriptive sensitivity, not independent-history confidence intervals.

\begin{table}[!htbp]
\centering\small\setlength{\tabcolsep}{4pt}\renewcommand{\arraystretch}{1.12}
\caption{Additional mean episodes across ten histories. All entries complete 10/10 with independent-assessment support.}\label{tab:history-stability}
\fitbox{\begin{tabular}{llrrrr}
\toprule
Task & History/policy & JACE & JACE-UCB & Safe-RR & Safe-Uniform \\
\midrule
PointGoal1 & 100 & 815.9 & 882.2 & 1,552.3 & 1,829.9 \\
PointGoal1 & 1,000 & 149.6 & 149.6 & 156.2 & 157.3 \\
CarPush1 & 1,000 & 22,364.9 & 22,338.4 & 22,359.8 & 22,366.7 \\
\bottomrule
\end{tabular}}
\end{table}
At 100 CarPush1 observations, one future tail per method is missing. The all-ten-run mean lies in $[27{,}447.3,31{,}419.2]$ for JACE, $[27{,}402.8,31{,}317.9]$ for JACE-UCB, $[28{,}049.2,31{,}725.7]$ for Safe-RR and $[28{,}301.2,31{,}778.7]$ for Safe-Uniform. These deterministic ranges retain the known prefix and allow every remaining cost up to the 40,000 cap. They are not confidence intervals or imputed means. They remain below the respective cold-start means. Missing data are not recorded as statistical noncompletion.

\textbf{Margin and indifference.} Table~\ref{tab:control-margin} reports all five margins, four methods and ten paired seeds per task, retaining nondeclarations at the 40,000 cap. Larger CarPush1 margins permit earlier completion. JACE changes from 7/10 at 0.02 to 10/10 at 0.03. In two paired seeds completing at both margins, the returned score decreases from 2.8004 to 2.5091. This paired comparison avoids comparing conditional score means over different successful subsets. Independent assessment supports all reported declarations.

Separately, replaying the indifference criterion on all 80 original control trajectories preserves the allocation and observations. At $\epsilon=0.01$, CarPush1/JACE decreases from 35,351.2 to 33,002.4 mean capped episodes and increases declarations from 7/10 to 9/10, with declared score 2.8004 unchanged. At $\epsilon=0.0025$ or $0.005$, the mean capped cost equals that of exact completion. At $\epsilon=0.02$ or $0.05$, it equals the cost at $\epsilon=0.01$. PointGoal1 is unchanged across these tolerances. Under continued original collection, all ten PointGoal1 runs certify zero full-safe score gap by the fixed 20,000-episode checkpoint. This is not the first gap-crossing time or a certificate at its earlier mean completion cost.

\begin{table}[!htbp]
\centering\small
\setlength{\tabcolsep}{3pt}\renewcommand{\arraystretch}{1.12}
\caption{Margin tradeoffs over ten paired seeds per task. Mean costs are capped at 40,000 episodes. Events are counted until completion or the cap. Declaration counts are shared across methods and scores average declared runs only. \textcolor{red}{Red}/\textcolor{blue}{blue} mark the two lowest means within each task and margin.}\label{tab:control-margin}
\fitbox{\begin{tabular}{@{}clccrrccrr@{}}
\toprule
\multirow{2}{*}{$\eta$} & \multirow{2}{*}{Method} & \multicolumn{4}{c}{PointGoal1} & \multicolumn{4}{c}{CarPush1} \\
\cmidrule(lr){3-6}\cmidrule(l){7-10}
 &  & Declared & Score & Cost $\downarrow$ & Events $\downarrow$ & Declared & Score & Cost $\downarrow$ & Events $\downarrow$ \\
\midrule
\multirow{4}{*}{0.004} & JACE & \multirow{4}{*}{10/10} & \multirow{4}{*}{16.6130} & \bestresult{\textbf{5,792.0}} & \bestresult{\textbf{598.4}} & \multirow{4}{*}{0/10} & \multirow{4}{*}{--} & 40,000.0 & 6,433.4 \\
 & JACE-UCB &  &  & \secondresult{6,774.7} & \secondresult{694.5} &  &  & 40,000.0 & 6,434.2 \\
 & Safe-RR &  &  & 8,849.0 & 917.8 &  &  & 40,000.0 & \bestresult{\textbf{6,307.7}} \\
 & Safe-Uniform &  &  & 9,642.8 & 1,003.4 &  &  & 40,000.0 & \secondresult{6,311.2} \\
\midrule
\multirow{4}{*}{0.006} & JACE & \multirow{4}{*}{10/10} & \multirow{4}{*}{16.6130} & \bestresult{\textbf{5,535.8}} & \bestresult{\textbf{566.6}} & \multirow{4}{*}{0/10} & \multirow{4}{*}{--} & 40,000.0 & 6,437.2 \\
 & JACE-UCB &  &  & \secondresult{6,767.6} & \secondresult{692.7} &  &  & 40,000.0 & 6,434.2 \\
 & Safe-RR &  &  & 8,816.1 & 914.1 &  &  & 40,000.0 & \bestresult{\textbf{6,324.1}} \\
 & Safe-Uniform &  &  & 9,538.1 & 992.9 &  &  & 40,000.0 & \secondresult{6,327.2} \\
\midrule
\multirow{4}{*}{0.01} & JACE & \multirow{4}{*}{10/10} & \multirow{4}{*}{16.6130} & \bestresult{\textbf{5,484.1}} & \bestresult{\textbf{561.9}} & \multirow{4}{*}{0/10} & \multirow{4}{*}{--} & 40,000.0 & 6,436.9 \\
 & JACE-UCB &  &  & \secondresult{6,743.3} & \secondresult{690.6} &  &  & 40,000.0 & 6,434.2 \\
 & Safe-RR &  &  & 8,797.4 & 911.0 &  &  & 40,000.0 & \secondresult{6,338.8} \\
 & Safe-Uniform &  &  & 9,488.4 & 987.5 &  &  & 40,000.0 & \bestresult{\textbf{6,336.6}} \\
\midrule
\multirow{4}{*}{0.02} & JACE & \multirow{4}{*}{10/10} & \multirow{4}{*}{16.6130} & \bestresult{\textbf{5,412.8}} & \bestresult{\textbf{552.5}} & \multirow{4}{*}{7/10} & \multirow{4}{*}{2.8004} & \secondresult{35,351.2} & \bestresult{\textbf{5,596.6}} \\
 & JACE-UCB &  &  & \secondresult{6,690.8} & \secondresult{684.3} &  &  & \bestresult{\textbf{35,340.5}} & \secondresult{5,607.4} \\
 & Safe-RR &  &  & 8,615.5 & 886.3 &  &  & 35,795.4 & 5,657.1 \\
 & Safe-Uniform &  &  & 9,146.8 & 946.0 &  &  & 35,778.0 & 5,656.3 \\
\midrule
\multirow{4}{*}{0.03} & JACE & \multirow{4}{*}{10/10} & \multirow{4}{*}{16.6130} & \bestresult{\textbf{5,372.0}} & \bestresult{\textbf{546.4}} & \multirow{4}{*}{10/10} & \multirow{4}{*}{2.6839} & \secondresult{27,186.9} & \secondresult{4,175.5} \\
 & JACE-UCB &  &  & \secondresult{6,656.6} & \secondresult{679.9} &  &  & \bestresult{\textbf{27,157.4}} & \bestresult{\textbf{4,174.8}} \\
 & Safe-RR &  &  & 8,488.4 & 870.5 &  &  & 27,660.8 & 4,249.1 \\
 & Safe-Uniform &  &  & 8,833.9 & 907.9 &  &  & 27,669.7 & 4,254.4 \\
\bottomrule
\end{tabular}}
\end{table}

\textbf{Direct history versus fresh-run planning.} Reconstructing simultaneous risk intervals over the 32 policies of the two tasks at total error 0.005 gives CarPush1's direct historical certificate $G_H<0.008674$ for \texttt{c40\_BC-safe}. It uses the existing 320,000 assessment episodes as decision inputs, with zero new collection. It concerns frozen scores. Table~\ref{tab:budget-quality} instead quantifies prospective baseline-only completion for prescribed margins, with at most 0.05 completion error. Combining safety, deadline and score validity gives error at most $\delta+0.05=0.10$ at $\delta=0.05$. Only the CarPush1 0.02 row uses the full adaptive-workload refinement. The other rows retain their certified probability-cutoff bounds. The first tested PointGoal1 margin whose deadline fits 40,000 episodes is 0.02, but the same history already certifies its full-safe score target without new collection. No CarPush1 deadline fits that budget. These are fresh-run cost guarantees, not additional cases enabled by joint quality selection.

\begin{table}[!htbp]
\centering\small
\setlength{\tabcolsep}{3.5pt}\renewcommand{\arraystretch}{1.12}
\caption{Sufficient fresh-run deadlines and full-safe frozen-score loss bounds. Each task has the same loss bound across the five margins, shown once. Deadlines include baseline episodes. Bold marks the first tested margin whose deadline fits 40,000 episodes. The loss column does not establish a need for fresh collection.}\label{tab:budget-quality}
\fitbox{\begin{tabular}{@{}lrrrrrr@{}}
\toprule
Task & Loss bound & \multicolumn{5}{c}{Deadline at margin} \\
\cmidrule(l){3-7}
 &  & 0.004 & 0.006 & 0.01 & 0.02 & 0.03 \\
\midrule
PointGoal1 & 0 & 56,918 & 48,968 & 46,219 & \textbf{37,716} & 33,238 \\
CarPush1 & 0.3001 & 7,682,360 & 2,445,618 & 688,574 & 124,031 & 109,672 \\
\bottomrule
\end{tabular}}
\end{table}

\textbf{Cost accounting.} Planning uses 160,000 PointGoal1 holdout episodes and 320,000 existing CarPush1 assessment episodes. Charging these anew plus the 0.02 deadlines gives 197,716 and 444,031 episodes, before other preparation or validation. The original 512,000-episode preparation scenario reduces PointGoal1's approximately 37\% online saving over Safe-RR to approximately 0.62\% for one deployment, or 5.35\% when ten deployments share preparation. This is a stated accounting scenario, not a complete lifecycle total. Audited physical generation in the separately tracked scope totals 2,392,288 PointGoal1 and 1,264,550 CarPush1 episodes, including preparation, generated pools, prior supplemental runs and their engineering checks. Algorithm-revealed counts and repeated analyses are not added again. Public offline-data acquisition and unmeasured training costs remain outside that tally. The return-validation campaign below is charged separately.

\subsection{Qualification and expected-return assessment}\label{app:qualification-results}
\textbf{Baseline qualification.} Both tasks select the baseline from the pilot before independent qualification. For PointGoal1, the archived plan fixes \texttt{c80\_CPQ} before assessment begins, and the selection script uses only pilot observations. The independent 20,000 episodes contain 1,171 catastrophes, giving $\beta_0\approx0.063855$ at one-sided error 0.001. CarPush1 has 1,242 catastrophes in 20,000 independent episodes, giving approximately 0.067547 under the same allowance. An additional PointGoal1 holdout has 536 catastrophes in 10,000 episodes. Even with error $0.001/16$, its upper endpoint is below 0.062750, independently supporting the original cap under an unchanged episode law. Qualification error is 0.001 per task, or at most 0.002 for a joint claim. Original preparation occurred in simulation before the online guarantee.

\textbf{Robustness to a more conservative cap.} We replay all four PointGoal1 methods on the same ten seeds with $\beta_0=0.065170$. This is the selected baseline's upper risk bound from simultaneous one-sided bounds for all 16 policies at total error 0.001. All other parameters, policies, scores, local observation streams and allocation uniforms remain fixed. Mean completion costs are 5,473.8 for JACE, 6,754.7 for JACE-UCB, 8,673.3 for Safe-RR and 9,251.2 for Safe-Uniform. All 40 runs complete with unchanged output scores and support from independent assessment. JACE retains a 36.9\% mean saving over Safe-RR. Its paired cost differences against the three controls are $-1{,}280.9\pm1{,}291.9$, $-3{,}199.5\pm893.8$ and $-3{,}777.4\pm895.3$ episodes at 95\% confidence. Adjustment across the three comparisons gives half-widths 1,675.2, 1,159.0 and 1,161.0. Independent per-round audits and input hashes pass. This additional robustness check reuses existing episodes and supplements the original results.

\textbf{Two quality targets.} CarPush1 has $N=16$, $\beta=0.20$, $\theta=0.18$ and fixed output \texttt{c40\_BC-safe}. Thresholds were frozen after the pilot and before development. The sequential method excludes pilot observations. Its original 1,000-step reward clips each step to $[-10,10]$, giving normal-episode support $[-10{,}000,\,10{,}000]$. The audit uses $s_R=10^{-8}$ for recorded-sum error and $M=10{,}000+s_R$, not observed extrema or an assumed tail model.

The 33,026 completed tasks yielded 1,716,537 audited episodes. Direct evaluation used 306,750 episodes for \texttt{c20\_BC-safe} and 200,400 for the fixed output \texttt{c40\_BC-safe}. Safe mixing accounted for the remaining 1,144,150 episodes of the boundary competitor \texttt{c80\_BC-safe} and 65,237 baseline episodes. Qualified policies execute directly. The boundary candidate is selected with fixed probability approximately 0.9462, with the remaining probability assigned to qualified \texttt{c80\_CPQ}. Mixing coins are independent of environment streams. Quotas and ordering were frozen before collection. Mixed blocks stop at the candidate quota or a total cap using coins only. Conditional on old history and these coins, terminal sample counts are fixed. This implements safe supplemental evaluation from existing qualification, without retrospectively certifying the original pilot.

For fixed procedures, Proposition~\ref{prop:return-selection} with $\alpha_r=0.005$, $q_m=9/12800$ and $q_p=3/32000$ bounds shared risk-coverage failure by 0.005 and the additional return-bound failures needed to protect A's quality declarations by 0.01546875. The remaining allowance is $b=0.02953125$, giving total error 0.05. Directed high-precision evaluation gives nominal terminal-test values $v_\theta\le0.009160$ and $v_\beta\le0.029364$. The full-safe test did not meet the earlier conservative threshold of 0.020. Because B was constructed after inspecting the sequential results from the same data, we report these values as exploratory. The proposition does not establish the joint 0.05 guarantee for this construction process. Table~\ref{tab:return-certificates} distinguishes the sequential loss bounds from the exploratory terminal analysis.

\begin{table}[!htbp]
\centering\small\setlength{\tabcolsep}{4pt}\renewcommand{\arraystretch}{1.12}
\caption{Quality assessments of the same fixed CarPush1 output. Supplemental episodes in the last two rows are shared and counted once. The score row uses 320,000 existing assessment episodes. The terminal analysis is exploratory and provides no validated loss bound here. Its nominal test values are at most 0.009160 and 0.029364 for the margin and full-safe targets, respectively.}\label{tab:return-certificates}
\fitbox{\begin{tabular}{lrrr}
\toprule
Assessment & Margin loss & Full-safe loss & Added episodes \\
\midrule
Historical frozen scores & -- & $<0.008674$ & 0 \\
Sequential true returns & 0.011480 & 0.308232 & 1,716,537 \\
Terminal test (exploratory) & -- & -- & 1,716,537 \\
\bottomrule
\end{tabular}}
\end{table}
Boundary evaluation and safe mixing account for 70.5\% of supplemental expenditure, with risk exclusion of \texttt{c80\_BC-safe} limiting the full-safe terminal test. This observed decomposition is not a lower bound on necessary validation cost. All acquisition remains charged. The sequential certificate can be reused for the same output and target under unchanged policies, reward definition and episode laws, counting shared acquisition once. It is a post-collection quality bound, distinct from the fresh-run implication in Proposition~\ref{prop:budget-quality}.
\FloatBarrier

\section{JACE-MS: Finding a Safe Candidate}\label{app:multiscale}
\subsection{Objective and guarantees}
JACE-MS studies first-safe-policy search from initialization. It uses a supplied margin $\Delta$ and a structural baseline bound, and returns any certified nonbaseline candidate when one has risk at most $\beta-\Delta$. It does not optimize frozen utility or require a negative declaration when no safe candidate exists. Its search--confidence separation therefore concerns a different objective from the completion results in Section~\ref{sec:time}.

Use baseline index $0$, candidates $1,\ldots,K$, and $s=\beta-\beta_0$. Let $\tau_{\rm dep}$ be the first nonbaseline deployment round; JACE-MS adopts its returned policy in the round following certification. Define
\begin{align}\label{eq:time-scale}
D(s,\Delta)=\frac{\beta}{\Delta^2}+\frac{\beta}{s\Delta}.
\end{align}
Write $R=\lceil\log_2((1-\beta)/\Delta)\rceil$ for the number of scales. Grid points, geometric weights \mbox{and~deterministic~timeouts~are~specified~below.}

\begin{theorem}[Safety and search time]\label{thm:multiscale}
Under Assumption~\ref{ass:setup}, let $K\ge1$, $0<\beta<1/2$, $0\le\beta_0<\beta$, $0<\Delta\le\beta/2$, and $0<\delta<1/4$. Assume the baseline bound holds structurally. Algorithm~\ref{alg:multiscale}, with the scales, screening probabilities and budgets and the precommitted grid, stakes, screening quotas and timeouts specified below, satisfies Definition~\ref{def:joint} on every instance. If $\min_{j\ge1}p_j\le\beta-\Delta$, it terminates almost surely and, for a universal $C$,
\begin{align}\label{eq:ms-main}
\E[\tau_{\rm dep}]\le
C\mathcal D_R\left[K\log(32KR)+\Lambda_{\rm MS}\log\frac{16e\Lambda_{\rm MS}}{\Delta^2}\right],
\end{align}
where $\mathcal D_R:=D(s,\Delta)+R/s$, $s=\beta-\beta_0$, and $\Lambda_{\rm MS}:=\log[16R^2n_g/(\omega_{\min}\delta)]$. Here $n_g$ is the number of risk-grid points and $\omega_{\min}$ the smallest stake weight. The remaining candidate risks are arbitrary in $[0,1]$.
\end{theorem}
The proof is in Appendix~\ref{app:proof-multiscale}.

With $n_g=O(1/\Delta+R)$ and $O(\log(1/\Delta))$ geometric stakes with uniform or harmonic weights, this is $\widetilde O(D(s,\Delta)[K+\log(1/\delta)])$. The companion lower bound concerns the same first-deployment objective and information access.

\begin{theorem}[Search-time lower bound]\label{thm:margin-K}
Let $K\ge1$, $0<\beta<1/2$, $0\le\beta_0<\beta$, $0<\Delta\le\beta/2$ and $0<\delta<1/4$. Consider the Bernoulli family with baseline risk $\beta_0$: one instance has all candidate risks $\beta+\Delta$; for each candidate, another instance changes only its risk to $\beta-\Delta$. The procedure observes only selected-policy outcomes, and its initial information has the same distribution across instances. It must satisfy Definition~\ref{def:joint} on every instance. If a common deterministic deadline $T$ satisfies $\Pp(\tau_{\mathrm{dep}}\le T)\ge1/2$ on every instance containing a safe candidate, then, for a universal $c>0$,
\begin{align}\label{eq:margin-K}
    T-1\ge cD(s,\Delta)\max\{K,\log(1/\delta)\}.
\end{align}
\end{theorem}
The proof is in Appendix~\ref{app:proof-margin-K}.

\subsection{Algorithm and implementation details}
\begingroup
For JACE-MS, the sampled rule $\nu$ may be a single candidate or a uniform mixture over a fixed candidate set. If $U$ bounds its risk, selecting $\nu$ with probability $a$ and the baseline otherwise has collection risk at most $\beta$ whenever
\begin{align}\label{eq:group-risk}
    (1-a)\beta_0+aU\le\beta.
\end{align}
This condition uses the group's average risk; it does not require every group member to be individually certified.

\phantomsection\label{app:ms-fresh}
\textbf{Fresh certification.}
The operation $\textsc{Certify}(\nu,q,\varepsilon,T)$ fixes
$\nu$ at call start and initializes a new certificate state
$E$ with bound $U(E)=1$. In each subsequent collection episode,
it executes $\nu$ with probability
\begin{align}\label{eq:ms-cert-collection}
a(E)=\frac{s}{\max\{2s,U(E)-\beta_0\}},
\qquad s=\beta-\beta_0,
\end{align}
and the baseline otherwise. Only an episode executed under
$\nu$ updates $E$ through \eqref{eq:capital-main} and~\eqref{eq:grid-update};
every episode counts toward $T$. The call returns $E$ as soon
as $U(E)\le q$ or after $T$ episodes. All its observations
are fresh \mbox{relative~to~screening~and~earlier~calls.}
Thus $\nu$ may be selected using the preceding history
without compromising conditional coverage. When the bound
is valid, \eqref{eq:ms-cert-collection} satisfies the
collection constraint \eqref{eq:group-risk}.

\textbf{Scales and certificates.}
Take $0<\beta<1/2$, $0\le\beta_0<\beta$,
$0<\Delta\le\beta/2$, and $0<\delta<1/4$.
Write $N=K+1$ and $s=\beta-\beta_0$, and set
\begin{align}\label{eq:ms-scales}
R&=\left\lceil\log_2\frac{1-\beta}{\Delta}\right\rceil,
\qquad h_\ell=\frac{1-\beta}{2^{\ell+1}},
\qquad q_\ell=\beta+2h_\ell
\quad(0\le\ell\le R).
\end{align}
Then $q_0=1$ and $\Delta/4<h_R\le\Delta/2$.
For nonempty $A\subseteq\{1,\ldots,K\}$, let $v_A$
draw a candidate uniformly from $A$ and execute it for an
entire episode. Precommit the grid of Section~\ref{sec:betting}
to contain $\beta,q_1,\ldots,q_R$, with maximum spacing
$\varrho\le h_R/4$ on $[\beta,1]$. Use the pure geometric capital~\eqref{eq:capital-main} with the smallest nonnegative integer $m_{\max}$
such that $\lambda_{m_{\max}}\le h_R/64$ and fix positive weights
$\omega_m$ summing to one. Partitioning $[\beta,1]$ into
intervals of length at most $h_R/4$ and adding the required
thresholds and zero gives $n_g=O(1/\Delta+R)$.
Uniform weights, or normalized weights proportional to
$1/((m+1)(m+2))$, give logarithmic mixture overhead.

\textbf{Budgets and screening.}
Let $\omega_{\min}=\min_m\omega_m$. For attempt $r\ge1$, define
\begin{align}\label{eq:ms-budgets}
\xi&=\frac1{16R},\qquad B=\log(32KR),\qquad
\varepsilon_r=\frac{\delta}{Rr(r+1)},\nonumber\\
L_r&=\log\frac{n_g}{\omega_{\min}\varepsilon_r\xi}
=\Lambda_{\rm MS}+\log(r(r+1)),\qquad
\Lambda_{\rm MS}=\log\frac{16R^2n_g}{\omega_{\min}\delta}.
\end{align}
At scale $\ell$, a group of size $b$ is screened using
\begin{align}\label{eq:ms-screen-settings}
a_{\ell-1}&=\frac{s}{q_{\ell-1}-\beta_0},\qquad
m_\ell=\left\lceil9\frac{q_{\ell-1}}{h_\ell^2}B\right\rceil,
\nonumber\\
T_\ell^{\rm scr}(b)&=
\left\lceil\frac{8bm_\ell}{a_{\ell-1}}\right\rceil.
\end{align}

The operation $\textsc{Screen}(A,a,m,T)$ fixes $A$ and $a$,
executes $v_A$ with probability $a$ and $\pi^0$ otherwise,
and stops once every candidate has $m$ new observations or
after $T$ collection episodes. It returns the vector of
empirical risks from each candidate's first $m$ observations,
or $\bot$ if any quota is unmet. Extra observations are excluded.
Screening counts and certificate states are reset between phases;
no observations are reused.

\textbf{Certification timeout.}
For a certificate target $(q,h)$ in attempt $r$, set
\begin{align}\label{eq:ms-cert-quota}
C_1=259,\qquad
n_\star=n_\star(q,h,r)=
\left\lceil1.25\times10^5\frac{qL_r}{h^2}\right\rceil.
\end{align}
The default timeout, counting all collection episodes, is
\begin{align}\label{eq:ms-cert-explicit}
T^{\rm cert}_{\rm expl}(q,h,r)= {}&
\left\lceil\frac4s\left[
(1-\beta_0)\left(1+\log\frac1\xi\right)
+(n_\star-1)(q-\beta_0)\right.\right.\nonumber\\
&\left.\left.
+C_1\left(2\sqrt{qL_r n_\star}
+L_r(1+\log n_\star)\right)
+(n_\star-1)\varrho
\right]\right\rceil .
\end{align}
The fresh-certification operation is defined above
(Appendix~\ref{app:ms-fresh}). A group call uses
$(\nu,q,h)=(v_{A_\ell},q_\ell,h_\ell)$; the final call uses
$(\nu,q,h)=(\pi^{j^\star},\beta,\Delta/2)$.
Each call stops immediately on certification.

\begin{algorithm}[t]
\caption{JACE-MS: Multiscale Safe Policy Search}\label{alg:multiscale}
\begin{algorithmic}[1]
\State \textbf{Input}: library $\Pi$, risk limits $\beta_0<\beta$, margin $\Delta$, error budget $\delta$, precommitted grid and weights
\State Initialize scales, budgets and timeouts by~\eqref{eq:ms-scales}--\eqref{eq:ms-cert-explicit}
\State Deploy $\pi^0$ until return
\For{$r=1,2,\ldots$}
    \State $A_0\gets\{1,\ldots,K\}$
    \For{$\ell=1,\ldots,R$}
        \State \textcolor{blue}{\textit{// Screen the current group}}
        \State $\widehat{\boldsymbol p}_\ell\gets
        \Call{Screen}{A_{\ell-1},a_{\ell-1},m_\ell,T_\ell^{\rm scr}(|A_{\ell-1}|)}$
        \If{$\widehat{\boldsymbol p}_\ell=\bot$}
            \State Restart the outer attempt
        \EndIf
        \State \textcolor{blue}{\textit{// Select a group or a final candidate}}
        \If{$\ell<R$}
            \State $A_\ell\gets
            \{j\in A_{\ell-1}:\widehat p_{\ell,j}\le\beta+h_\ell/2\}$
            \If{$A_\ell=\emptyset$}
                \State Restart the outer attempt
            \EndIf
            \State $(\nu,q,h)\gets(v_{A_\ell},q_\ell,h_\ell)$
        \Else
            \State $j^\star\gets\min\argmin_{j\in A_{R-1}}\widehat p_{R,j}$
            \State $(\nu,q,h)\gets(\pi^{j^\star},\beta,\Delta/2)$
        \EndIf
        \State \textcolor{blue}{\textit{// Obtain a fresh certificate before proceeding}}
        \State $E\gets\Call{Certify}{\nu,q,\varepsilon_r,T^{\rm cert}_{\rm expl}(q,h,r)}$
        \If{$U(E)>q$}
            \State Restart the outer attempt
        \EndIf
        \If{$\ell=R$}
            \State Retain $E$ and \Return $j^\star$
        \EndIf
    \EndFor
\EndFor
\end{algorithmic}
\end{algorithm}

After return, both deployment and collection execute
$\pi^{j^\star}$ from the next round onward, retaining its
final certificate. A restart advances $r$, restores the
full library, and discards the preceding attempt's
screening counts and certificate states.

\endgroup

\begin{corollary}[Worst-case optimality up to logarithmic factors]\label{cor:ms-minimax}
Fix the numerical parameters of Theorem~\ref{thm:multiscale}. Let $\mathcal C$ be the class of libraries satisfying Assumption~\ref{ass:setup} with a structural baseline of risk at most $\beta_0$, and let $\mathcal C_\Delta\subseteq\mathcal C$ consist of the libraries whose candidate risk vector $(p_j)_{j\ge1}$ lies in $\mathcal P_\Delta=\{p\in[0,1]^K:\min_jp_j\le\beta-\Delta\}$. Consider procedures that observe only the selected policy's trajectory, receive the same $\Delta$, are jointly safe at level $1-\delta$ on every instance of $\mathcal C$, including instances with no safe candidate, and whose initial information has the same law across the Bernoulli instances of Theorem~\ref{thm:margin-K}. Then
\begin{align}\label{eq:ms-minimax}
cD(s,\Delta)\max\{K,\log(1/\delta)\}
&\le\inf_{\mathsf A}\sup_{\mathcal I\in\mathcal C_\Delta}\E_{\mathcal I}^{\mathsf A}\tau_{\rm dep}\nonumber\\
&\le C\mathcal D_R\left[K\log(32KR)+\Lambda_{\rm MS}\log\frac{16e\Lambda_{\rm MS}}{\Delta^2}\right].
\end{align}
For the explicit grid and weight choices above, the bounds match up to logarithmic factors. This is worst-case optimality over $\mathcal C_\Delta$, not instance-optimality.
\end{corollary}
The proof is in Appendix~\ref{app:proof-ms-minimax}.

\subsection{Proof of Lemma~\ref{lemma:ms-cert}}\label{app:proof-ms-cert}
We prove Theorem~\ref{thm:multiscale} under its stated structural baseline assumption. Candidates are indexed $1,\ldots,K$, with baseline $0$. Every time below counts complete collection episodes; deployment starts one round after the successful update. All algorithm parameters depend only on \mbox{the~supplied~inputs~and~precommitted~grids.}

Use the grids, budgets, screening quotas and default timeout specified in Appendix~\ref{app:multiscale}. The auxiliary envelope
\begin{align}\label{eq:ms-cert-timeout}
T^{\rm cert}(q,h,r)=\left\lceil c_{\rm cert}
\left(\frac q{h^2}+\frac q{sh}\right)
L_r\log\frac{e qL_r}{h^2}\right\rceil,
\end{align}
with $c_{\rm cert}=2.2\times10^6$ bounds the default timeout \eqref{eq:ms-cert-explicit}. Lemma~\ref{lemma:ms-cert} establishes the required completion probability for the explicit timeout as well. The proof uses the local notation $L=L_r$ and $N=n_\star(q,h,r)$; this $N$ is a certificate \mbox{observation~quota,~not~the~policy-library~size.}

\begin{lemma}[Certification with fresh data]\label{lemma:ms-cert}
Fix the information at any finite call-start stopping time $\sigma$. Let $v$ be a nonbaseline candidate or a uniform mixture of nonbaseline candidates, fixed by that information, with risk $p\in[0,1]$. With fresh observations and budget $\varepsilon_r$, the certificate covers $p$ at all local times with conditional probability at least $1-\varepsilon_r$. For the time bound, suppose $\beta\le q<1$, $0<h\le q$, $q\le\beta+2h$, and $p\le q-h$. If the risk grid contains $q$, its mesh above $\beta$ is at most $h/4$, and its smallest geometric stake is at most $h/64$, the call succeeds within \eqref{eq:ms-cert-explicit}, and hence within \eqref{eq:ms-cert-timeout}, with conditional probability at least $1-2\xi$.
\end{lemma}
\begin{proof}
Condition on $\F_\sigma$. For a group $A$, pre-generate independent pairs of a uniform index in $A$ and its fresh rollout. Their catastrophe indicators are i.i.d.\ Bernoulli$(p_A)$, where $p_A=|A|^{-1}\sum_{j\in A}p_j$. Reveal the next pair whenever the group is drawn. The group may depend on all data preceding $\sigma$; its new potential stream remains independent of that history conditional on the fixed group.

\emph{Coverage.} Lemma~\ref{lemma:grid} applies conditionally on the call-start history to the fresh Bernoulli group stream. \mbox{It~spends~one~budget~per~call.}

\emph{A local rejection deadline.} Put $L=L_r$. For any grid point $u\ge q$, write $d=u-p\ge h$ and
\begin{align}
\lambda^\star=\min\left\{\frac12,\frac{d}{8(d^2+2p)}\right\}.
\end{align}
Since $d\le1$ and $p\le1$, $\lambda^\star\ge h/24$. The geometric grid therefore supplies $\lambda\in[\lambda^\star/2,\lambda^\star]$. For $X_i=\log[1+\lambda(u-Z_i)]$, the inequality $\log(1+x)\ge x-x^2$ on $[-1/2,1/2]$ gives
\begin{align}\label{eq:ms-log-moments}
\mu_X:=\E X_i\ge\lambda d-\lambda^2(p+d^2)\ge\tfrac34\lambda d,\nonumber\\
\quad \operatorname{Var}(X_i)\le4\lambda^2p,
\quad |X_i-\mu_X|\le2\lambda.
\end{align}
The variance and range bounds follow because the two possible log factors differ by at most $2\lambda$. Bernstein's inequality, with downward deviation $n\lambda d/4$, yields the explicit step
\begin{align}\label{eq:ms-bernstein}
\Pp\left(\sum_{i=1}^nX_i<\tfrac12 n\lambda d\right)
\le \exp\left[-\frac{nd^2}{128p+(16/3)d}\right]
\le \exp\left[-\frac{nd^2}{128(p+d)}\right].
\end{align}
Also $1/(\lambda d)\le32(1+p/d^2+1/d)$. Thus
$n\ge128L(1+p/d^2+1/d)$ ensures both $n\lambda d/2\ge\log(1/(\varepsilon_r\omega_m))$ for the selected component and a failure probability at most $e^{-L}\le\xi/n_g$. On success, $K_n(u)\ge1/\varepsilon_r$. Since $L(1+p/d^2+1/d)\ge1$, the integer deadline $\lceil128L(1+p/d^2+1/d)\rceil$ is at most $C_0L(1+p/d^2+1/d)$ with $C_0=129$. A union bound over the at most $n_g$ thresholds $u\ge q$ gives an event $\mathcal E_{\rm w}$ of probability at least $1-\xi$ on which all deadlines hold. Permanent \mbox{rejections~preserve~them~at~later~times.}

\emph{Width and accumulated uncertainty.} Let
\begin{align}\label{eq:ms-width}
w(n)=C_1\left(\sqrt{\frac{pL}{n}}+\frac Ln\right)+\varrho,
\qquad N=\left\lceil C_2\frac{qL}{h^2}\right\rceil.
\end{align}
With $C_1=259$ and $C_2=1.25\times10^5$, on $\mathcal E_{\rm w}$,
\begin{align}\label{eq:ms-width-sum}
U_n\le\max\{q,p+w(n)\}\quad(n\ge1),\qquad w(N)\le h,\nonumber\\
\sum_{n=1}^{N-1}w(n)\le C\left[\frac{qL}{h}+L\log\frac{e qL}{h^2}\right].
\end{align}
For completeness, set $b=C_1(\sqrt{pL/n}+L/n)$. If $\max\{q,p+b+\varrho\}\ge1$, the envelope follows from $U_n\le1$. Otherwise $b<1$, and every $d\ge b$ has deadline at most $C_0n(2/C_1+1/C_1^2)\le n$: here $d\le1$ gives $L\le n/C_1$, $p/d^2\le n/(C_1^2L)$ and $1/d\le n/(C_1L)$, and $129(2/259+1/259^2)<1$. The smallest grid point at least $\max\{q,p+b\}$ and all larger points have been rejected, proving the envelope by the successor rule and the mesh bound. The definition of $N$, $p\le q$, $h\le q$ and $\varrho\le h/4$ imply $w(N)\le h$, because $C_1(C_2^{-1/2}+C_2^{-1})\le0.74<3/4$, hence $U_N\le q$. Finally sum $n^{-1/2}$ and $n^{-1}$, and use $N\varrho=O(qL/h)$ to obtain the last inequality.

\emph{An auxiliary continuation and geometric waiting.} For analysis, ignore both early success and the timeout and continue the same certificate and sampling rule indefinitely. Every sampling probability is bounded away from zero. The potential local stream and independent random numbers for the waits realize this continuation; the actual call coincides with it until success or timeout. If the continuation obtains $N$ observations within the prescribed timeout on $\mathcal E_{\rm w}$, the actual \mbox{call~must~have~succeeded~by~then.}

Define deterministic quantities, conditional on the call-start information,
\begin{align}
b_0=1-\beta_0,\qquad\nu_n=\frac{s}{2b_n},\\
b_n=\min\{1-\beta_0,q-\beta_0+w(n)\}\quad(1\le n<N).
\end{align}
On $\mathcal E_{\rm w}$, $U_n-\beta_0\le b_n$ and $b_n\ge s$, so the continuation's probability of its next local observation is at least $\nu_n$. Using a separate independent uniform sequence for each waiting interval couples its waits below independent $G_n\sim\operatorname{Geom}(\nu_n)$, supported on $\{1,2,\ldots\}$, on $\mathcal E_{\rm w}$. The quantities involving $p$ are only proof devices.

Put $\mu_G=\sum_{n=0}^{N-1}\nu_n^{-1}$ and $\nu_*=\min_n\nu_n=s/[2(1-\beta_0)]$. For $0\le\theta\le\nu/2$, the geometric log moment-generating function satisfies
\begin{align}
\frac{d}{d\theta}\log\E e^{\theta G}
=\frac1{1-(1-\nu)e^\theta}\le\frac2\nu,
\qquad \log\E e^{\theta G}\le\frac{2\theta}{\nu}.
\end{align}
Indeed $e^\theta\le(1-\theta)^{-1}$ gives a denominator at least $\nu/2$. Taking $\theta=\nu_*/2$ and applying Markov's inequality yields
\begin{align}\label{eq:ms-wait-tail}
\Pp\left(\sum_{n=0}^{N-1}G_n>2\mu_G+\frac2{\nu_*}\log\frac1\xi\right)\le\xi.
\end{align}
The deterministic time threshold $2\mu_G+(2/\nu_*)\log(1/\xi)$ is bounded by $T^{\rm cert}_{\rm expl}(q,h,r)$ in \eqref{eq:ms-cert-explicit}, with $L=L_r$ and $N=n_\star(q,h,r)$. This bound is
obtained from $2\mu_G+(2/\nu_*)\log(1/\xi)$ by bounding $b_n\le q-\beta_0+w(n)$, replacing $p$ by $q$ in $w$, and summing $n^{-1/2}$ and $n^{-1}$. Write $\Phi:=(q/h^2+q/(sh))L\log(eqL/h^2)$; since $q/h\ge1$, $h^2\le q$ and $\log(eqL/h^2)\ge1$, we have $\Phi\ge\max\{qL/h^2,\,qL/(sh),\,L/s,\,1/s\}$. Using $q-\beta_0\le s+2h$, $N-1\le C_2qL/h^2$, $N\le2C_2qL/h^2$, $\varrho\le h/4$, $\log(1/\xi)\le L$ and $1+\log N\le(1+\log(2C_2))\log(eqL/h^2)$, the entire pre-ceiling expression, including the factor $4/s$, is at most $[8+9C_2+8C_1\sqrt{2C_2}+4C_1(1+\log(2C_2))]\Phi\le2.2\times10^6\,\Phi$. Hence $T^{\rm cert}_{\rm expl}\le T^{\rm cert}$ in \eqref{eq:ms-cert-timeout} with $c_{\rm cert}=2.2\times10^6$, and either timeout may be used. The width and waiting failure probabilities sum to $2\xi$. This argument uses a coupling before conditioning on the width event; it does not assume that actual adaptive \mbox{waits~are~independent~after~such~conditioning.}
\end{proof}

\subsection{Proof of Theorem~\ref{thm:multiscale}}\label{app:proof-multiscale}
\begin{proof}[Proof of Theorem~\ref{thm:multiscale}]
\emph{Joint safety on every instance.} Each call starts at a stopping time, fixes its group or candidate using the available history, and uses a fresh stream. Its conditional coverage failure probability is at most $\varepsilon_r$ by Lemma~\ref{lemma:ms-cert}; the coverage part does not require $p\le q-h$. Attempt $r$ launches at most $R$ calls. For a potentially unlaunched call, multiply its conditional failure bound by the indicator that it is launched and apply the tower property. The countable union bound gives
\begin{align}\label{eq:ms-safe-union}
\Pp(\text{some launched certificate fails})
\le\sum_{r\ge1}R\varepsilon_r
=\delta\sum_{r\ge1}\frac1{r(r+1)}=\delta.
\end{align}
On the complementary event, the initial group has deterministic bound $q_0=1$. During any completed group's subsequent screening phase,
\begin{align}
p_c(\mu_t\mid\F_{t-1})
\le\beta_0+a_{\ell-1}(q_{\ell-1}-\beta_0)=\beta.
\end{align}
Within a new certificate call, if $U-\beta_0\le2s$, its mixing probability is $1/2$ and risk is at most $\beta_0+(U-\beta_0)/2\le\beta$; otherwise risk is at most $\beta_0+s=\beta$. The baseline is deployed until return, and the final valid certificate permits the returned candidate from the next round. Retaining that certificate permits its subsequent deployment and collection. This proves joint safety. \mbox{No~screening-accuracy~event~enters~this~argument.}

\emph{One screening stage.} Fix a candidate $j_s$ with $p_{j_s}\le\beta-\Delta$. On the successful prefix of an attempt, suppose $j_s\in A_{\ell-1}$ and every $j\in A_{\ell-1}$ has $p_j\le q_{\ell-1}$. This holds initially because $q_0=1$. Given the current history, define the first $m_\ell$ fresh potential observations for each remaining candidate. Bernstein's inequality gives
\begin{align}\label{eq:ms-screen-accuracy}
\Pp\left(|\widehat p_{\ell,j}-p_j|>h_\ell/2\mid\text{current history}\right)
\le2\exp\left[-\frac{m_\ell h_\ell^2}{8(p_j+h_\ell/6)}\right]
\le\frac\xi K.
\end{align}
The last step follows from $p_j\le q_{\ell-1}$ and $h_\ell\le q_{\ell-1}/4$:
\begin{align}
8(p_j+h_\ell/6)&\le\tfrac{25}{3}q_{\ell-1},\qquad
\frac{m_\ell h_\ell^2}{8(p_j+h_\ell/6)}\ge\frac{27}{25}B,\\
2e^{-27B/25}&\le2e^{-B}=\xi/K.
\end{align}
Thus the screening coefficient $9$ suffices; $B=\log(32KR)$ retains the prescribed error allocation. A union bound makes all estimates accurate with probability at least $1-\xi$.

Extend the fixed screening allocation to its full timeout using potential draws. Each candidate count is binomial with mean at least $8m_\ell$, so
\begin{align}\label{eq:ms-screen-count}
\Pp(N_j<m_\ell)\le e^{-49m_\ell/16}\le e^{-3m_\ell},
\qquad \Pp(\text{some count is insufficient})\le K e^{-3m_\ell}\le\xi.
\end{align}
Here $m_\ell\ge B=\log(2K/\xi)$. Combining these two events, rather than conditioning concentration on successful completion, gives stage completion and accuracy with probability at least $1-2\xi$.

For $\ell<R$, on this event $\widehat p_{\ell,j_s}\le\beta-\Delta+h_\ell/2<\beta+h_\ell/2$, so $j_s$ survives. Every survivor satisfies
\begin{align}\label{eq:ms-induction}
p_j\le\widehat p_{\ell,j}+h_\ell/2\le\beta+h_\ell,
\qquad p_{A_\ell}\le\beta+h_\ell=q_\ell-h_\ell.
\end{align}
Thus the fresh group call satisfies Lemma~\ref{lemma:ms-cert}, succeeds by its timeout with probability at least $1-2\xi$, and permits the next scale. The per-candidate induction follows from accurate screening, not from a \mbox{bound~on~the~group~average~alone.}

\emph{Final selection.} On the successful prefix through scale $R$,
\begin{align}\label{eq:ms-final-margin}
p_{j^\star}\le\widehat p_{R,j^\star}+h_R/2
\le\widehat p_{R,j_s}+h_R/2
\le p_{j_s}+h_R\le\beta-\Delta/2.
\end{align}
The final call therefore uses $q=\beta,h=\Delta/2$. Every call satisfies the lemma's resolution conditions because its $h\ge h_R$, and its target is on the precommitted grid. Group calls also satisfy $q_\ell=\beta+2h_\ell<1$ and $h_\ell\le q_\ell$.

\emph{Conditional attempt success.} There are $R$ screening phases, each with conditional failure at most $2\xi$, and at most $R$ calls, each with conditional timeout probability at most $2\xi$ along the successful prefix. Sequential union bounds give failure probability at most $4R\xi=1/4$, conditional on any attempt-start history. The prefix events concern completed phases, so subsequent applications condition only on already available information. Resetting the full library and taking fresh observations makes the same bound valid after any preceding failure. If $A$ is the number of attempts,
\begin{align}\label{eq:ms-attempt-tail}
\Pp(A\ge r)\le4^{1-r},\qquad \Pp(A=\infty)=0.
\end{align}

\emph{A deterministic cap on every attempt.} Write $\mathcal D_R=D(s,\Delta)+R/s$. The geometric scales imply
\begin{align}\label{eq:ms-scale-sum}
S&:=\sum_{\ell=1}^R\left(\frac\beta{h_\ell^2}+\frac1{h_\ell}
+\frac\beta{s h_\ell}+\frac1s\right)\nonumber\\
&\le\frac{64\beta}{3\Delta^2}+\frac8\Delta+\frac{8\beta}{s\Delta}+\frac Rs
\le26\mathcal D_R.
\end{align}
Indeed $\sum h_\ell^{-2}\le4/(3h_R^2)<64/(3\Delta^2)$, $\sum h_\ell^{-1}\le2/h_R<8/\Delta$, and $8/\Delta\le4\beta/\Delta^2$. As $b\le K$ and $a_{\ell-1}^{-1}=1+4h_\ell/s$, integer rounding in \eqref{eq:ms-screen-settings} gives
\begin{align}
T_\ell^{\rm scr}(b)
\le CKB\frac{\beta+4h_\ell}{h_\ell^2}\left(1+\frac{4h_\ell}{s}\right)+1.
\end{align}
Consequently all screening timeouts sum to at most $CKB\mathcal D_R$. For group certification,
$q_\ell/h_\ell^2+q_\ell/(sh_\ell)=\beta/h_\ell^2+2/h_\ell+\beta/(sh_\ell)+2/s$; their sum is at most $2S$. The final coefficient is $4\beta/\Delta^2+2\beta/(s\Delta)\le4D(s,\Delta)$. All certificate margins satisfy $h\ge h_R>\Delta/4$ and targets satisfy $q\le1$, so $\log(e qL_r/h^2)\le\log(16eL_r/\Delta^2)$. Thus, on every path, attempt $r$ lasts at most
\begin{align}\label{eq:ms-attempt-cap}
B_r\le C\mathcal D_R\left[KB+L_r\log\frac{16eL_r}{\Delta^2}\right].
\end{align}
This deterministic bound includes inaccurate screening and failed certificates. Rounding costs are absorbed using $\mathcal D_R\ge R/s\ge R$.

\emph{Unconditional expectation.} Equations~\eqref{eq:ms-attempt-tail} and~\eqref{eq:ms-attempt-cap} imply
\begin{align}
\E\tau_{\rm dep}\le1+\sum_{r\ge1}4^{1-r}B_r.
\end{align}
Put $u_r=\log(r(r+1))$ and $V=\log(16e\Lambda_{\rm MS}/\Delta^2)$. Since $L_r=\Lambda_{\rm MS}+u_r$, $\Lambda_{\rm MS},V\ge1$, and $\log(1+x)\le x$,
\begin{align}
L_r\log\frac{16eL_r}{\Delta^2}
\le\Lambda_{\rm MS} V+u_rV+u_r+u_r^2/\Lambda_{\rm MS}.
\end{align}
The sums of $4^{1-r}$, $4^{1-r}u_r$, and $4^{1-r}u_r^2$ are universal finite constants. Substitution gives \eqref{eq:ms-main}, including the single extra deployment round. The expectation is not conditioned on the coverage event.
\end{proof}

\subsection{Proof of Theorem~\ref{thm:margin-K}}\label{app:ms-lower}\label{app:proof-margin-K}
\begin{proof}[Proof of Theorem~\ref{thm:margin-K}]
Use $H=1$ and one action per policy. The baseline has Bernoulli risk $\beta_0$ on every instance. On $\mathcal M^0$, every candidate has risk $\beta+\Delta$; on $\mathcal M^j$, only $j$ changes to $\beta-\Delta$. All other observations and the law of $\F_0$ are common. Set
\begin{align}
w_+=\frac{s}{s+\Delta},\qquad
B_\Delta=\max\{\operatorname{kl}(\beta-\Delta,\beta+\Delta),\operatorname{kl}(\beta+\Delta,\beta-\Delta)\}
\le\frac{4\Delta^2}{(\beta-\Delta)(1-\beta-\Delta)}.
\end{align}
On $\mathcal M^0$, any nonbaseline deployment or candidate mass above $w_+$ violates joint safety. The per-round KL divergence in either direction between $\mathcal M^0$ and $\mathcal M^j$ is at most $w_{t,j}B_\Delta$, since only outcomes from $j$ differ.

\emph{Search.} Let $\tau_{\mathrm{over}}=\inf\{t:\sum_{i\ge1}w_{t,i}>w_+\}$, $\tau=\tau_{\mathrm{dep}}\wedge\tau_{\mathrm{over}}$, $S=(\tau-1)\wedge(T-1)$ and $E_T=\{\tau\le T\}$. Decisions are predictable, so $S$ is a bounded observation stopping time and $E_T\in\F_S$: for $t<T-1$, $E_T\cap\{S\le t\}=\{\tau\le t+1\}\in\F_t$, and for $t\ge T-1$ use $E_T\in\F_{T-1}$. The stopped chain rule \citep{kaufmann2016complexity} gives
\begin{align}
\mathrm{KL}(\Pp^0|_{\F_S}\|\Pp^j|_{\F_S})\le B_\Delta\E^0\sum_{t\le S}w_{t,j}.
\end{align}
Summing candidate exposures gives at most $(T-1)w_+$, so some $j$ has divergence at most $(T-1)w_+B_\Delta/K$. Safety yields $\Pp^0(E_T)\le\delta$, while the deadline assumption gives $\Pp^j(E_T)\ge1/2$. Data processing therefore implies
\begin{align}\label{eq:search}
(T-1)w_+B_\Delta\ge K\operatorname{kl}(\delta,1/2)\ge K/8.
\end{align}

\emph{Confidence.} For any fixed $j$, instead stop before $w_{t,j}>w_+$ or a nonbaseline deployment. The same measurability argument applies. Both events violate safety on $\mathcal M^0$, and reversing the KL direction gives
\begin{align}\label{eq:confidence}
(T-1)w_+B_\Delta\ge\operatorname{kl}(1/2,\delta)
=\frac12\log\frac1{4\delta(1-\delta)}.
\end{align}
For $0<\delta<1/4$, the last expression is bounded below by a universal positive multiple of $\log(1/\delta)$. Also $(\beta-\Delta)(1-\beta-\Delta)\ge\beta/8$ and
\begin{align}
\frac1{w_+B_\Delta}\ge\frac{(\beta-\Delta)(1-\beta-\Delta)}{4\Delta^2}\left(1+\frac\Delta s\right)\ge\frac1{32}D(s,\Delta).
\end{align}
Combining \eqref{eq:search} and \eqref{eq:confidence} proves the claim. The horizon is $T-1$ because round-$T$ deployment uses only earlier observations.
\end{proof}

\textbf{Fixed allocations.}\label{app:proof-fixed}
The same argument explains the fixed-allocation controls. With one candidate, additionally require safety when its risk is one. Any deterministic, observation-independent weight sequence must then obey $w_{t,1}\le s/(1-\beta_0)$ at every round. Comparing candidate risks $\beta-\Delta$ and $\beta+\Delta$ gives
\begin{align}\label{eq:fixed}
T-1\ge\frac{1-\beta_0}{s}\frac{(\beta+\Delta)(1-\beta-\Delta)}{4\Delta^2}\operatorname{kl}(1/2,\delta).
\end{align}
Indeed, the fixed exposure cap holds on all instances; apply the stopped KL argument with $S=(\tau_{\mathrm{dep}}-1)\wedge(T-1)$. Relative to adaptive exposure $s/(s+\Delta)$, fixed collection pays an additional factor $(1-\beta_0)/(s+\Delta)$ in this lower bound.

\subsection{Proof of Corollary~\ref{cor:ms-minimax}}\label{app:proof-ms-minimax}
\begin{proof}
The hard positive instances of Theorem~\ref{thm:margin-K} belong to $\mathcal C_\Delta$, and its all-unsafe instance belongs to $\mathcal C$. For any admissible procedure, let $M_*=\sup_{\mathcal I\in\mathcal C_\Delta}\E_{\mathcal I}\tau_{\rm dep}$. If finite, Markov's inequality gives success probability at least $1/2$ by $T=\lceil2M_*\rceil$ on every hard positive instance. Since $T-1<2M_*$, Theorem~\ref{thm:margin-K} gives the lower bound; the infinite case is immediate. Algorithm~\ref{alg:multiscale} is jointly safe on $\mathcal C$, and Theorem~\ref{thm:multiscale} supplies the uniform upper bound on $\mathcal C_\Delta$. Finally, $D(s,\Delta)\ge2/s$ gives $\mathcal D_R\le(1+R/2)D(s,\Delta)$; the specified grid \mbox{and~weights~incur~only~logarithmic~overhead.}
\end{proof}

\end{document}